\documentclass[10pt,letterpaper]{article}

\usepackage[margin=1in]{geometry}
\usepackage[T1]{fontenc}
\usepackage[utf8]{inputenc}
\usepackage{times}
\usepackage{microtype}
\usepackage[numbers,sort&compress]{natbib}
\usepackage{graphicx}
\usepackage{booktabs}
\usepackage{multirow}
\usepackage{longtable}
\usepackage{array}
\usepackage{listings}
\lstdefinelanguage{bhddl}{morekeywords={define,problem,domain,seq,and,or,not,imply,forall,exists},sensitive=true,alsoletter={:-}}
\usepackage[table]{xcolor}
\usepackage{pifont}
\usepackage{amsmath,amssymb}
\usepackage{pgfplots}
\pgfplotsset{compat=1.18}
\usepackage{caption}
\usepackage{placeins}
\usepackage{titlesec}
\usepackage[skip=0.5\baselineskip plus 1pt, indent=0pt]{parskip}
\renewenvironment{abstract}{\small\begin{center}{\large\bfseries\abstractname\vspace{-.5em}}\end{center}\quotation}{\endquotation}
\usepackage{fancyhdr}
\usepackage[bookmarks=true,colorlinks=true,linkcolor=blue!60!black,citecolor=blue!60!black,urlcolor=blue!60!black]{hyperref}

\makeatletter
\newcommand{\bh@taskanchor}[2]{\expandafter\def\csname bh@task@\detokenize{#1}\endcsname{#2}}
\DeclareRobustCommand{\taskname}[1]{{\def\_{\textunderscore\allowbreak}\ifcsname bh@task@\detokenize{#1}\endcsname
    \edef\bh@anchor{\csname bh@task@\detokenize{#1}\endcsname}\hyperlink{\bh@anchor}{\emph{#1}}\else
    \emph{#1}\fi}}
\bh@taskanchor{pick\_grocery\_from\_right\_shelf\_to\_cart}{item-03}
\bh@taskanchor{checkout\_grocery\_at\_self\_checkout\_counter}{item-04}
\bh@taskanchor{checkout\_grocery\_at\_checkout\_counter}{item-06}
\bh@taskanchor{pour\_trash\_from\_trash\_bin\_into\_trash\_cart}{item-11}
\bh@taskanchor{step\_on\_trash\_bin\_and\_throw\_trash}{item-12}
\bh@taskanchor{open\_door\_and\_put\_folder\_on\_the\_desk}{item-13}
\bh@taskanchor{load\_paper\_to\_printer}{item-14}
\bh@taskanchor{make\_coffee}{item-19}
\bh@taskanchor{pick\_up\_stapler\_from\_ground\_and\_put\_on\_desk}{item-20}
\bh@taskanchor{flip\_patty}{item-22}
\bh@taskanchor{serve\_dish}{item-26}
\makeatother

\titleformat{\section}{\large\bfseries}{\thesection}{0.8em}{}
\titleformat{\subsection}{\normalsize\bfseries}{\thesubsection}{0.8em}{}

\definecolor{bestbg}{RGB}{222,235,247}
\providecommand{\best}[1]{\cellcolor{bestbg}\textbf{#1}}
\definecolor{wholecolor}{HTML}{8C79B4}
\definecolor{lococolor}{HTML}{5B9BD5}
\definecolor{manipcolor}{HTML}{E7A35C}
\definecolor{horizoncolor}{HTML}{72B7A1}
\newsavebox{\fittablebox}
\newcommand{\fittable}[1]{\sbox{\fittablebox}{#1}\ifdim\wd\fittablebox>\linewidth
    \resizebox{\linewidth}{!}{\usebox{\fittablebox}}\else
    \usebox{\fittablebox}\fi}

\title{\bfseries BEHAVIOR Humanoid: A Large-scale Loco-manipulation Simulation Benchmark for Whole-body Intelligence}
\author{Pengyu Mo\textsuperscript{\textasteriskcentered{}1}\quad
  Po-Yun Cheng\textsuperscript{\textasteriskcentered{}1}\quad
  Chao-Chin Cheng\textsuperscript{\textasteriskcentered{}1}\quad
  Yu-Wei Lin\textsuperscript{\textasteriskcentered{}1}\\
  Junying Wang\textsuperscript{2}\quad
  Evans Han\textsuperscript{3}\quad
  Peter Xu\textsuperscript{2}\quad
  Shaofeng Yin\textsuperscript{1}\\
  Yue Wang\textsuperscript{2}\quad
  Ruohan Zhang\textsuperscript{3}\quad
  C. Karen Liu\textsuperscript{1}\quad
  Yanjie Ze\textsuperscript{\textdagger{}1}\quad
  Jiajun Wu\textsuperscript{\textdagger{}1}\\[5pt]
  {\small \textsuperscript{1}Stanford University\quad
   \textsuperscript{2}University of Southern California\quad
   \textsuperscript{3}Northwestern University}\\[2pt]
  {\small \textsuperscript{\textasteriskcentered}Equal contribution\quad
   \textsuperscript{\textdagger}Equal advising}}
\hypersetup{pdftitle={BEHAVIOR Humanoid: A Large-scale Loco-manipulation Simulation Benchmark for Whole-body Intelligence},pdfauthor={Pengyu Mo, Po-Yun Cheng, Chao-Chin Cheng, Yu-Wei Lin, Junying Wang, Evans Han, Peter Xu, Shaofeng Yin, Yue Wang, Ruohan Zhang, C. Karen Liu, Yanjie Ze, Jiajun Wu}}
\date{}

\makeatletter
\renewcommand{\@maketitle}{\begingroup
    \centering
    {\LARGE \@title\par}
    \vspace{1em}
    {\large \begin{tabular}{@{}c@{}}\@author\end{tabular}\par}
  \endgroup
}
\makeatother

\newcommand{\bhneedspace}[1]{\par\vskip 0pt plus #1\penalty-100\vskip 0pt plus -#1\relax}
\newcommand{\bhtaskoverviewfigure}{\begin{figure*}[t]
  \vspace*{-10pt}\centering
  \includegraphics[width=\textwidth]{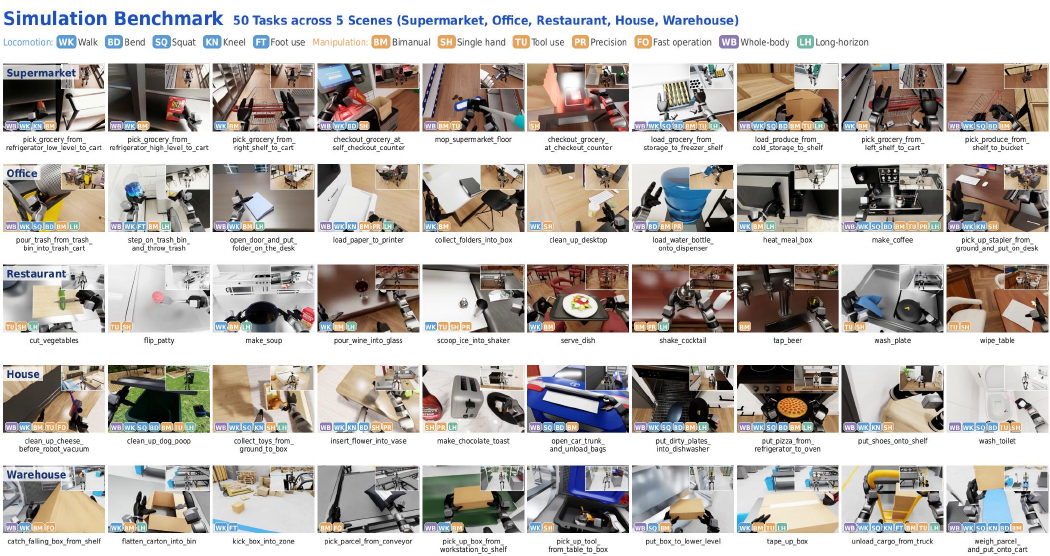}
  \caption{The 50 benchmark tasks, grouped by scene. Each panel shows the robot's view, a third-person inset, and the skill tags assigned to the task.}
  \label{fig:task_overview}
\end{figure*}}

\begin{document}

\maketitle
\thispagestyle{fancy}
\enlargethispage{\baselineskip}
\begingroup
\setlength{\intextsep}{8pt}
\setlength{\abovecaptionskip}{5pt}
\begin{figure}[h]
  \centering
  \includegraphics[width=\textwidth]{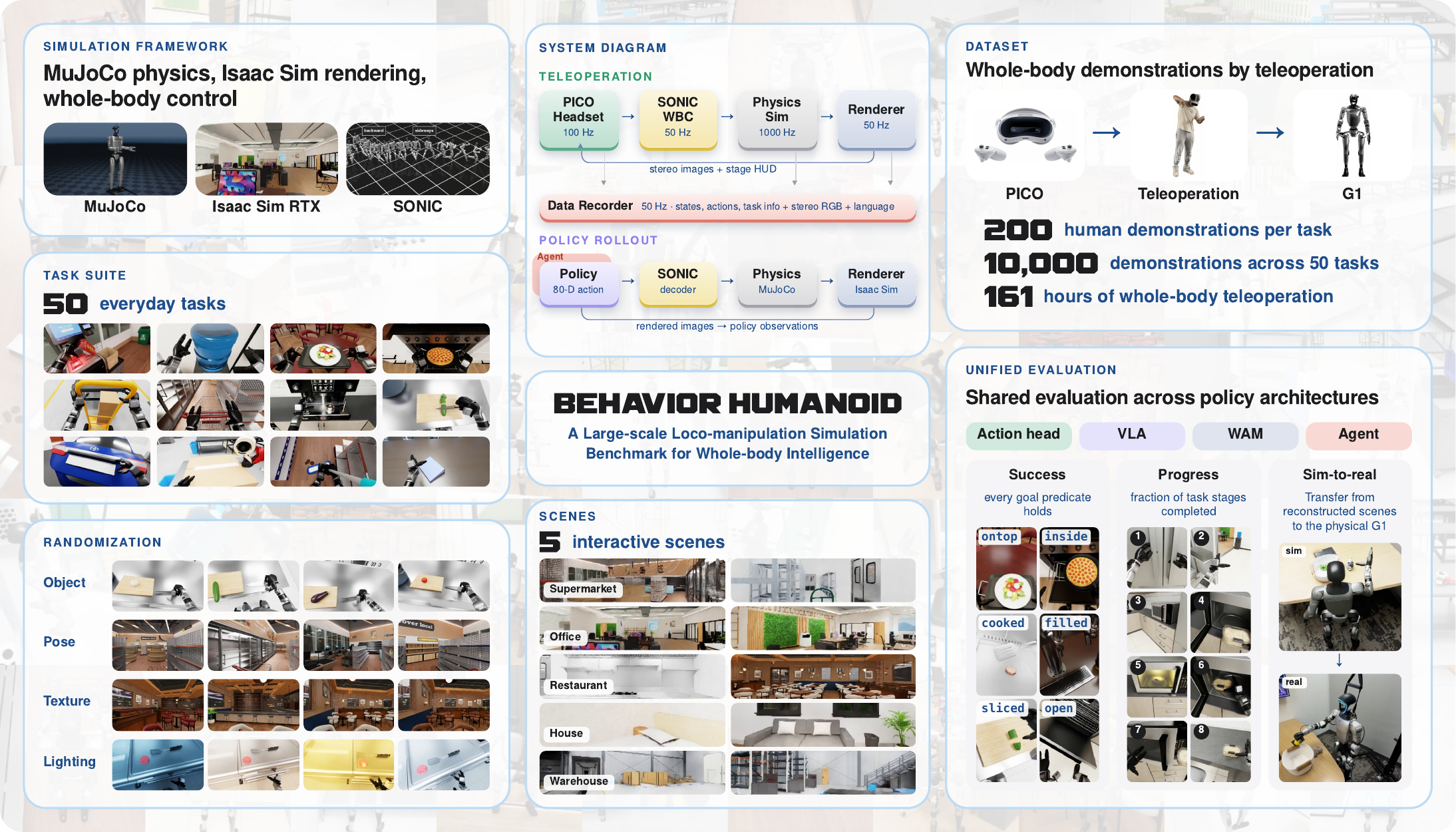}
  \caption{BEHAVIOR Humanoid. Left: the simulation stack and randomized multi-stage tasks.
  Center: one system for teleoperation and for rollout of visuomotor and agentic policies across five scenes. Right:
  whole-body demonstrations, unified evaluation by success rate and mean progress, and sim-to-real
  transfer.}
  \label{fig:teaser}
\end{figure}
\endgroup
\vspace{0pt}\begin{abstract}
\setlength{\parindent}{0pt}\noindent
Many everyday tasks in human environments require coordinated whole-body motion of legs and hands. Humanoid robots are well suited to these tasks because their embodiment fits spaces and objects designed for humans. Humanoid policies are evolving rapidly, but progress on whole-body tasks is challenging to measure without a common benchmark. Simulation has become a standard tool for benchmarking robot policies at scale, yet existing large-scale benchmarks mainly target tabletop arms and wheeled mobile manipulators. The few humanoid benchmarks cover only a handful of simple tasks with limited locomotion diversity, decouple upper- and lower-body control, or lack human whole-body demonstrations. We introduce \textbf{BEHAVIOR Humanoid}, a large-scale simulation benchmark for humanoid loco-manipulation and whole-body intelligence. It contains 50 multi-stage daily tasks across five scenes, each defined in the BEHAVIOR Humanoid Domain Definition Language (BHDDL) with configurable domain randomization. To support training and fine-tuning whole-body policies, we also provide 200 demonstrations per task, about 161 hours, collected by teleoperation using the SONIC whole-body controller. Evaluating state-of-the-art visuomotor policies, we find that training on demonstrations from many tasks raises mean success for every model over single-task training, yet the best policy completes only about a third of its trials. Tasks that combine whole-body coordination with long-horizon execution thus remain largely unsolved for current visuomotor policies, and these policies are especially fragile under unseen objects, textures, and lighting and in sim-to-real transfer. Agentic policies built on GPT-6.3~Astra with SONIC also rarely succeed. The datasets and source code are available on the project website: {\hypersetup{pdfborder={0 0 0}}\color{blue!60!black}\url{http://behavior-humanoid.stanford.edu/}}.
\end{abstract}

\begingroup
\titlespacing*{\section}{0pt}{2ex plus .5ex minus .2ex}{1ex}
\titlespacing*{\subsection}{0pt}{1.75ex plus .5ex minus .2ex}{.75ex}
\section{Introduction}
\label{sec:introduction}

A central goal for humanoid robots is to perform daily
tasks in human environments~\cite{ben2025homie,jiang2025brs}.
Because tools and infrastructure are designed for humans, humanoid robots
are well suited to a wide range of tasks in homes and workplaces.
Many of these tasks require coordinated use of the upper and lower body.
For example, a humanoid may need to hold a bin's pedal down with one foot while dropping trash in, or kneel to pick up toys from the floor.
\bhtaskoverviewfigure

Recent advances in whole-body control~\cite{luo2025sonic,ze2025twist}
enable humanoids to execute coordinated motions like these.
To complete complex tasks, a high-level policy must
combine locomotion and manipulation skills across multiple stages,
using the task goal and the outcome of each action to decide what
to do next. How reliably visuomotor
policies~\cite{black2025pi05,nvidia2025gr00tn1,xiaomi2026xr1} and agentic
policies~\cite{huang2026rax,zhang2026unexpected} complete such tasks
across different objects and environments remains largely unmeasured.

Simulation has become a standard way to benchmark robot policies at
scale, particularly for tabletop arms~\cite{chen2026robodojo,liu2023libero}
and wheeled mobile manipulators~\cite{li2022behavior1k,nasiriany2026robocasa365}.
Among the benchmarks that evaluate humanoid policies
(Table~\ref{tab:related}), some cover only a handful of tasks with limited variation in locomotion,
while others decouple upper- and lower-body control or lack whole-body
demonstrations from human operators. As a result, the ability of visuomotor and agentic
policies to learn complex whole-body tasks from human demonstrations
remains underexplored.

To address this gap, we introduce \textbf{BEHAVIOR Humanoid}, a simulation benchmark for
whole-body loco-manipulation with 50 everyday tasks across five scenes
(Figs.~\ref{fig:teaser} and~\ref{fig:task_overview}). The simulator runs a Unitree G1 with
MuJoCo~\cite{todorov2012mujoco} physics and Isaac
Sim~\cite{nvidia2025isaacsim} rendering. MuJoCo provides efficient and
accurate contact simulation for whole-body interaction, and the RTX ray
tracing in Isaac Sim renders photorealistic camera views. We define the
tasks in the BEHAVIOR Humanoid
Domain Definition Language (BHDDL), which extends the BEHAVIOR Domain
Definition Language (BDDL)~\cite{srivastava2021behavior,li2022behavior1k}
to fix two limitations. First, BDDL initial conditions give only coarse
placement, leaving randomization too wide to control. BHDDL adds
sub-predicates that restrict placement to sub-regions and disjunctions
that allow controlled randomization, and each task declares how objects,
poses, textures, and lighting are randomized. Second, BDDL measures
progress by the fraction of goal literals satisfied in the final state,
regardless of order. BHDDL instead defines an ordered sequence of
sub-stages in each problem file, so progress counts the sub-stages completed
in order and credits intermediate actions that leave no trace in the
final state. In the trash disposal task, for example, the robot earns
separate credit for picking up each item, reaching the bin, opening the lid, and dropping both items inside.

We use SONIC~\cite{luo2025sonic} as a unified whole-body control interface
for human teleoperation and visuomotor policy execution.
By teleoperating a Unitree G1 in simulation,
we collected 200 demonstrations per task, totaling about 161 hours.
During teleoperation, SONIC encodes the operator's whole-body pose into
a motion token at every control step and decodes it into joint targets
for the robot. Each demonstration stores these tokens as actions together with camera views and proprioception, so a policy trained on the data predicts whole-body tokens and the same decoder executes them.

We evaluate state-of-the-art visuomotor policies on 30 tasks across three scenes.
Training on demonstrations from all tasks in a scene raises mean success
for every model over single-task training, substantially for $\pi_{0.5}$
and \mbox{Xiaomi-Robotics-1}~\cite{xiaomi2026xr1}, and Xiaomi-Robotics-1
reaches the highest overall success at about a third of trials. All models perform worst on tasks that combine long horizons with whole-body
coordination, and within these, the tasks that require tool use are
hardest. These policies also generalize poorly and are difficult to transfer zero-shot to the real world. Success drops under unseen objects, textures, and lighting, and on the physical G1 the transferred policies succeed in only a minority of trials on simple tasks. Our
ablations show that wrist cameras help most models, whereas
sub-stage instructions bring no consistent gain, suggesting that
specifying the next objective alone is insufficient to improve
execution reliably.
We also evaluate two agentic policies built on GPT-6.3~Astra under the same task
goals and time limits. With SONIC, both rarely succeed at test time.

Our main contributions are as follows.
\begin{itemize}
  \item \textbf{A whole-body simulation framework} that combines
  MuJoCo~\cite{todorov2012mujoco} physics with Isaac Sim~\cite{nvidia2025isaacsim}
  rendering for teleoperation, policy training, and evaluation.
  \item \textbf{A suite of 50 tasks} defined in BHDDL with configurable
  randomization and ordered sub-stages for measuring progress and success.
  \item \textbf{A dataset of 10,000 demonstrations} pairing whole-body
  actions with robot and object states, active ego and wrist camera views, and
  task progress.
  \item \textbf{An empirical study.} We evaluate visuomotor and agentic
  policies on our benchmark tasks.
  We compare single-task and multi-task training, study how wrist
  cameras and sub-stage instructions affect visuomotor policies,
  evaluate unseen generalizations, and test transfer to a physical G1.
\end{itemize}

\providecommand{\numtasks}{50}
\definecolor{markgreen}{HTML}{08519C}
\definecolor{markred}{HTML}{B0372D}
\providecommand{\cmark}{\textcolor{markgreen}{\ding{51}}}
\providecommand{\xmark}{\textcolor{markred}{\ding{55}}}

\section{Related Work}
\label{sec:related}

\begin{table}[t]
  \centering
  \caption{Selected simulation benchmarks based on the latest papers and
  releases as of December 2026. \emph{Whole-body} indicates that
  the evaluated policy commands both upper- and lower-body motion on tasks
  requiring their coordination. \emph{Demos} counts teleoperated trajectories.
  \emph{Duration} is the mean demonstration length in seconds where available.
  $^\dagger$RoboDojo has 1.5K teleoperated trajectories out of 3.5K total.
  Its mean duration includes generated trajectories.
  $^\ddagger$The BEHAVIOR-1K~\cite{li2022behavior1k} subset released for the 2026 challenge.
  $^\P$HumanoidBench has no demonstrations. We report the mean time limit per trial across tasks.
  $^\S$Public teleoperation release.}
  \label{tab:related}
  \footnotesize
  \setlength{\tabcolsep}{4pt}
  \begin{tabular}{llcrrr}
    \toprule
    Benchmark & Robot & Whole-body & Tasks & Demos & Duration \\
    \midrule
    LIBERO~\cite{liu2023libero}                     & single arm                  & \xmark & 130 & 6.5K & 8 \\
    RoboDojo~\cite{chen2026robodojo}                & dual arm                    & \xmark & 42 & 1.5K & 21$^\dagger$ \\
    \midrule
    RoboCasa365~\cite{nasiriany2026robocasa365}     & wheeled                     & \xmark & 365 & 55K & 38 \\
    BEHAVIOR Challenge 2026$^\ddagger$~\cite{behavior2026demos} & wheeled                     & \xmark & 100 & 20K & 352 \\
    \midrule
    BiGym~\cite{chernyadev2024bigym}                & humanoid                    & \xmark & 40 & 2K & 17 \\
    HumanoidBench~\cite{sferrazza2024humanoidbench} & humanoid                    & \cmark & 27 & 0 & 18$^\P$ \\
    SIMPLE~\cite{wei2026simple}                     & humanoid                    & \xmark & 16 & 1.1K$^\S$ & 8$^\S$ \\
    HumanoidArena~\cite{wang2026humanoidarena}      & humanoid                    & \cmark & 7 & 1.4K & 12 \\
    \midrule
    \textbf{BEHAVIOR Humanoid (ours)}               & humanoid                    & \cmark & \numtasks & 10K & 58 \\
    \bottomrule
  \end{tabular}
\end{table}

\noindent\textbf{Simulation benchmarks.}
Simulation benchmarks have become a standard way to compare robot policies at scale, but most of
them target arms or wheeled robots. LIBERO~\cite{liu2023libero} studies lifelong learning and
knowledge transfer across tabletop manipulation tasks, and RoboDojo~\cite{chen2026robodojo}
evaluates five capabilities of generalist bimanual policies, both in simulation and in a
standardized real-world setup. Moving beyond the tabletop, RoboCasa365~\cite{nasiriany2026robocasa365}
and BEHAVIOR-1K~\cite{li2022behavior1k} pose long-horizon household tasks in large scenes for
wheeled mobile manipulators, and RoboCasa365 further varies kitchen layouts and objects.
Much of BEHAVIOR-1K's scale comes from how its tasks are specified.
BEHAVIOR~\cite{srivastava2021behavior} introduced the BEHAVIOR Domain Definition Language (BDDL),
which describes everyday activities through logical predicates over initial and goal states, and
BEHAVIOR-1K uses BDDL to define 1,000 activities. We extend BDDL to BHDDL, which adds
fine-grained domain randomization and ordered sub-stage goals for humanoid loco-manipulation.

\noindent\textbf{Humanoid benchmarks.}
Benchmarks for humanoids are fewer, and they differ mainly in how much of the leg motion the
policy controls (Table~\ref{tab:related}).
HumanoidBench~\cite{sferrazza2024humanoidbench} studies reinforcement learning for locomotion and
manipulation. BiGym~\cite{chernyadev2024bigym} supports whole-body control, yet its demonstrations
for imitation learning are bimanual and move a floating base, so the legs play no role in them.
SIMPLE~\cite{wei2026simple} goes a step further: policies predict upper-body targets and base
velocity commands, but foot placement is still left to a locomotion controller.
HumanoidArena~\cite{wang2026humanoidarena} comes closest to full whole-body control. It evaluates
hierarchical policies on seven tasks that require precise leg movements, and because
general-purpose motion trackers execute the policies' whole-body actions, the authors can study
transfer across trackers.

\noindent\textbf{Whole-body controllers.}
HOMIE~\cite{ben2025homie} decouples upper- and lower-body control.
An exoskeleton drives the arms and hands, and a reinforcement-learned policy drives the legs from velocity and height commands. OmniH2O~\cite{he2024omnih2o},
TWIST~\cite{ze2025twist}, and SONIC~\cite{luo2025sonic} track the
operator's whole-body motion with a single learned controller.
SONIC encodes teleoperation commands as tokens in a shared latent space.
We record these tokens during teleoperation and train visuomotor policies
to predict them for the same SONIC tracker.

\noindent\textbf{Policies.}
Imitation learning trains visuomotor policies on expert demonstrations.
ACT~\cite{zhao2023act} and Diffusion Policy~\cite{chi2023diffusion}
learn to predict sequences of actions.
Vision-language-action models (VLAs)~\cite{black2025pi05,nvidia2025gr00tn1,wei2026psi0,xiaomi2026xr1}
build on pretrained vision-language models to follow language instructions
and generalize to new objects and scenes.
World action models (WAMs)~\cite{nvidia2026gr00t2,ye2026dreamzero}
build on pretrained video generation models and learn physical dynamics
by jointly predicting future video and actions.
Agentic policies can also issue motion commands online~\cite{zhang2026unexpected} or write control programs through exploration~\cite{huang2026rax}.
We evaluate visuomotor and agentic policies against the same task goals and time limits.

\section{BEHAVIOR Humanoid}
\label{sec:system}

\subsection{System Overview}
\label{sec:overview}

BEHAVIOR Humanoid provides a unified simulation environment for
demonstration collection, policy training, and evaluation.
We use a Unitree G1 with 29 body joints, 7 joints in each
hand, and the two-degree-of-freedom neck from TWIST2~\cite{ze2025twist2}. A head-mounted ZED Mini provides a
stereo view of the scene, and each wrist carries a RealSense D405
camera.

We use the same SONIC whole-body controller~\cite{luo2025sonic} for
teleoperation and policy execution. During teleoperation, the SONIC
encoder converts the operator's movements into motion tokens,
and we train visuomotor policies to predict these tokens directly.
During both teleoperation and policy execution, the SONIC decoder combines each token with the robot's joint positions, joint velocities, and base orientation to produce body joint targets at 50\,Hz. Separate commands control the hands and neck.
We use MuJoCo~\cite{todorov2012mujoco} for physics simulation, including dynamics and contact,
at 1\,kHz and Isaac Sim~\cite{nvidia2025isaacsim} for photorealistic rendering of camera views
with RTX ray tracing. During teleoperation, Isaac Sim reads the
robot and object poses from MuJoCo and renders images asynchronously,
so the physics and control loops can advance without waiting for
the next frame.
On a single RTX 4090, physics sustains 1\,kHz and both SONIC
and rendering sustain 50\,Hz for over 99\% of the time in each
of the five scenes.

\subsection{Teleoperation and Data Collection}
\label{sec:teleop}

Operators perform each task from the G1's perspective through a
PICO headset, which receives H.264-encoded stereo video from the
robot's active ego camera. As the operator looks around, the robot's
neck follows the yaw and pitch of the headset. The headset, two handheld controllers, and two ankle trackers capture the operator's motion at 100\,Hz. We use these measurements to
estimate the operator's whole-body pose in SMPL format, which
SONIC encodes into a motion token at each control step.
The operator controls each hand independently by holding the
index trigger on the corresponding controller to close the hand
or the grip button to open it.

Operators can restart an attempt with a single button press.
We retain an episode only if the robot satisfies the task's
goal conditions (Sec.~\ref{sec:bhddl}).
We collected 200 successful demonstrations per task,
for a total of 10,000 demonstrations spanning about
161 hours.
Each demonstration includes the robot's joint states, control
commands, object poses, and the joint positions of articulated
objects, along with the active sub-stage and task progress.
We also record task-specific visual states generated by BHDDL
mechanisms, such as the color of a scanner's indicator light
and the degree of browning on each side of a patty.
From these recorded states, we render active ego and wrist camera views offline, which yields a training image for every control step, including steps whose frames the live stream dropped.

\subsection{BEHAVIOR Humanoid Domain Definition Language (BHDDL)}
\label{sec:bhddl}

To provide a convenient and structured way to define tasks and configure
randomization, we implemented BHDDL as an extension of
BDDL~\cite{srivastava2021behavior,li2022behavior1k}.
Each problem lists typed objects~(\texttt{:objects}) and sets initial
conditions~(\texttt{:init}) for object presence and states, robot and
object poses, textures, and lighting. The goal~(\texttt{:goal}) then
defines ordered sub-stages for assessing progress and success.

\noindent\textbf{Predicates and logical operators.}
BHDDL uses BDDL's \emph{unary} predicates for object states,
such as \mbox{\texttt{(closed door)}}, and \emph{binary} predicates for
relations, such as \mbox{\texttt{(nextto agent table)}}.
For finer control over randomization, BHDDL introduces
\emph{sub-predicates} between a predicate's name and its arguments.
For example, \texttt{(nextto (left) agent table)} places the
robot to the left of the table, and \texttt{(ontop (front) cup table)}
restricts the cup to the front of the tabletop.
BDDL restricts initial conditions~(\texttt{:init}) to ground literals
and allows compound expressions only in goals~(\texttt{:goal}).
In BHDDL, on the other hand, task authors can combine predicates in both sections.
A conjunction~(\texttt{and}) requires all conditions to hold,
a disjunction~(\texttt{or}) requires at least one, and
negation~(\texttt{not}) requires the enclosed condition to be false.

\noindent\textbf{Sampling task instances.}
At reset, the simulator samples one alternative per \texttt{or}
and enforces all constraints grouped by \texttt{and} within it.
This lets a single choice determine both object placement and
the robot's starting pose. The predicate \mbox{\texttt{(sampled X)}}
is true when the chosen alternative includes instance~\texttt{X}, so a goal can refer to an object's starting location even after the object moves.

\noindent\textbf{Goal evaluation.}
BHDDL uses the sequence operator~(\texttt{seq}) to specify the order of sub-stages.
The evaluator checks only the first unfinished sub-stage and retains
credit for completed ones even if their conditions later change.
Progress is the fraction of sub-stages completed in order.
Success requires completing the full sequence.

\providecommand{\bhinteractionwidth}{.195}
\providecommand{\bhinteractionspan}{1}
\begin{figure*}[t]
  \centering
  \setlength{\abovecaptionskip}{4pt}
  \setlength{\tabcolsep}{0pt}
  \begin{tabular*}{\bhinteractionspan\linewidth}{@{\extracolsep{\fill}}ccccc}
    \includegraphics[width=\bhinteractionwidth\linewidth]{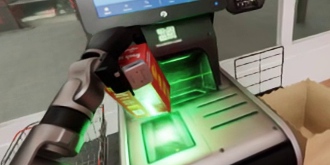} &
    \includegraphics[width=\bhinteractionwidth\linewidth]{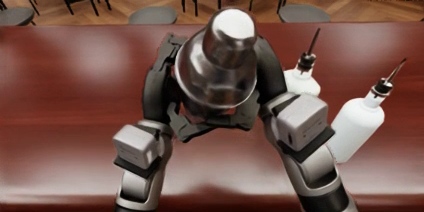} &
    \includegraphics[width=\bhinteractionwidth\linewidth]{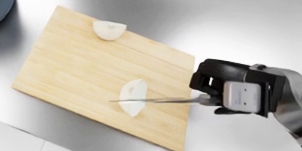} &
    \includegraphics[width=\bhinteractionwidth\linewidth]{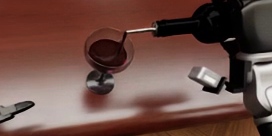} &
    \includegraphics[width=\bhinteractionwidth\linewidth]{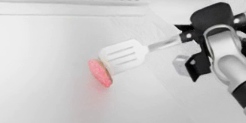} \\
    \footnotesize\texttt{scanned} & \footnotesize\texttt{shaken} & \footnotesize\texttt{sliced} & \footnotesize\texttt{filled} & \footnotesize\texttt{flipped}
  \end{tabular*}
  \caption{BHDDL predicates for scanning a grocery item, shaking a cocktail, slicing an onion, pouring wine, and flipping a patty.}
  \label{fig:bhddl_interactions}
\end{figure*}

Many everyday tasks involve interactions that final object poses cannot reveal, such as a scanner registering a grocery item or a sealed cocktail shaker being shaken back and forth. The simulator detects these events and BHDDL links them to goal predicates, so each interaction is evaluated as it occurs (Fig.~\ref{fig:bhddl_interactions}).
Most predicates must hold for 0.2\,s to filter out transient contacts
and fluctuations. The simulator records brief events at 1\,kHz
to capture interactions between 50\,Hz control steps.
Appendix Sections~\ref{app:bhddl_vocabulary}--\ref{app:bhddl_examples}
describe the predicates and their underlying mechanisms and provide
two complete BHDDL problem files.

\subsection{Task Design}
\label{sec:tasks}

We designed ten tasks each for a supermarket, an office, a restaurant,
a house, and a warehouse (Fig.~\ref{fig:task_overview}).
Appendix Section~\ref{app:task_inventory} documents each task with its
instruction, the objects involved, the ordered sub-stages with
first-person views, the mean demonstration time, and the factors
randomized in each variant.

\begin{figure}[!htbp]
  \centering
  \begin{minipage}[t]{.535\linewidth}
    \centering\vspace{0pt}
    \begin{tikzpicture}
        \begin{axis}[
            ybar,
            width=\columnwidth,
            height=4.9cm,
            /pgf/number format/assume math mode=true,
            bar width=9pt,
            ymin=0,
            ymax=42,
            xmin=-0.6,
            xmax=11.6,
            ylabel={Number of tasks},
            ylabel style={font=\scriptsize},
            ytick={0,10,20,30,40},
            yticklabel style={font=\scriptsize},
            yticklabel={\pgfmathprintnumber[assume math mode=true]{\tick}},
            xtick={0,1,2,3,4,5,6,7,8,9,10,11},
            xticklabels={
                Walk,Bend,Squat,Kneel,Foot use,
                Bimanual,Single hand,Tool use,
                Precision,Fast operation,
                Whole-body,Long-horizon
            },
            x tick label style={
                rotate=60,
                anchor=east,
                font=\scriptsize
            },
            tick style={draw=none},
            axis x line*=bottom,
            axis y line*=left,
            axis line style={gray!60},
            ymajorgrids=true,
            grid style={gray!15},
            nodes near coords={\pgfmathprintnumber[assume math mode=true]{\pgfplotspointmeta}},
            every node near coord/.append style={
                font=\scriptsize,
                text=black,
                inner sep=1pt
            },
            legend image code/.code={
                \draw[#1, draw=none]
                    (0cm,-0.08cm)
                    rectangle (0.16cm,0.08cm);
            },
            legend style={
                at={(0.5,1.02)},
                anchor=south,
                legend columns=2,
                draw=none,
                font=\tiny,
                inner sep=0pt,
                /tikz/every even column/.append style={
                    column sep=6pt
                }
            },
        ]

        \addplot[
            bar shift=0pt,
            fill=lococolor,
            draw=none
        ] coordinates {
            (0,37)
            (1,14)
            (2,14)
            (3,8)
            (4,3)
        };
        \addlegendentry{Locomotion}

        \addplot[
            bar shift=0pt,
            fill=manipcolor,
            draw=none
        ] coordinates {
            (5,34)
            (6,15)
            (7,14)
            (8,7)
            (9,3)
        };
        \addlegendentry{Manipulation}

        \addplot[
            bar shift=0pt,
            fill=wholecolor,
            draw=none
        ] coordinates {
            (10,28)
        };
        \addlegendentry{Whole-body}

        \addplot[
            bar shift=0pt,
            fill=horizoncolor,
            draw=none
        ] coordinates {
            (11,20)
        };
        \addlegendentry{Long-horizon}

        \end{axis}
    \end{tikzpicture}
    \caption{Number of tasks with each skill tag. A task can have multiple tags.}
    \label{fig:task_capabilities}
  \end{minipage}\hfill
  \begin{minipage}[t]{.445\linewidth}
    \centering\vspace{20pt}
    \def\durationHeight{4.74cm}
    \input{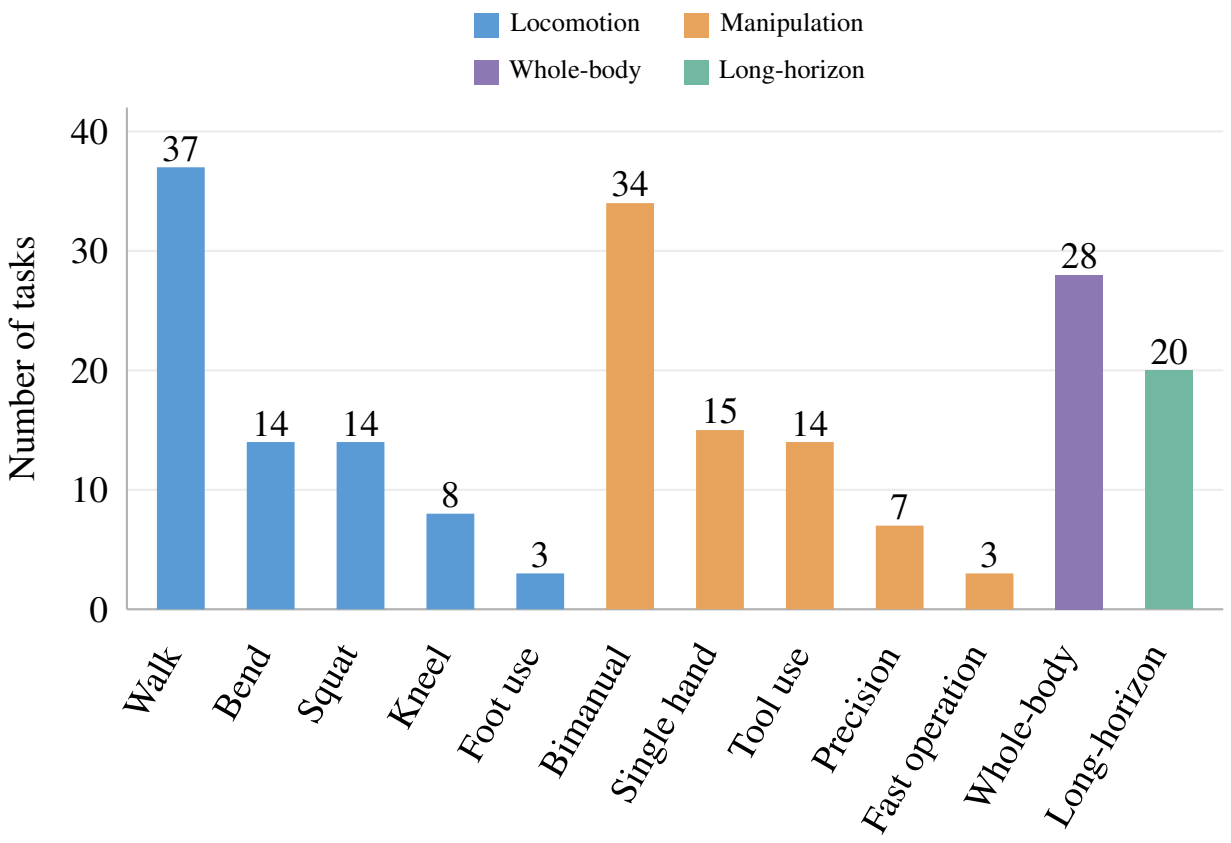}
\definecolor{durationblue}{HTML}{6BAED6}
\begin{tikzpicture}
  \begin{axis}[
    width=\linewidth, height=\durationHeight,
    ybar, bar width=19.6, enlarge x limits=false,
    xmin=0, xmax=\durationMax, xtick distance=20,
    ymin=0, ymax=20, ytick distance=5,
    xlabel={Mean demonstration duration (s)}, ylabel={Number of tasks},
    tick label style={font=\scriptsize}, label style={font=\scriptsize},
    xticklabel={\pgfmathprintnumber[assume math mode=true]{\tick}},
    yticklabel={\pgfmathprintnumber[assume math mode=true]{\tick}},
    tick style={draw=none}, axis x line*=bottom, axis y line*=left,
    axis line style={gray!60}, ymajorgrids, grid style={gray!18},
    nodes near coords={\pgfmathprintnumber[assume math mode=true]{\pgfplotspointmeta}},
    every node near coord/.append style={font=\scriptsize,text=black,inner sep=1pt}
  ]
    \addplot[fill=durationblue,draw=none] coordinates {\durationBins};
  \end{axis}
\end{tikzpicture}
\def\durationCaption{\caption{Mean demonstration duration for all \durationTasks{} tasks in 20-second bins. Each mean covers 200 demonstrations.}\label{fig:task_duration}}
    \vspace{15pt}
    \durationCaption
  \end{minipage}
\end{figure}

\noindent\textbf{Skills and task length.}
Of the 50 tasks, 37 involve walking and 34 involve bimanual
manipulation (Fig.~\ref{fig:task_capabilities}), and 27 combine both.
We assign \emph{Walk} when the robot's median horizontal range
across demonstrations is at least 1\,m.
\emph{Whole-body} requires coordinated hand, torso, and leg movements
during manipulation, such as lifting a box onto a shelf while
adjusting stance. Walking with a load or manipulating an object
while standing still does not qualify.

We label the main operation \emph{Single hand} if one hand performs
it and \emph{Bimanual} if both hands cooperate. \emph{Foot use}
involves interacting with an object using a foot, while
\emph{Tool use} involves using one object to act on another. We use \emph{Precision}
for actions requiring close alignment and \emph{Fast operation}
for actions with a deadline set by the scene, such as catching a falling
box. \emph{Long-horizon} tasks have at least six sub-stages or a mean
demonstration time of at least 60\,s (Fig.~\ref{fig:task_duration}).
Posture labels involve some judgment because the same task can
admit several strategies. To reach a low object, a robot
may lower its hips by bending both knees (\emph{Squat}), rest on
one or both knees (\emph{Kneel}), lean forward (\emph{Bend}), or
combine these postures.

\noindent\textbf{Randomization and generalization.}
Each task has two BHDDL variants. We use Problem~0 to collect
all demonstrations and test in-distribution generalization on
new trials. Under fixed lighting, it varies robot and object poses
and textures. Some tasks also vary object identities and counts.
For out-of-distribution evaluation, Problem~1 randomizes
lighting and introduces held-out textures in every task and new object
models in selected tasks. Problem~1 files and the held-out assets are not
released with the code; they serve as a holdout test for generalization.
Appendix Section~\ref{app:task_inventory} lists the randomized factors for
each task and variant.

\subsection{Policy Training and Evaluation}
\label{sec:policy}
\noindent\textbf{Observation and action spaces.}
By default, each visuomotor policy receives $224\times224$ RGB images
from the active ego camera and both wrist cameras, together with a 48-dimensional
proprioceptive state comprising body, hand, and neck joint positions
and the projected gravity vector. Language-conditioned policies also
receive the full-task instruction.
The policies predict sequences of 80-dimensional actions. Each action
combines a 64-dimensional SONIC motion token with two 7-dimensional
hand targets and a 2-dimensional neck target. The token jointly
specifies upper- and lower-body motion~\cite{luo2025sonic}, allowing
policies to coordinate walking, posture changes, and manipulation
without predicting a separate base velocity.

\noindent\textbf{Policy training.}
We train visuomotor policies by imitation learning, either on a single
task or jointly on all ten tasks in a scene. ACT uses an
ImageNet-pretrained ResNet-18 visual backbone. We adapt the
vision-language-action models from pretrained checkpoints.
For GR00T~N1.7, we freeze the vision and language backbones and
fine-tune the multimodal projector and action head. For $\pi_{0.5}$
and \mbox{Xiaomi-Robotics-1}, we reinitialize the projection layers whose
dimensions change for the G1 and fine-tune the models
(Appendix Section~\ref{app:policy_training}).

\noindent\textbf{Evaluation protocol.}
We evaluate each visuomotor policy in 20 randomized simulation trials
per task. Simulation pauses during inference. To allow retries and
recovery, we set the simulated time limit to five times the mean
demonstration duration for each task. We report two metrics. \emph{Success rate} is the fraction of
trials in which the policy completes all sub-stages in order, and
\emph{mean progress} is the average fraction of sub-stages completed
by the end of a trial (Sec.~\ref{sec:bhddl}).
We record simulator states throughout each trial for replay and
post-hoc failure analysis.

\section{Experiments}
\label{sec:experiments}
We use BEHAVIOR Humanoid to measure how well current policies perform
whole-body loco-manipulation and to identify what limits them.
We evaluate ACT~\cite{zhao2023act}, GR00T~N1.7~\cite{nvidia2025gr00tn1,nvidia2026gr00tn17},
$\pi_{0.5}$~\cite{black2025pi05}, and \mbox{Xiaomi-Robotics-1}~\cite{xiaomi2026xr1}
on 30 tasks across the restaurant, office, and supermarket scenes.
Our multi-task evaluation (Sec.~\ref{sec:multitask}) covers all
30 tasks, including 14 that require whole-body coordination and
12 with long horizons. Seven require both. Of the 15 tasks on which
we compare single-task and multi-task training (Sec.~\ref{sec:singletask}),
eight require whole-body coordination, seven have long horizons,
and four require both. The task \taskname{step\_on\_trash\_bin\_and\_throw\_trash} is the only one of the 30 tasks that involves foot use, and it falls
outside the 15-task subset.
Neither evaluation covers tasks tagged \emph{Fast operation}.
We also evaluate agentic policies built on GPT-6.3~Astra~\cite{openai2026gpt63astra} with SONIC~\cite{luo2025sonic} for whole-body control
(Sec.~\ref{sec:agents}). For the visuomotor policies, we run ablation studies on wrist cameras,
sub-stage instructions, and generalization to held-out objects
and textures under randomized lighting (Sec.~\ref{sec:ablations}),
and evaluate transfer to a physical G1 (Sec.~\ref{sec:sim2real}).
We will continue to add results for new policies to this report.

\bhneedspace{3\baselineskip}
\noindent\textbf{Checkpoint selection and compute.}
We evaluate each candidate checkpoint in 20 trials per task and select
the one with the highest success rate, breaking ties by mean progress.
For multi-task policies, we average both metrics over the ten tasks
in a scene and select one checkpoint for the entire scene. If a checkpoint
was evaluated more than once, each evaluation is a separate candidate,
and the reported results come from the same 20 trials used to select
the checkpoint.
Training the visuomotor policies reported in this paper used about 23,700 H200 GPU-hours, and evaluating them used about 4,500 L40S GPU-hours.

\subsection{Multi-Task Policies}
\label{sec:multitask}
For each scene, we train each model on 2,000 demonstrations,
200 per task. \mbox{Xiaomi-Robotics-1} leads in every scene (Table~\ref{tab:multitask}; per-task results in Appendix Section~\ref{app:multitask_per_task}), averaging 32.2\% success across tasks,
followed by $\pi_{0.5}$ (26.7\%), ACT (12.8\%), and GR00T~N1.7 (11.8\%).
All models perform best in the restaurant and worst in the office, which
contains five of the seven tasks requiring both whole-body
coordination and long-horizon execution.

\begin{table}[t]
  \centering
  \caption{Multi-task success rate / mean progress (\%) over 20 trials per policy per task. Each scene includes ten tasks. Appendix Section~\ref{app:multitask_per_task} lists the results for each task. Bold marks the highest success rate in each column. Xiaomi-Robotics-1 leads in every scene.}
  \label{tab:multitask}
  \footnotesize
  \setlength{\tabcolsep}{4pt}
  \begin{tabular}{lcccc}
    \toprule
    Policy & Restaurant & Office & Supermarket & Average \\
    \midrule
    ACT~\cite{zhao2023act} & 21.0 / 44.3 & 4.5 / 27.9 & 13.0 / 40.8 & 12.8 / 37.7 \\
    GR00T~N1.7~\cite{nvidia2026gr00tn17} & 15.5 / 39.2 & 9.0 / 35.0 & 11.0 / 39.7 & 11.8 / 38.0 \\
    $\pi_{0.5}$~\cite{black2025pi05} & 34.5 / 56.7 & 22.0 / 44.7 & 23.5 / 49.5 & 26.7 / 50.3 \\
    Xiaomi-Robotics-1~\cite{xiaomi2026xr1} & \best{35.5 / 56.3} & \best{26.5 / 52.9} & \best{34.5 / 59.5} & \best{32.2 / 56.2} \\
    \bottomrule
  \end{tabular}
\end{table}

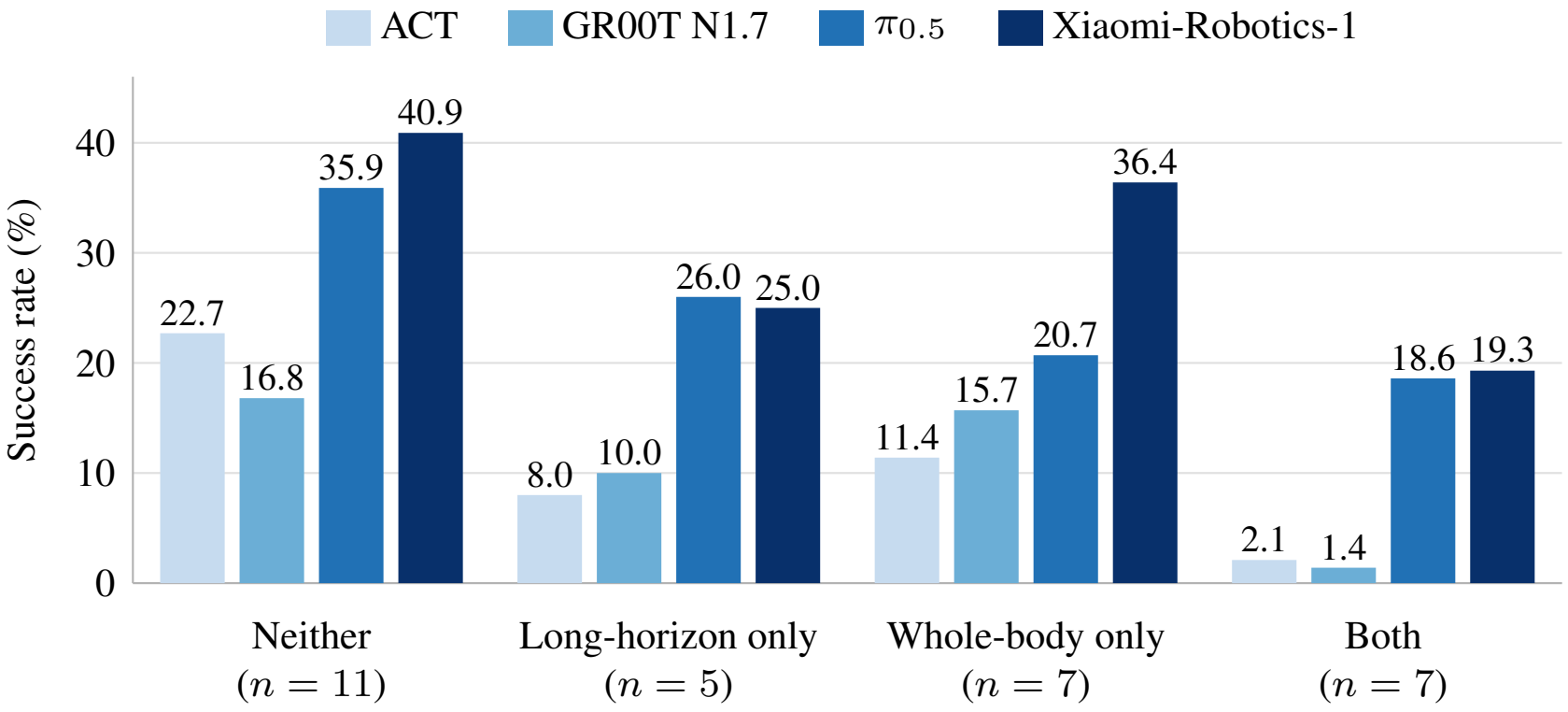
\begin{figure}[t]
  \centering
  \definecolor{mtlight}{HTML}{C6DBEF}
  \definecolor{mtmid}{HTML}{6BAED6}
  \definecolor{mtdeep}{HTML}{2171B5}
  \definecolor{mtdark}{HTML}{08306B}
  \sbox0{\begin{tikzpicture}
    \begin{axis}[
      scale only axis, width=288pt, height=102pt,
      ybar=3pt, bar width=13pt,
      xmin=-0.5, xmax=3.5, ymin=0, ymax=46,
      xtick={0,1,2,3},
      xticklabels={{Neither\\($n=11$)},{Long-horizon only\\($n=5$)},
                   {Whole-body only\\($n=7$)},{Both\\($n=7$)}},
      xticklabel style={font=\fontsize{8}{9.5}\selectfont,align=center},
      ylabel={Success rate (\%)}, ylabel style={font=\footnotesize},
      ytick={0,10,20,30,40},
      yticklabel={\pgfmathprintnumber[assume math mode=true]{\tick}},
      yticklabel style={font=\footnotesize},
      axis x line*=bottom, axis y line*=left,
      axis line style={gray!60}, tick style={draw=none},
      ymajorgrids=true, grid style={gray!24},
      nodes near coords={\pgfmathprintnumber[assume math mode=true,fixed,
        fixed zerofill,precision=1]{\pgfplotspointmeta}},
      every node near coord/.append style={font=\fontsize{7.5}{9}\selectfont,inner sep=1.4pt,text=black},
      legend style={at={(0.5,1.04)},anchor=south,legend columns=4,
                    draw=none,font=\footnotesize,inner sep=0pt,
                    /tikz/every even column/.append style={column sep=8pt}},
      legend image code/.code={\fill[#1] (0,-3.5pt) rectangle (9pt,3.5pt);},
    ]
      \addplot[fill=mtlight,draw=none] coordinates {(0,22.7) (1,8.0) (2,11.4) (3,2.1)};
      \addplot[fill=mtmid,draw=none]   coordinates {(0,16.8) (1,10.0) (2,15.7) (3,1.4)};
      \addplot[fill=mtdeep,draw=none]  coordinates {(0,35.9) (1,26.0) (2,20.7) (3,18.6)};
      \addplot[fill=mtdark,draw=none]  coordinates {(0,40.9) (1,25.0) (2,36.4) (3,19.3)};
      \legend{ACT,GR00T~N1.7,$\pi_{0.5}$,Xiaomi-Robotics-1}
    \end{axis}
  \end{tikzpicture}}\leavevmode\ifdim\wd0>\linewidth \resizebox{\linewidth}{!}{\copy0}\else\copy0\fi\par
  \caption{Multi-task success rates by \emph{Whole-body} and
    \emph{Long-horizon} tags ($n$ tasks, 20 trials per policy per task).
    Groups differ in scene composition and may include other skill tags.}
  \label{fig:multitask_requirements}
\end{figure}

We group tasks by their \emph{Whole-body} and \emph{Long-horizon} tags
(Sec.~\ref{sec:tasks}). All four policies perform worst on tasks with
both tags (Fig.~\ref{fig:multitask_requirements}). Most of the lead of \mbox{Xiaomi-Robotics-1} comes from the seven
whole-body tasks without the long-horizon tag, where it reaches 36.4\%
success against 20.7\% for $\pi_{0.5}$. These tasks account for 22 of
its 33 additional successes. On the seven tasks with both tags, the two policies are nearly tied, 19.3\% versus 18.6\%, a difference of one
success in 140 trials per policy.
Across all 12 long-horizon tasks, both policies succeed in 52 of
240 trials (21.7\%) with similar mean progress (46.2\% and 46.1\%).

Within the seven tasks tagged both \emph{Whole-body} and \emph{Long-horizon},
success is substantially lower on the three tasks that also require tool use.
Across the four policies, only 4 of 240 trials succeed on these three tasks,
compared with 54 of 320 on the other four. \taskname{pour\_trash\_from\_trash\_bin\_into\_trash\_cart} and \taskname{make\_coffee}
illustrate this gap. Both tasks take operators about 155 seconds on average (154.7 and 155.9)
and span ten and eleven sub-stages, respectively (Appendix Section~\ref{app:task_inventory}).
Yet the four policies succeed in 15 of 80 trials on
\taskname{pour\_trash\_from\_trash\_bin\_into\_trash\_cart} and in only one of 80 trials on
\taskname{make\_coffee}, which requires fine
manipulation such as tamping grounds, attaching a portafilter, and placing
a mug.

\begin{figure}[!ht]
  \centering
  \includegraphics[width=\linewidth]{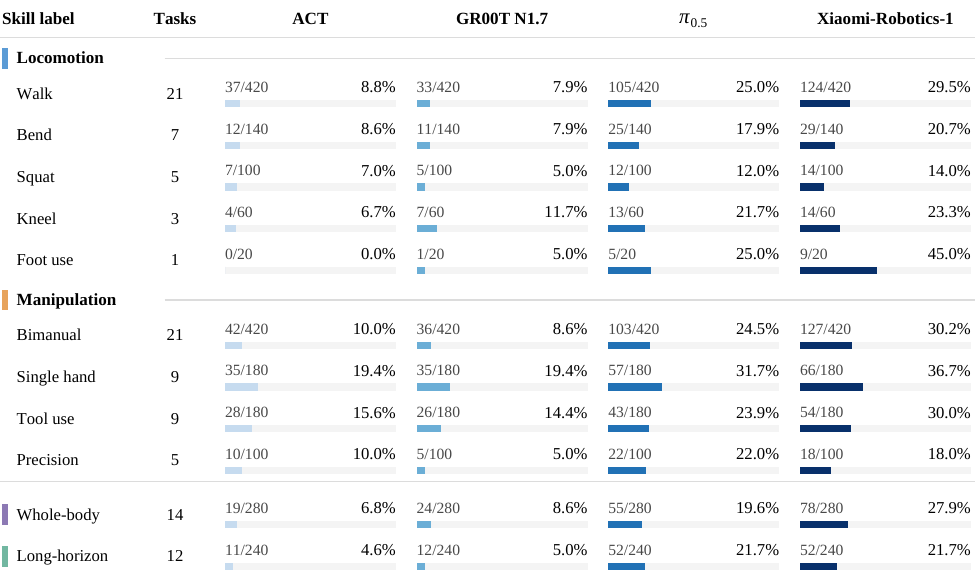}
  \caption{\textbf{Multi-task success by skill label.} Each policy runs 20 trials on each of 30 tasks. Each cell reports successes / trials and the success rate. All bars span 0--100\%. Tasks can carry multiple labels. None of these 30 tasks has the \emph{Fast operation} label. Only one requires foot use.}
  \label{fig:multitask-skills}
\end{figure}
\bhneedspace{3\baselineskip}
\noindent\textbf{Success by skill.}
The four policies show similar strengths and weaknesses across skills
(Fig.~\ref{fig:multitask-skills}). Each succeeds more often on single-hand
tasks than on bimanual tasks, with gaps of 6.4--10.9 percentage points.
All four fall below their own 30-task averages on tasks requiring
precision and on those involving complex whole-body motions.

\subsection{Single-Task Policies}
\label{sec:singletask}
We compare single-task and multi-task training on 15 tasks, five per
scene. Both settings use the same 200 demonstrations of the target task, and multi-task training adds the 1,800 demonstrations of the other nine tasks in the scene.
With single-task training, all four models succeed in fewer than
one trial in five on average, and the best of them, $\pi_{0.5}$, reaches
16.3\% (Table~\ref{tab:singletask}). Its lead over \mbox{Xiaomi-Robotics-1}
comes from two tasks, \taskname{flip\_patty} and
\taskname{pick\_grocery\_from\_right\_shelf\_to\_cart}. On the other 13 tasks, the two
models are nearly tied. Single-task training thus separates the models
far less than multi-task training does.

Multi-task training raises mean success for every model
(Fig.~\ref{fig:training_delta}), but the gains are uneven. $\pi_{0.5}$
and \mbox{Xiaomi-Robotics-1} roughly double their success rates, to
31.7\% and 33.3\%, and improve on most of the 15 tasks. ACT and
GR00T~N1.7 improve on fewer than half of the tasks, with no change on
their median task. Multi-task data thus widens the gap between the two
leading models and the rest.

Whole-body tasks show the largest relative improvement from a low baseline.
Across the four models, success more than doubles on the eight whole-body
tasks (7.8\% to 17.2\%) and rises by about 60\% on the other seven
(17.7\% to 28.0\%). The absolute gains are similar at 9.4 and 10.4
percentage points, respectively. $\pi_{0.5}$ and \mbox{Xiaomi-Robotics-1}
account for almost all of the gain on whole-body tasks.
Long-horizon tasks gain at a similar rate to the other tasks.

With multi-task training, $\pi_{0.5}$ succeeds at least once on all 15 tasks, but succeeds in at least half of the 20 trials on only four.
\mbox{Xiaomi-Robotics-1} succeeds at least once on 14 tasks and reaches the same 50\% threshold on four.
Neither ACT nor GR00T~N1.7 reaches this threshold on any task.
Even choosing the best model for each task brings the count to only six of 15.
GR00T~N1.7 illustrates how the mean can obscure a loss of coverage.
Its average success rate rises, yet it gains a first success on one task and loses all successes on four others.
Training on other tasks may help policies reuse skills such as
grasping and adjusting posture or reduce overfitting to the 200
target-task demonstrations. We cannot disentangle these effects
because data volume, diversity, and training budgets all vary
across settings (Appendix Section~\ref{app:policy_training}).

\begin{table}[!htbp]
  \centering
  \caption{Single-task success rate / mean progress (\%) over 20 trials per policy per task. Bold marks the highest success rate in each single-task row, with ties broken by mean progress.
  The last row shows how the multi-task policies in Table~\ref{tab:multitask} perform on the same 15 tasks. Multi-task training roughly doubles success for $\pi_{0.5}$ and Xiaomi-Robotics-1 (last row).}
  \label{tab:singletask}
  \footnotesize
  \setlength{\tabcolsep}{4pt}
  \begin{tabular}{lcccc}
    \toprule
    Task & ACT~\cite{zhao2023act} & GR00T~N1.7~\cite{nvidia2026gr00tn17} & $\pi_{0.5}$~\cite{black2025pi05} & Xiaomi-Robotics-1~\cite{xiaomi2026xr1} \\
    \midrule
    \multicolumn{5}{l}{\textbf{Restaurant}} \\
    flip\_patty & 30.0 / 47.5 & 20.0 / 41.3 & \best{60.0 / 73.8} & 40.0 / 61.3 \\
    scoop\_ice\_into\_shaker & \best{25.0 / 58.3} & 15.0 / 53.3 & 0.0 / 40.0 & 10.0 / 60.0 \\
    make\_soup & 20.0 / 42.5 & 5.0 / 39.2 & \best{30.0 / 49.2} & 15.0 / 40.0 \\
    serve\_dish & 0.0 / 15.0 & 0.0 / 7.5 & 0.0 / 22.5 & \best{15.0 / 22.5} \\
    shake\_cocktail & 0.0 / 21.4 & 0.0 / 13.2 & \best{0.0 / 31.4} & 0.0 / 25.0 \\
    \cmidrule(lr){1-5}
    Restaurant average & 15.0 / 36.9 & 8.0 / 30.9 & \best{18.0 / 43.4} & 16.0 / 41.8 \\
    \midrule
    \multicolumn{5}{l}{\textbf{Office}} \\
    heat\_meal\_box & 20.0 / 30.0 & 20.0 / 41.7 & 25.0 / 37.9 & \best{35.0 / 43.3} \\
    load\_paper\_to\_printer & 5.0 / 21.7 & \best{5.0 / 27.5} & 5.0 / 25.0 & 5.0 / 25.0 \\
    open\_door\_and\_put\_folder\_on\_the\_desk & 0.0 / 13.3 & \best{10.0 / 30.0} & 5.0 / 24.2 & 0.0 / 20.8 \\
    pick\_up\_stapler\_from\_ground\_and\_put\_on\_desk & 0.0 / 30.0 & \best{25.0 / 45.0} & 15.0 / 35.0 & 15.0 / 38.3 \\
    pour\_trash\_from\_trash\_bin\_into\_trash\_cart & 5.0 / 40.0 & 10.0 / 39.5 & \best{20.0 / 51.5} & 15.0 / 43.0 \\
    \cmidrule(lr){1-5}
    Office average & 6.0 / 27.0 & \best{14.0 / 36.7} & 14.0 / 34.7 & 14.0 / 34.1 \\
    \midrule
    \multicolumn{5}{l}{\textbf{Supermarket}} \\
    load\_grocery\_from\_storage\_to\_freezer\_shelf & 0.0 / 15.4 & 0.0 / 13.1 & \best{0.0 / 17.3} & 0.0 / 10.6 \\
    checkout\_grocery\_at\_self\_checkout\_counter & \best{30.0 / 40.0} & 0.0 / 5.0 & 10.0 / 12.5 & 15.0 / 25.0 \\
    pick\_grocery\_from\_right\_shelf\_to\_cart & 15.0 / 37.5 & 10.0 / 45.0 & \best{50.0 / 57.5} & 35.0 / 50.0 \\
    pick\_grocery\_from\_refrigerator\_low\_level\_to\_cart & 0.0 / 21.0 & \best{5.0 / 38.0} & 5.0 / 31.0 & 5.0 / 26.0 \\
    pick\_produce\_from\_shelf\_to\_bucket & 0.0 / 18.3 & 10.0 / 28.3 & \best{20.0 / 43.3} & 10.0 / 25.0 \\
    \cmidrule(lr){1-5}
    Supermarket average & 9.0 / 26.4 & 5.0 / 25.9 & \best{17.0 / 32.3} & 13.0 / 27.3 \\
    \midrule
    Overall average & 10.0 / 30.1 & 9.0 / 31.2 & \best{16.3 / 36.8} & 14.3 / 34.4 \\
    \midrule
    Multi-task, same tasks & 13.3 / 35.5 & 10.7 / 36.1 & 31.7 / 52.8 & 33.3 / 56.0 \\
    \bottomrule
  \end{tabular}
\end{table}

\begin{figure}[!tp]
  \centering
  \footnotesize
  \definecolor{deltagain}{HTML}{08519C}
  \definecolor{deltaloss}{HTML}{B0372D}
  \newcommand{\successdelta}[1]{\ifnum#1=0\relax
      0\else
      \ifnum#1>0\relax
        \cellcolor{deltagain!\number\numexpr2*#1\relax!white}\ifnum#1>30\relax\color{white}\fi
        +#1\else
        \cellcolor{deltaloss!\number\numexpr-2*#1\relax!white}$-$\number\numexpr-#1\relax
      \fi
    \fi}
  \setlength{\tabcolsep}{4pt}
  \renewcommand{\arraystretch}{1.08}
  \sbox0{\begin{tabular}{lcccc}
      \toprule
      Task & \makebox[3em]{ACT} & GR00T~N1.7 & \makebox[3em]{$\pi_{0.5}$} & Xiaomi-Robotics-1 \\
      \midrule
      flip\_patty & \successdelta{15} & \successdelta{10} & \successdelta{5} & \successdelta{20} \\
      scoop\_ice\_into\_shaker & \successdelta{10} & \successdelta{-15} & \successdelta{50} & \successdelta{25} \\
      make\_soup & \successdelta{-10} & \successdelta{5} & \successdelta{25} & \successdelta{30} \\
      serve\_dish & \successdelta{0} & \successdelta{0} & \successdelta{15} & \successdelta{-5} \\
      shake\_cocktail & \successdelta{0} & \successdelta{0} & \successdelta{5} & \successdelta{15} \\
      \midrule
      heat\_meal\_box & \successdelta{-5} & \successdelta{10} & \successdelta{25} & \successdelta{15} \\
      load\_paper\_to\_printer & \successdelta{-5} & \successdelta{0} & \successdelta{25} & \successdelta{5} \\
      open\_door\_and\_put\_folder\_on\_the\_desk & \successdelta{0} & \successdelta{-10} & \successdelta{25} & \successdelta{45} \\
      pick\_up\_stapler\_from\_ground\_and\_put\_on\_desk & \successdelta{0} & \successdelta{5} & \successdelta{-5} & \successdelta{20} \\
      pour\_trash\_from\_trash\_bin\_into\_trash\_cart & \successdelta{10} & \successdelta{-10} & \successdelta{15} & \successdelta{10} \\
      \midrule
      load\_grocery\_from\_storage\_to\_freezer\_shelf & \successdelta{0} & \successdelta{0} & \successdelta{5} & \successdelta{0} \\
      checkout\_grocery\_at\_self\_checkout\_counter & \successdelta{-20} & \successdelta{10} & \successdelta{30} & \successdelta{35} \\
      pick\_grocery\_from\_right\_shelf\_to\_cart & \successdelta{15} & \successdelta{10} & \successdelta{-5} & \successdelta{25} \\
      pick\_grocery\_from\_refrigerator\_low\_level\_to\_cart & \successdelta{20} & \successdelta{-5} & \successdelta{20} & \successdelta{20} \\
      pick\_produce\_from\_shelf\_to\_bucket & \successdelta{20} & \successdelta{15} & \successdelta{-5} & \successdelta{25} \\
      \bottomrule
    \end{tabular}}\leavevmode
  \ifdim\wd0>\linewidth \resizebox{\linewidth}{!}{\copy0}\else\copy0\fi\par
  \caption{Change in success rate from single-task to multi-task
    training, in percentage points. Blue indicates gains and red indicates
    declines. Tasks follow the order in Table~\ref{tab:singletask}.
    One additional success in 20 trials corresponds to five percentage points.}
  \label{fig:training_delta}
\end{figure}

\bhneedspace{6\baselineskip}
\subsection{Agentic Policies}
\label{sec:agents}
We evaluate two GPT-6.3~Astra agents on the G1 across three tasks. As in the
visuomotor evaluation, we pause simulation during inference and enforce the same
task-specific time limits.

\noindent\textbf{Vanilla agent and RAX.}
Both agents use SONIC~\cite{luo2025sonic} for whole-body control but
differ in when they call GPT-6.3~Astra.
The vanilla agent~\cite{zhang2026unexpected} queries the model at every turn. It sees
the two latest active ego camera images and the robot state and calls one of three tools we provide: set
whole-body IK targets for SONIC, get 3D points from depth, or give up.
RAX~\cite{huang2026rax} uses GPT-6.3~Astra as a coding agent that explores each task through MCP tools
and then submits a program. We port only its simulator interface and disable its online Gemini
tool. During exploration, the agent stays in the loop, with tools, memory across episodes, the
sub-stage conditions, three expert demonstrations, and a report of completed sub-stages after
each episode. Exploration uses layouts disjoint from the test layouts and includes rehearsals of the
program. At test time, the frozen program runs on new layouts without further calls to GPT-6.3~Astra.

\begin{table}[t]
  \centering
  \caption{Agentic policies on three tasks, both with SONIC. Test results use 20 trials per
  agent per task. RAX exploration includes rehearsals and is excluded from the test results.
  Tokens count GPT-6.3~Astra input and output.}
  \label{tab:agents}
  \footnotesize
  \setlength{\tabcolsep}{4pt}
  \begin{tabular}{lccc}
    \toprule
     & \hyperlink{item-06}{Checkout} & \hyperlink{item-20}{Stapler} & \hyperlink{item-22}{Flip Patty} \\
    \midrule
    \multicolumn{4}{l}{\textit{Test: success / progress (\%)}} \\
    Vanilla~\cite{zhang2026unexpected} & 10.0 / 39.7 & 0.0 / 18.3 & 0.0 / 21.2 \\
    RAX~\cite{huang2026rax} & 25.0 / 56.7 & 0.0 / 31.7 & 0.0 / 36.3 \\
    \midrule
    \multicolumn{4}{l}{\textit{RAX exploration}} \\
    Success / progress (\%) & 18.6 / 58.3 & 7.1 / 37.6 & 1.3 / 28.8 \\
    Episodes & 70 & 70 & 78 \\
    \midrule
    \multicolumn{4}{l}{\textit{Tokens (M)}} \\
    Vanilla, 20 test trials & 49 & 35 & 58 \\
    RAX, exploration & 636 & 1,436 & 1,527 \\
    \bottomrule
  \end{tabular}
\end{table}

\noindent\textbf{Results.}
We test both agents on three tasks, with 20 trials per task (Table~\ref{tab:agents}).
The vanilla agent succeeds in 2 of 60 trials (3.3\%) and RAX in 5 (8.3\%).
On \taskname{checkout\_grocery\_at\_checkout\_counter}, the vanilla agent
succeeds in 10\% of trials and RAX in 25\%. Neither agent succeeds on
\taskname{pick\_up\_stapler\_from\_ground\_and\_put\_on\_desk} or
\taskname{flip\_patty} at test time.

The vanilla agent has no walking or kneeling skills, so it must build every step
from foot and pelvis targets, which SONIC tracks poorly. It therefore reaches from
too far away and gives up as tracking errors accumulate. Its bottleneck is thus
whole-body control.

With the agent in the loop during exploration, RAX succeeds in 18.6\% of episodes on
\taskname{checkout\_grocery\_at\_checkout\_counter}, 7.1\% on
\taskname{pick\_up\_stapler\_from\_ground\_and\_put\_on\_desk}, and 1.3\% on
\taskname{flip\_patty}. The agent learns to compensate for SONIC's tracking errors and
finds motions that human teleoperation cannot perform. Our teleoperators kneel to pick
up the stapler, whereas the agent learns to squat. Yet all of its successes on the
stapler and patty tasks come from exploration, and the frozen program completes
neither task at test time. For whole-body control, a frozen program is therefore not
enough, and the agent needs to stay in the loop.
Exploration also makes RAX far more expensive to run. Its exploration uses 636M--1,527M
tokens per task, over 98\% of them cached input, compared with 35M--58M for the 20 vanilla
test trials.

\subsection{Ablations}
\label{sec:ablations}
Each ablation compares a variant with the single-task baseline on
five tasks from Table~\ref{tab:singletask}, with 20 trials per task
and policy in each setting. The three studies use different task
subsets, so their baseline scores differ (Table~\ref{tab:studies}).

\noindent\textbf{Wrist cameras.}
We retrain each policy with the active ego camera alone to measure the
benefit of close-up views of the hands and objects. Adding wrist
cameras raises mean success by 7 percentage points for ACT, 4 for
$\pi_{0.5}$, and 10 for \mbox{Xiaomi-Robotics-1}, while GR00T~N1.7 drops
from 23\% to 11\% (Table~\ref{tab:studies}).
The effects vary across tasks. ACT improves on all five tasks
and $\pi_{0.5}$ on four. \mbox{Xiaomi-Robotics-1} also improves on
four tasks, including \taskname{flip\_patty} (5\% to 40\%), but its
success rate on \taskname{pick\_grocery\_from\_right\_shelf\_to\_cart} falls from
65\% to 35\%.

GR00T~N1.7 performs better with the active ego camera alone on all five
tasks. Its pretraining data included multiple views on other robots
but only the ego view on the G1~\cite{nvidia2026gr00tn17}.
With frozen vision and language backbones and only 200 demonstrations
per task, the model may struggle to adapt to the G1's wrist views.
We include wrist cameras by default because they improve average
success for most policies, although their value depends on both
the policy and the task.

\noindent\textbf{Full-task vs.\ sub-stage instructions.}
To test whether specifying the next step improves task completion,
we retrain each of the three language-conditioned policies with
sub-stage instructions. During evaluation, the simulator supplies
the instruction for the current sub-stage and advances to the next
one when its completion criteria are met.
Across the five tasks, mean success with sub-stage instructions
rises from 10\% to 15\% for GR00T~N1.7 and falls from 26\% to 20\%
for $\pi_{0.5}$ and from 22\% to 17\% for \mbox{Xiaomi-Robotics-1}
(Table~\ref{tab:studies}). Mean progress changes by at most 2.5
percentage points. If planning were the main difficulty, sub-stage
instructions should help most on long-horizon tasks. Yet on the three
long-horizon tasks, the policies together succeed in 29 of 180 trials with full-task instructions
and 28 of 180 with sub-stage instructions. All three policies improve
on the four-step \taskname{checkout\_grocery\_at\_self\_checkout\_counter} task.

The five-task averages are dominated by \taskname{flip\_patty}, where sub-stage instructions cut success from 60\% to 20\% for $\pi_{0.5}$ and from 40\% to 5\% for \mbox{Xiaomi-Robotics-1}. Across the other
four tasks, sub-stage instructions improve mean success for all
three policies, by 2.5 percentage points for $\pi_{0.5}$ and
\mbox{Xiaomi-Robotics-1} and 3.8 points for GR00T~N1.7.

\begin{figure}[!htbp]
  \centering
  \includegraphics[width=\linewidth]{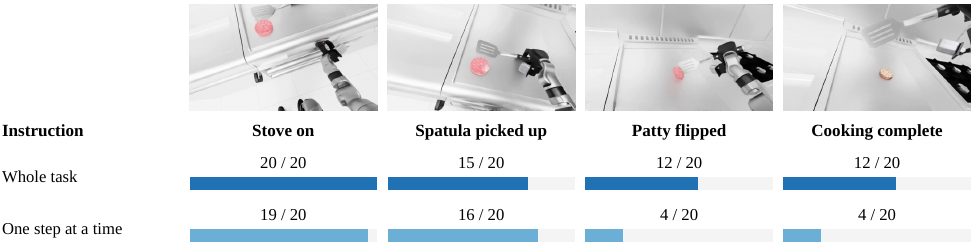}
  \caption{\textbf{The gap opens after grasping the spatula.} Frames illustrate a \taskname{flip\_patty} demonstration. Bars show how many of 20 trials reached each stage for each $\pi_{0.5}$ policy.}
  \label{fig:evidence-spatula}
\end{figure}
Both $\pi_{0.5}$ policies pick up the spatula at similar rates (Fig.~\ref{fig:evidence-spatula}).
After pickup, the full-task policy flips the patty in 12 of 15 trials and the sub-stage policy in 4 of 16.
In 11 of those 16 trials, we detect no lift of the patty from the stove.
Every successful flip leads to task completion.
For this task, providing the next objective still leaves the challenge of using the tool.
We trained the two versions separately, so variation between training runs may also contribute to the gap.

\bhneedspace{4\baselineskip}
\noindent\textbf{Generalization.}
We test the same single-task checkpoints on seven familiar tasks under training (Problem~0) and held-out (Problem~1) conditions (Sec.~\ref{sec:tasks}).
Table~\ref{tab:studies} covers the five tasks where at least one policy reaches 15\% success on Problem~0.
Problem~1 changes textures and lighting on all five, groceries in \taskname{pick\_grocery\_from\_right\_shelf\_to\_cart}, and plates in \taskname{serve\_dish}.

\mbox{Xiaomi-Robotics-1} overtakes $\pi_{0.5}$ under held-out conditions.
Mean success falls from 25\% to 5\% for $\pi_{0.5}$ and from 23\% to 14\%
for \mbox{Xiaomi-Robotics-1}, which also achieves higher mean progress
than $\pi_{0.5}$ on all five tasks under Problem~1.
$\pi_{0.5}$ loses its lead on both tasks that drove its advantage (Sec.~\ref{sec:singletask}), flipping a patty and picking groceries from the right shelf.
Across these two tasks, successes fall from 22 to 4 for $\pi_{0.5}$ and from 15 to 9 for \mbox{Xiaomi-Robotics-1} in 40 trials per condition.
On \taskname{flip\_patty}, where only the lighting changes, $\pi_{0.5}$ drops from 60\% to 15\%.

Including \taskname{load\_paper\_to\_printer} and \taskname{open\_door\_and\_put\_folder\_on\_the\_desk} preserves this pattern.
Across all seven tasks (140 trials per policy per condition), success falls from 10.7\% to 1.4\% for ACT, 12.1\% to 7.1\% for GR00T~N1.7, 19.3\% to 3.6\% for $\pi_{0.5}$, and 17.1\% to 10.7\% for \mbox{Xiaomi-Robotics-1}.

\definecolor{deltaup}{HTML}{08519C}
\definecolor{deltadown}{HTML}{B0372D}
\providecommand{\dup}[1]{\,{\scriptsize\textcolor{deltaup}{(+#1)}}}
\providecommand{\ddown}[1]{\,{\scriptsize\textcolor{deltadown}{($-$#1)}}}
\begin{table}[!htbp]
  \centering
  \caption{Ablations. Success rate / mean progress (\%) on five tasks per study.
  Parentheses show the change in success rate in percentage points relative to the first column of each study.
  ACT takes no language input. Wrist cameras help three of four policies, sub-stage instructions change success little, and the held-out variant lowers success for every policy.}
  \label{tab:studies}
  \footnotesize
  \setlength{\tabcolsep}{2.5pt}
  \fittable{\begin{tabular}{lcccccc}
    \toprule
    & \multicolumn{2}{c}{Camera} & \multicolumn{2}{c}{Language} & \multicolumn{2}{c}{Generalization} \\
    \cmidrule(lr){2-3} \cmidrule(lr){4-5} \cmidrule(lr){6-7}
    Policy & Ego + wrists & Ego only & Full-task & Sub-stage & Problem 0 & Problem 1 \\
    \midrule
    ACT~\cite{zhao2023act} & 23.0 / 39.5 & 16.0 / 39.0\ddown{7.0} & -- & -- & 14.0 / 37.7 & 2.0 / 17.0\ddown{12.0} \\
    GR00T~N1.7~\cite{nvidia2026gr00tn17} & 11.0 / 34.4 & 23.0 / 39.8\dup{12.0} & 10.0 / 30.9 & 15.0 / 33.4\dup{5.0} & 14.0 / 38.4 & 9.0 / 34.0\ddown{5.0} \\
    $\pi_{0.5}$~\cite{black2025pi05} & 35.0 / 46.2 & 31.0 / 49.6\ddown{4.0} & 26.0 / 39.7 & 20.0 / 39.9\ddown{6.0} & 25.0 / 45.8 & 5.0 / 27.3\ddown{20.0} \\
    Xiaomi-Robotics-1~\cite{xiaomi2026xr1} & 28.0 / 43.9 & 18.0 / 37.0\ddown{10.0} & 22.0 / 38.9 & 17.0 / 37.8\ddown{5.0} & 23.0 / 46.4 & 14.0 / 41.8\ddown{9.0} \\
    \bottomrule
  \end{tabular}}
\end{table}

\setlength{\intextsep}{6pt plus 2pt minus 1pt}
\setlength{\textfloatsep}{10pt plus 2pt minus 1pt}
\subsection{Sim-to-Real}
\label{sec:sim2real}
We test three tasks in a meeting room and its simulated replica (Fig.~\ref{fig:sim2real_tasks}). We reconstruct the room
using the Humanoid Everywhere pipeline~\cite{wang2026humanoideverywhere} and 3D Gaussian Splatting (3DGS)~\cite{kerbl2023gaussians}.
To match the physical G1, we use only the RealSense D435i ego camera and omit the two neck joints.
For each task, we train GR00T~N1.7 and \mbox{Xiaomi-Robotics-1} on 200 demonstrations and evaluate each
policy in 20 simulated trials and up to ten real-world trials.

\begin{figure}[!htbp]
  \centering
  \ifdim\linewidth>400pt\footnotesize\else\scriptsize\fi
  \setlength{\tabcolsep}{0pt}
  \newcommand{\simrealw}{0.24\linewidth}
  \begin{tabular}{@{}l@{\hspace{.012\linewidth}}c@{\hspace{.009\linewidth}}c@{\hspace{.009\linewidth}}c@{}}
    & \textbf{Collect into basket} & \textbf{Throw into pedal bin} & \textbf{Put into drawer} \\[4pt]
    \textbf{Simulation} &
    \raisebox{-.5\height}{\includegraphics[width=\simrealw,trim=0 21.59bp 0 21.59bp,clip]{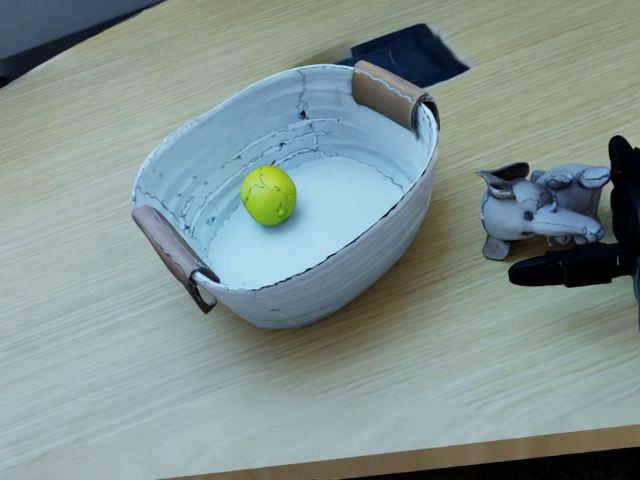}} &
    \raisebox{-.5\height}{\includegraphics[width=\simrealw,trim=0 21.59bp 0 21.59bp,clip]{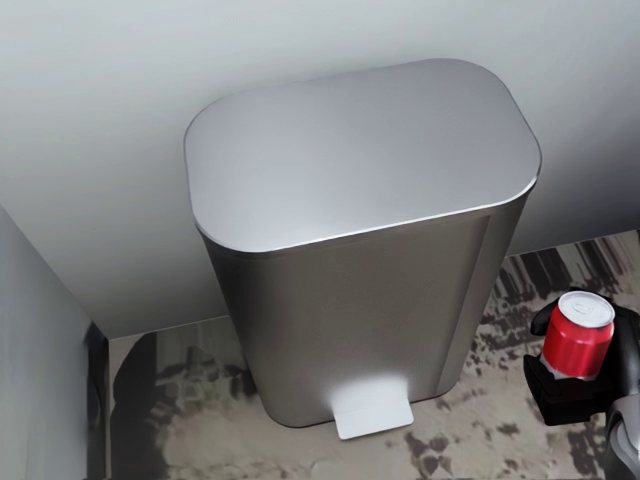}} &
    \raisebox{-.5\height}{\includegraphics[width=\simrealw,trim=0 21.59bp 0 21.59bp,clip]{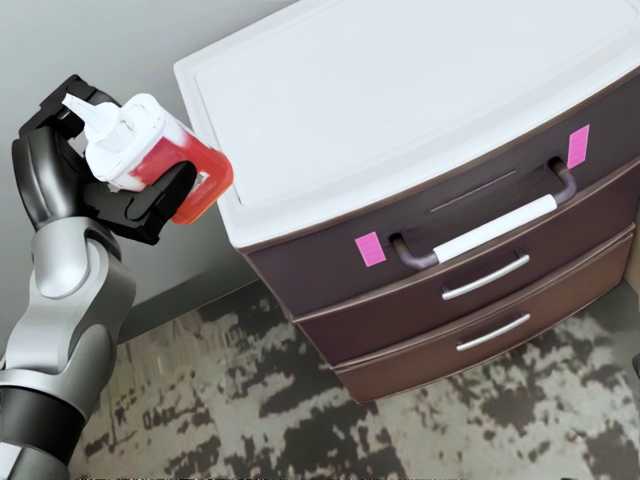}} \\\noalign{\vskip 3pt}
    \textbf{Real world} &
    \raisebox{-.5\height}{\includegraphics[width=\simrealw]{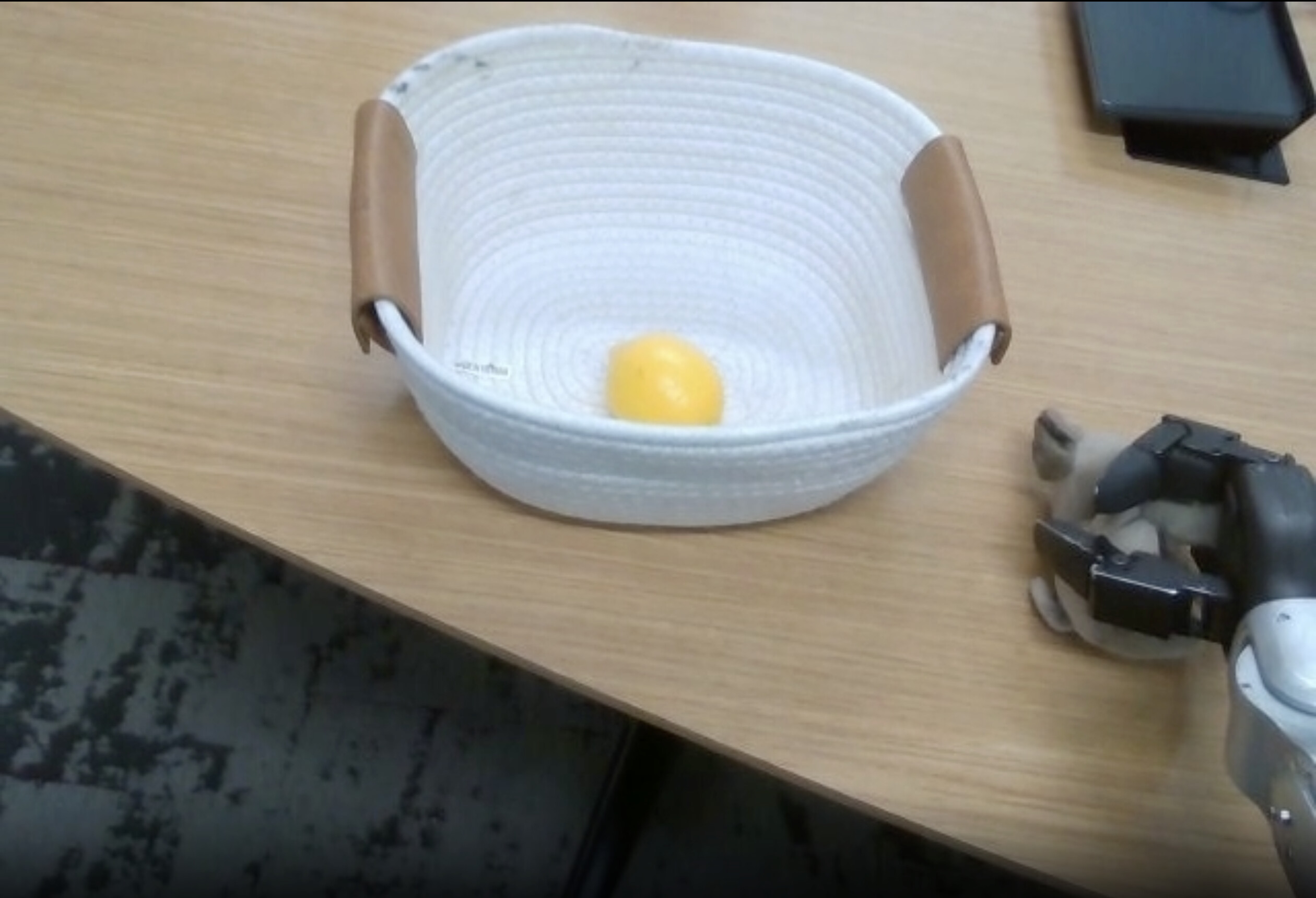}} &
    \raisebox{-.5\height}{\includegraphics[width=\simrealw]{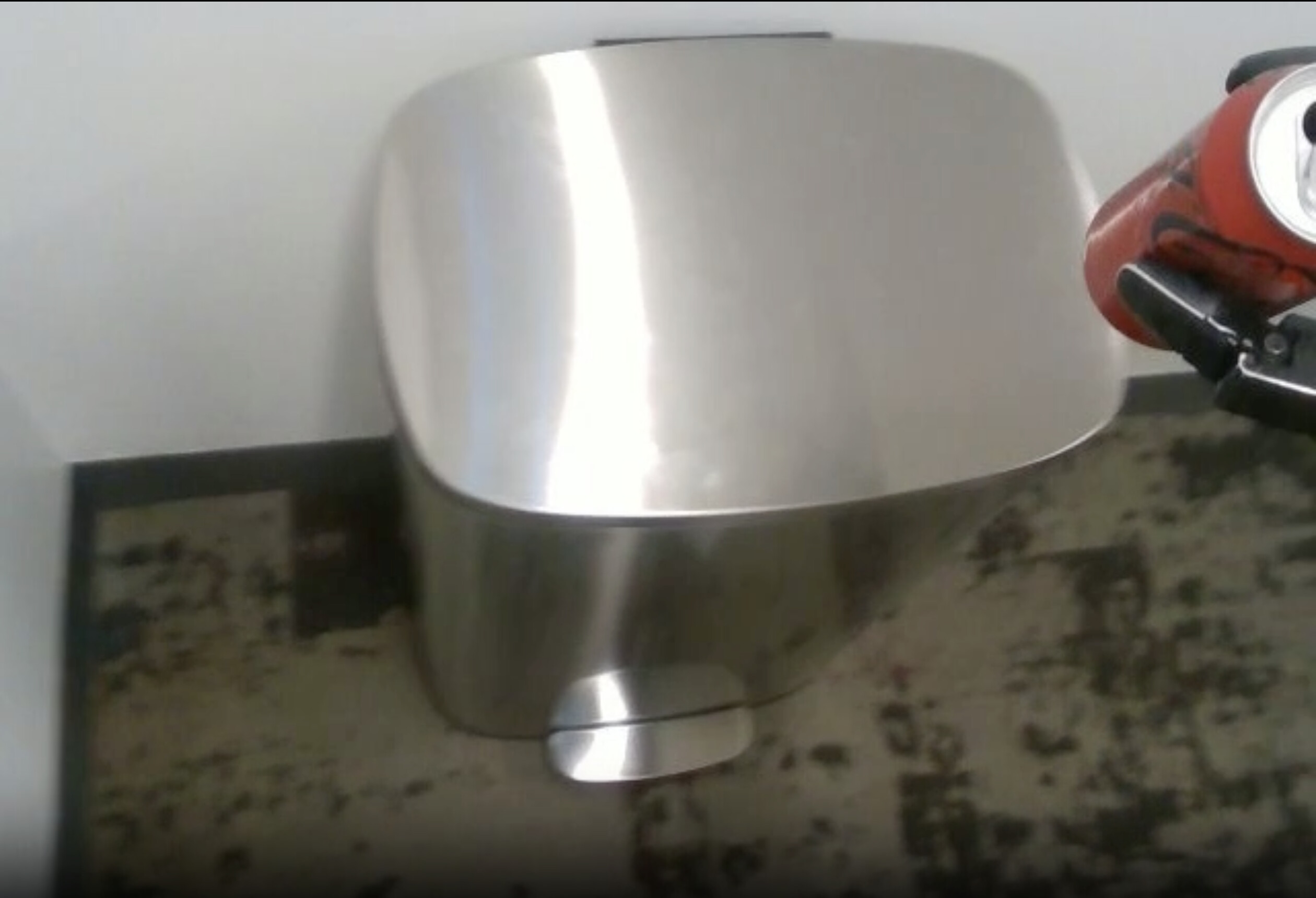}} &
    \raisebox{-.5\height}{\includegraphics[width=\simrealw]{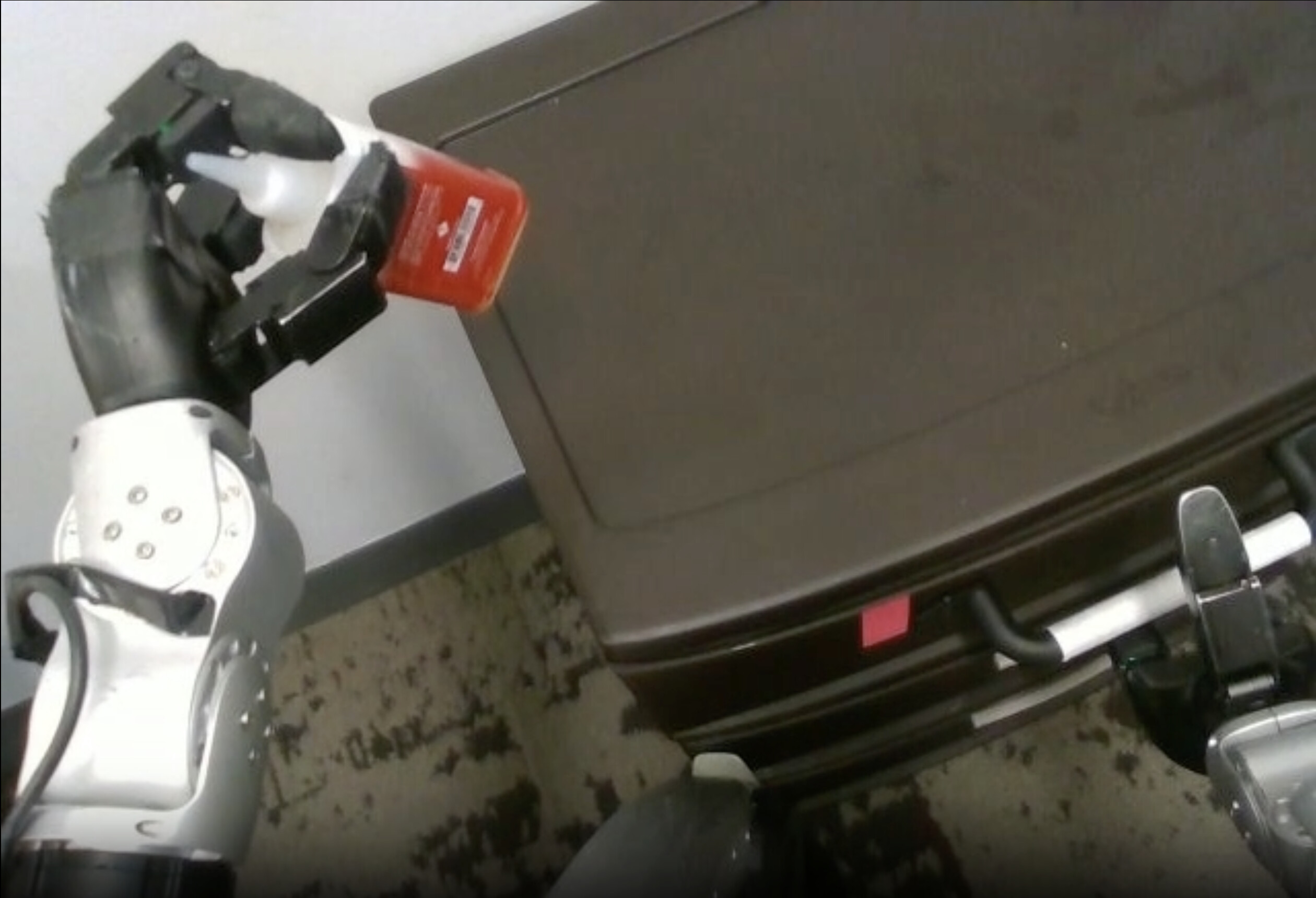}}
  \end{tabular}
  \caption{\textbf{Sim-to-real transfer across three everyday tasks.} Paired egocentric views at similar stages of each task.}
  \label{fig:sim2real_tasks}
\end{figure}

\begin{table}[!htbp]
  \centering
  \caption{Sim-to-real transfer. Success rate / mean progress (\%). All results come from single-task policies, evaluated in 20 trials per task in simulation and in ten real-world trials unless a superscript gives fewer. Bold marks the higher success rate in each row. Only collect\_into\_basket transfers to the physical G1.}
  \label{tab:sim2real}
  \footnotesize
  \setlength{\tabcolsep}{4pt}
  \begin{tabular}{llcc}
    \toprule
    Task & & GR00T~N1.7~\cite{nvidia2026gr00tn17} & Xiaomi-Robotics-1~\cite{xiaomi2026xr1} \\
    \midrule
    collect\_into\_basket & Sim & 60.0 / 75.0 & 60.0 / 75.0 \\
    & Real & \best{30.0 / 47.5} & 20.0 / 52.5 \\
    \midrule
    throw\_into\_pedal\_bin & Sim & \best{50.0 / 68.3} & 40.0 / 58.3 \\
    & Real & 0.0 / 33.3\textsuperscript{\,2} & 0.0 / 33.3\textsuperscript{\,4} \\
    \midrule
    put\_into\_drawer & Sim & \best{55.0 / 71.7} & 50.0 / 63.3 \\
    & Real & 0.0 / 25.0\textsuperscript{\,4} & 0.0 / 33.3\textsuperscript{\,2} \\
    \midrule
    Average & Sim & \best{55.0 / 71.7} & 50.0 / 65.5 \\
    \bottomrule
  \end{tabular}
\end{table}

The basket task has four sub-stages, lifting and placing each of two objects. The other tasks have three each.
For the pedal bin, the robot lifts the trash, opens the bin, and drops the trash inside. For the drawer, it lifts
an object, opens the drawer, then places the object inside and closes the drawer. On the physical G1, we use
the operator's notes to credit only unassisted sub-stages. Success requires completing all of them unassisted.

In simulation, GR00T~N1.7 and \mbox{Xiaomi-Robotics-1} tie on the basket task.
GR00T~N1.7 leads on the other two tasks, averaging 55.0\% success across all three
compared with 50.0\% for \mbox{Xiaomi-Robotics-1} (Table~\ref{tab:sim2real}).

On the physical G1, both models complete \taskname{collect\_into\_basket} without assistance, GR00T~N1.7 in three of ten trials and
\mbox{Xiaomi-Robotics-1} in two. On \taskname{throw\_into\_pedal\_bin}, all six
real-world trials, two for GR00T~N1.7 and four for
\mbox{Xiaomi-Robotics-1}, grasp the trash but never carry it to the bin.
On \taskname{put\_into\_drawer}, five of six trials grasp the object, but none goes
on to open the drawer.

Both policies transfer zero-shot to the physical G1 for tabletop pick-and-place, but neither completes a task
that requires carrying the object to the bin or opening the drawer after grasping it.
In the drawer task, the real Dex3 hand applies about a quarter of the simulated grip torque.
While the hand holds the object, several finger joints settle outside the range seen in training.
Such proprioceptive gaps and differences in visual appearance may help explain the low real-world success rates.
Closing this gap may require fine-tuning on real-world demonstrations.

\FloatBarrier
\enlargethispage{\baselineskip}
\section{Conclusion}
\label{sec:conclusion}
We presented BEHAVIOR Humanoid, a simulation benchmark for humanoid
loco-manipulation with 50 everyday tasks across five scenes. We use
BHDDL to define each task's goals and specify which conditions vary
across trials. MuJoCo simulates the robot's physical interactions with
its surroundings, while Isaac Sim renders the views from its cameras.
Our visuomotor policies learn to predict the motion tokens recorded
in 10,000 teleoperated demonstrations and use the same SONIC whole-body
controller as the human operators.

Multi-task training improved mean success for all four visuomotor
models, yet even the strongest completed only about a third of its
trials. All four struggled most on tasks requiring whole-body
coordination over many steps, and their success rates fell when
we introduced unseen objects, textures, and lighting.
The sub-stage records showed that robots often grasped the intended
object but failed to use it or carry it to its destination.
Giving policies a closer view of these interactions through wrist
cameras helped most models in simulation, whereas telling them which
step to perform next yielded no consistent gain.
Agentic policies built on GPT-6.3~Astra with SONIC also rarely succeeded
on the three tasks we tested.

\noindent\textbf{Limitations.}
Our benchmark has several limitations. Each three-fingered hand accepts
only open and close commands, so policies cannot move individual fingers
to reorient a grasped object, and tasks that require in-hand
manipulation are beyond the current task suite. Dexterous hands can be
added to the benchmark to support such tasks. The fixed SONIC controller
limits visuomotor policies to the motions it can produce and track. Many
whole-body motions are beyond its repertoire, and it follows the
commanded motion only loosely. A better whole-body controller can replace it
in future versions. The MuJoCo simulator is restricted to rigid and simple
deformable objects, so some interactions are simplified compared with
the real world, and a more capable physics simulator can be adopted as
one becomes available.

\section*{Acknowledgments}
We thank Lightwheel for providing the simulation assets and for their substantial work on collecting the demonstration data and testing the benchmark tasks.

\clearpage
\endgroup
\bibliographystyle{plainnat}
\bibliography{references}

\clearpage
\begingroup
\hypersetup{linkcolor=black,citecolor=black,urlcolor=black,pdfborder={0 0 0}}
\captionsetup{hypcap=false}
\setlength{\parindent}{0pt}
\setlength{\parskip}{0pt}
\setlength{\tabcolsep}{0pt}
\newcommand{\appTaskName}[1]{{\fontencoding{T1}\selectfont\detokenize{#1}}}
\newcommand{\appSmall}{\rmfamily\fontsize{9}{11}\selectfont}
\newcommand{\appBody}{\rmfamily\fontsize{10}{12.5}\selectfont}
\newcommand{\appLabel}[1]{{\leavevmode\appSmall\bfseries #1}}
\newcommand{\appLine}{\par\nointerlineskip\hrule height .45pt\nointerlineskip}
\newcommand{\appTitle}[1]{{\normalfont\bfseries\large #1\par}\smallskip}
\phantomsection
\section*{\fontsize{16}{19}\selectfont\upshape\bfseries Appendix}
\addcontentsline{toc}{section}{Appendix}
\setcounter{subsection}{0}
\renewcommand{\thesubsection}{\arabic{subsection}}
\renewcommand{\theHsubsection}{appendix.\arabic{subsection}}
\newcommand{\appSubsection}[1]{\refstepcounter{subsection}\subsection*{\fontsize{14}{17}\selectfont\upshape\bfseries \thesubsection.\enspace #1}\addcontentsline{toc}{subsection}{\thesubsection. #1}}
\appSubsection{Scene layouts}\label{app:scene_layouts}
Each view is a top-down render from Isaac Sim with positive $y$ pointing up. Dimensions give the outer span of each floor, or of the outdoor area shown, rounded to the nearest 0.1\,m. Task numbers link to Table~\ref{tab:task_appendix}.\par
\newcommand{\floorPlan}[5]{\begin{tikzpicture}[line width=.35pt,inner sep=0pt,outer sep=0pt]
    \node[anchor=south west] (plan) at (0,0)
      {#1};
    \begin{scope}[x={(plan.south east)},y={(plan.north west)},
      dim/.style={font=\rmfamily\fontsize{8}{9}\selectfont,fill=white,inner sep=1.6pt}]
      \draw[|-|] ([yshift=5pt]#4,1) -- node[dim]{#2\,m} ([yshift=5pt]{1-#4},1);
      \draw[|-|] ([xshift=-5pt]0,#5) -- node[dim,rotate=90]{#3\,m} ([xshift=-5pt]0,{1-#5});
    \end{scope}
  \end{tikzpicture}}
\newcommand{\floorView}[2]{\begin{tabular}[b]{@{}c@{}}#1\\[-1pt]{\appBody #2}\end{tabular}}
\vfill
{\centering\floorPlan{\includegraphics[height=.203\textheight]{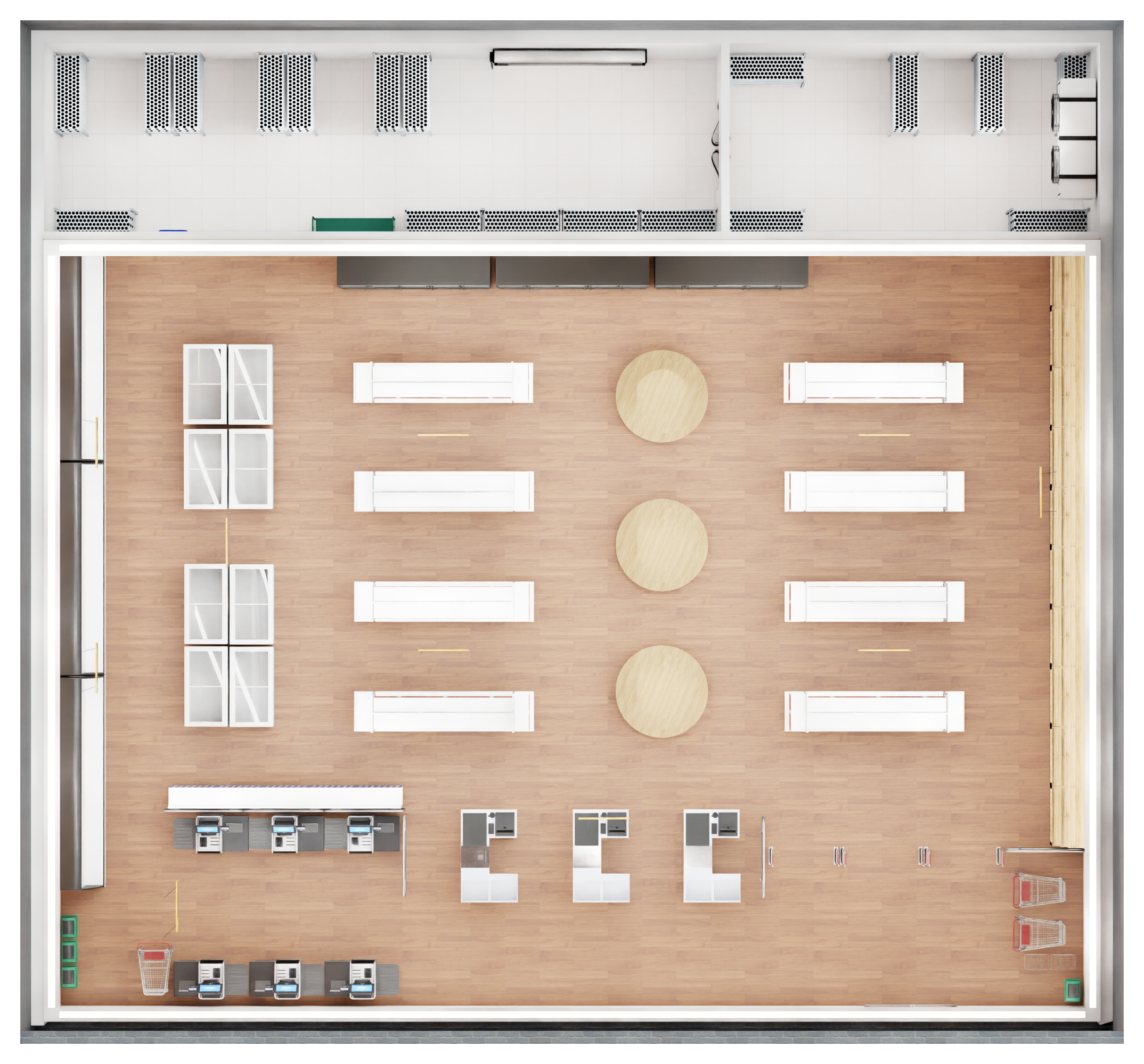}}{20.4}{18.9}{.018}{.019}\par}
\captionof{figure}{Supermarket, \protect\hyperlink{item-01}{Tasks 1--10}. The storage area runs along the back wall, opposite the checkout counters. The central aisles connect the two areas.}\label{fig:scene_layouts}
\vfill
{\centering\floorPlan{\includegraphics[height=.203\textheight]{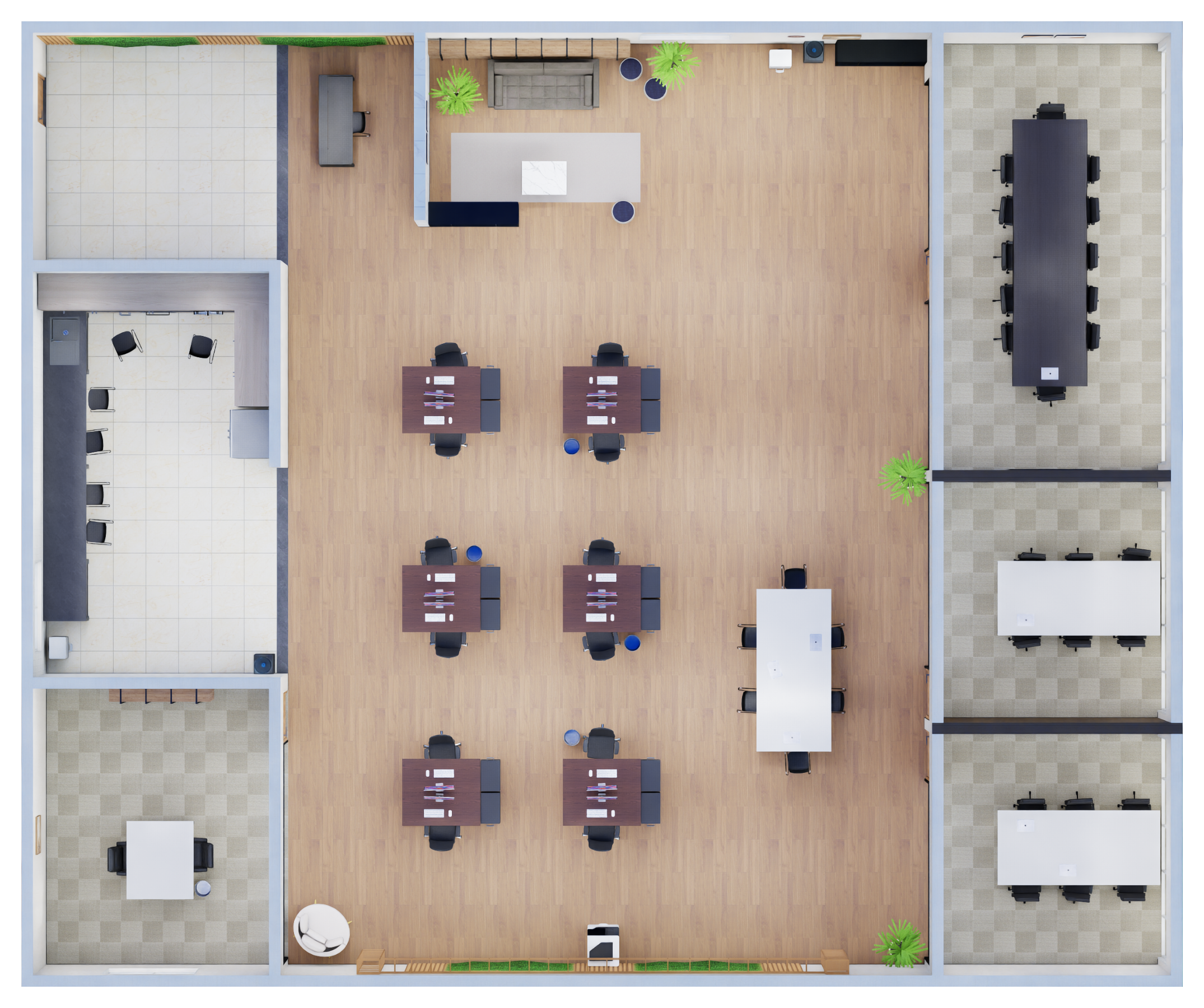}}{20.4}{17.0}{.018}{.021}\par}
\captionof{figure}{Office, \protect\hyperlink{item-11}{Tasks 11--20}. Desks fill the central workspace. The kitchen is in the upper left corner, and meeting rooms line the right side.}\label{fig:scene_layouts_office}
\vfill
{\centering\floorPlan{\includegraphics[height=.245\textheight]{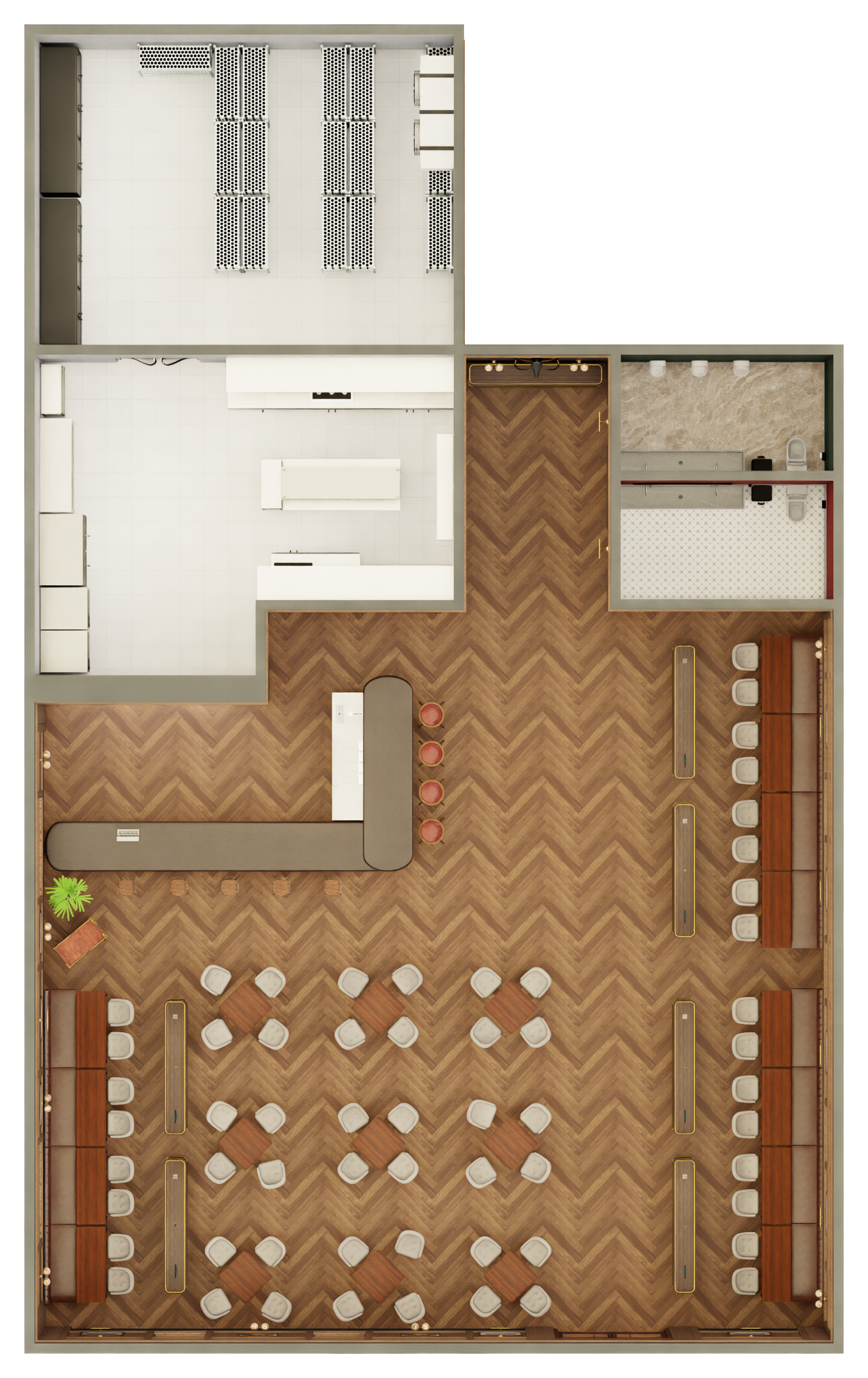}}{16.4}{26.6}{.028}{.018}\par}
\captionof{figure}{Restaurant, \protect\hyperlink{item-21}{Tasks 21--30}. The kitchen and storage rooms occupy the upper part of the plan. The bar separates the preparation area from the dining tables.}\label{fig:scene_layouts_b}
\vfill
\clearpage

{\centering
\floorView{\floorPlan{\includegraphics[height=.225\textheight]{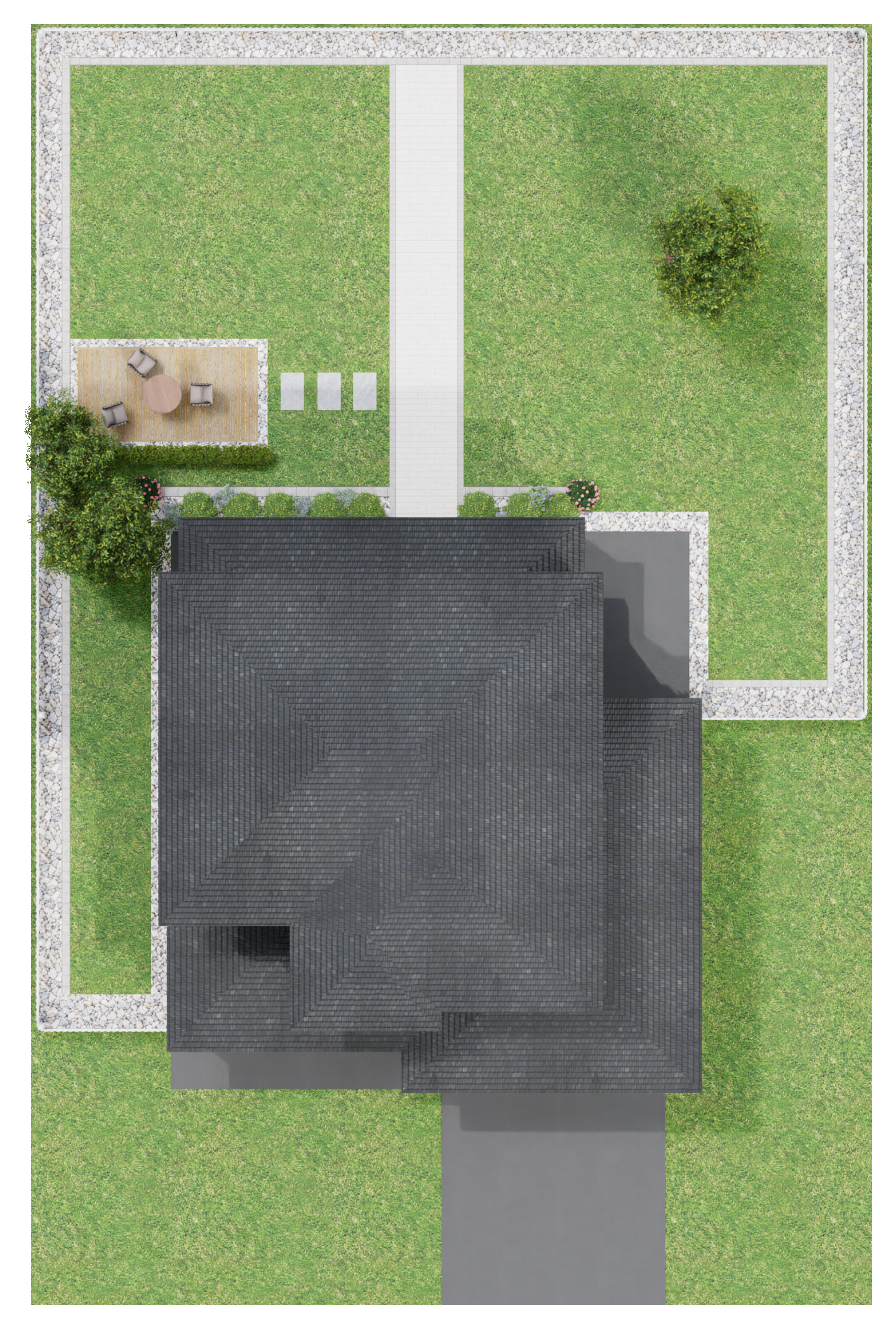}}{23.4}{35.7}{.027}{.018}}{(a) House and yard}\hfill
\floorView{\floorPlan{\includegraphics[height=.225\textheight]{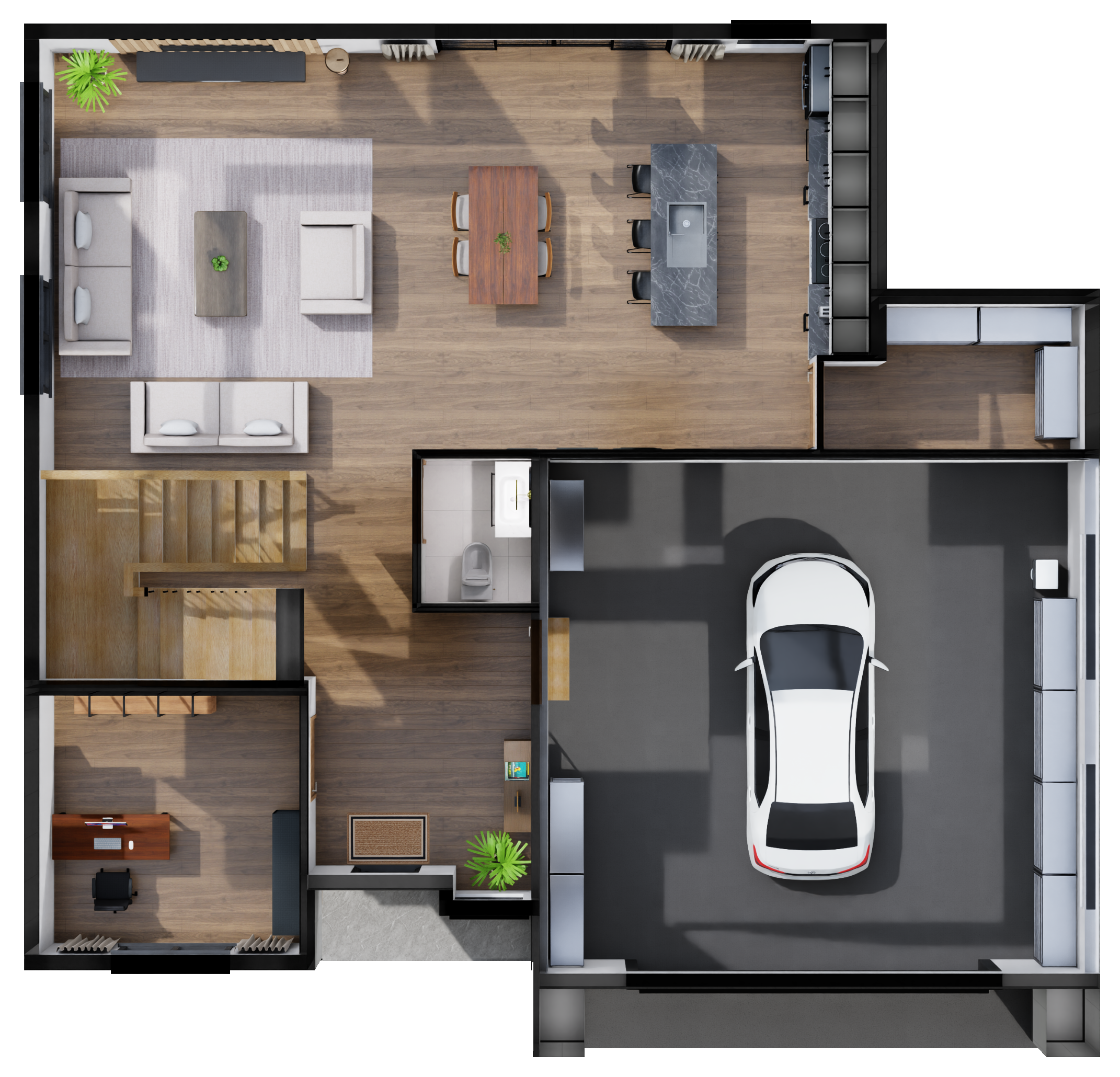}}{13.9}{13.4}{.018}{.018}}{(b) First floor}\hfill
\floorView{\floorPlan{\includegraphics[height=.225\textheight]{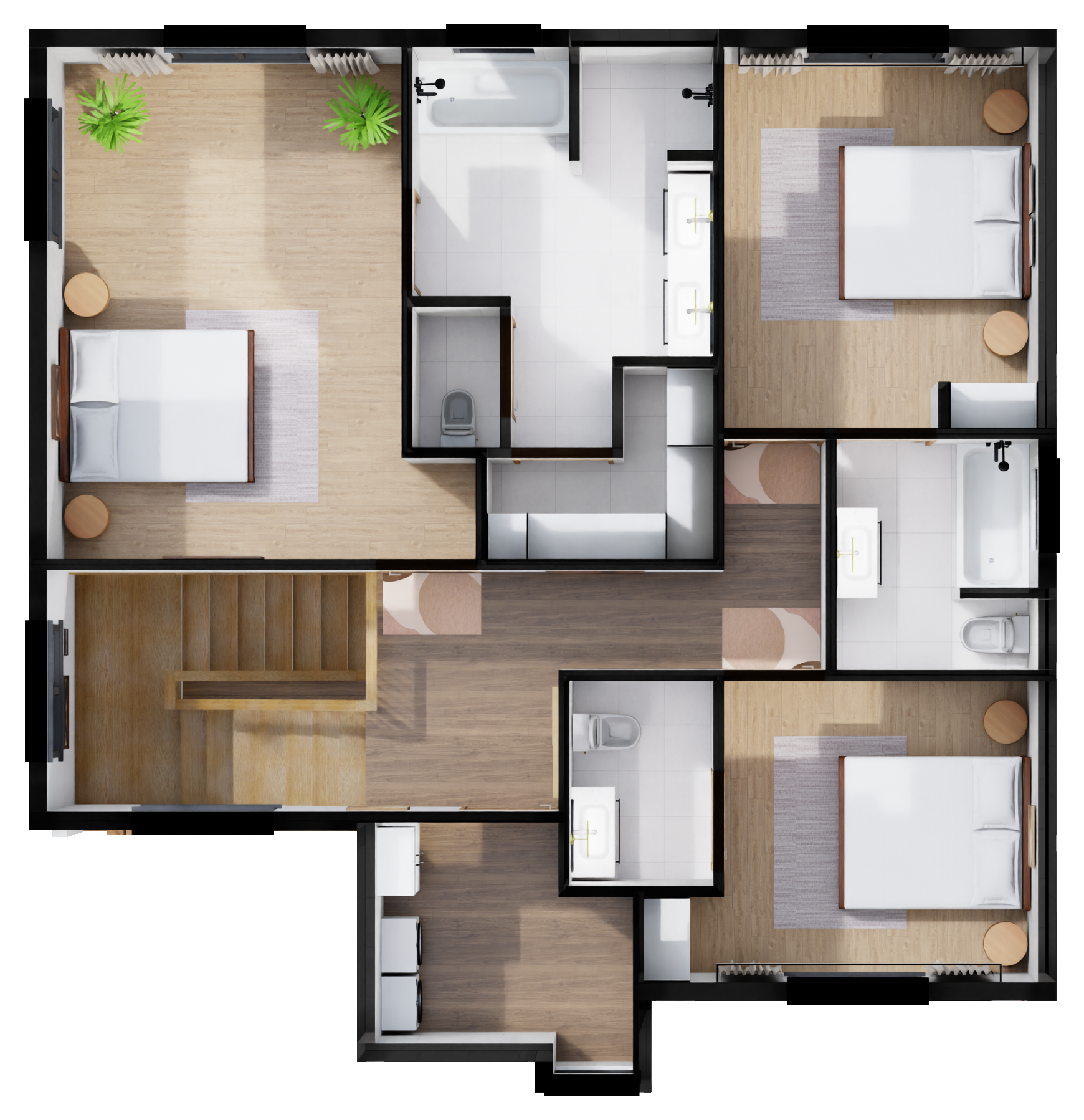}}{11.2}{11.5}{.022}{.021}}{(c) Second floor}\par}
\captionof{figure}{House, \protect\hyperlink{item-31}{Tasks 31--40}. The driveway leads to the garage on the first floor, beside the kitchen and living area. Bedrooms and bathrooms surround the upstairs landing.}\label{fig:scene_layouts_c}
\vfill
{\centering
\floorView{\floorPlan{\includegraphics[height=.292\textheight]{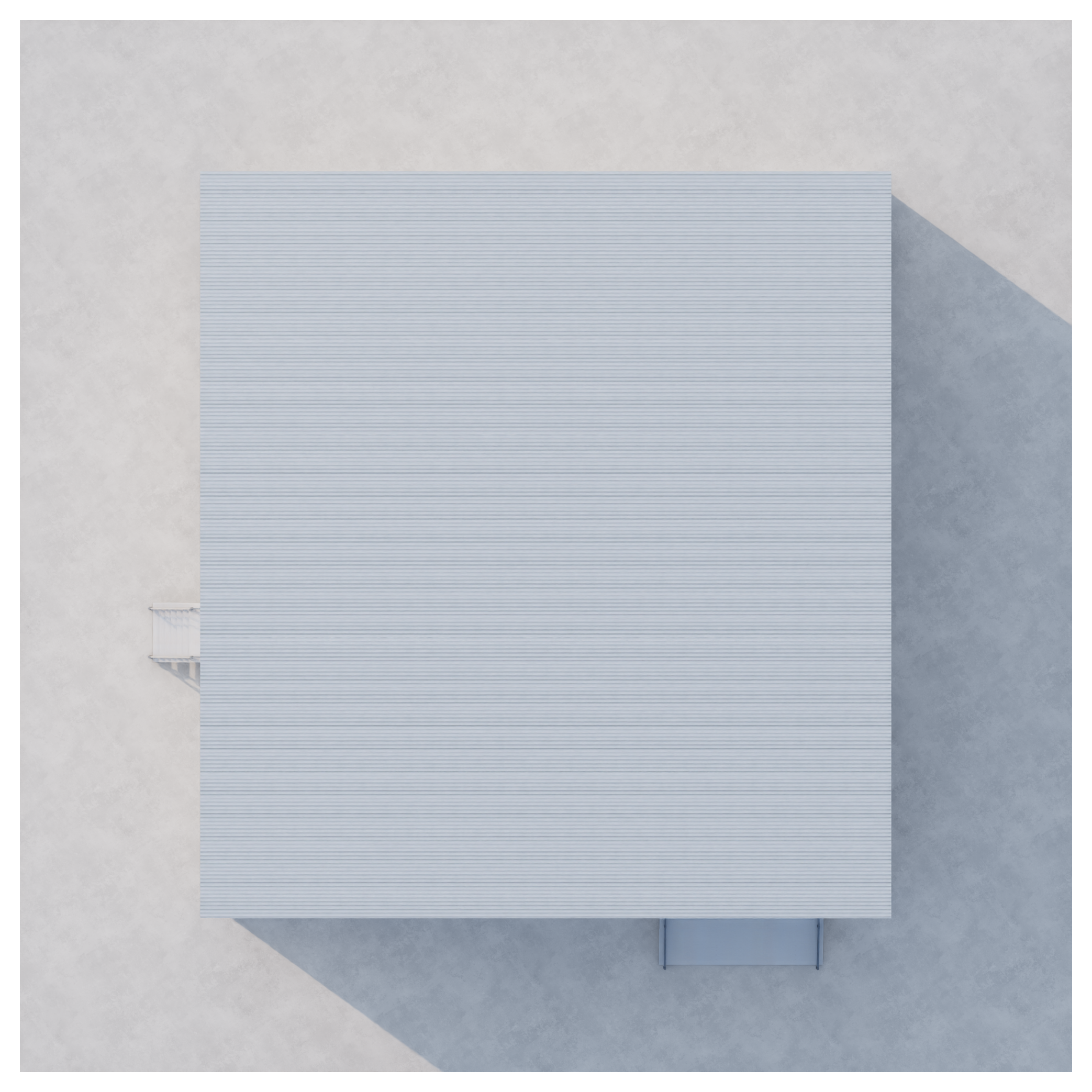}}{48.0}{48.0}{.018}{.018}}{(a) Warehouse and yard}\hspace{.045\linewidth}\floorView{\floorPlan{\includegraphics[height=.292\textheight]{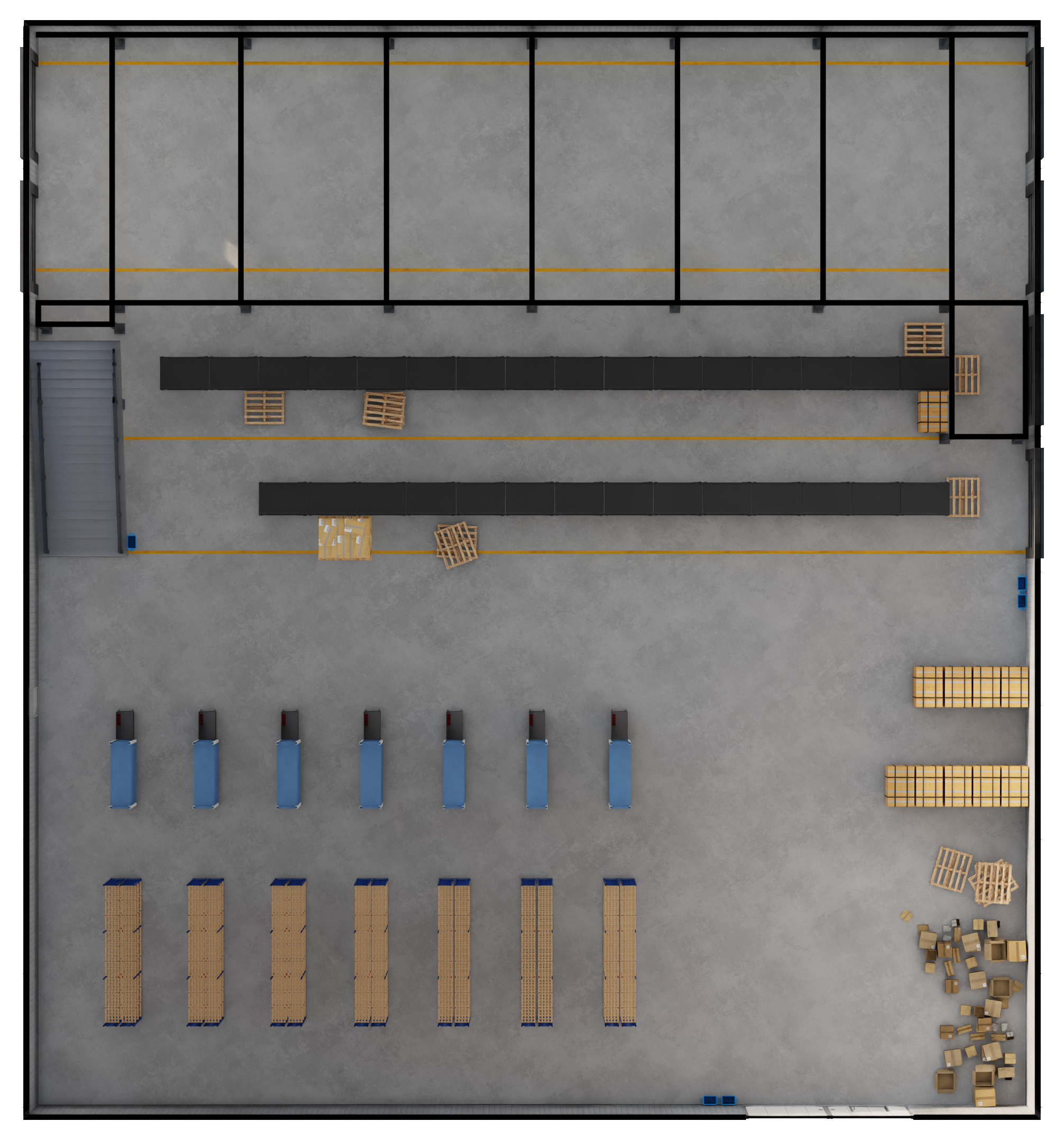}}{30.4}{32.9}{.019}{.018}}{(b) First floor}\par
\medskip
\floorView{\floorPlan{\includegraphics[height=.165\textheight]{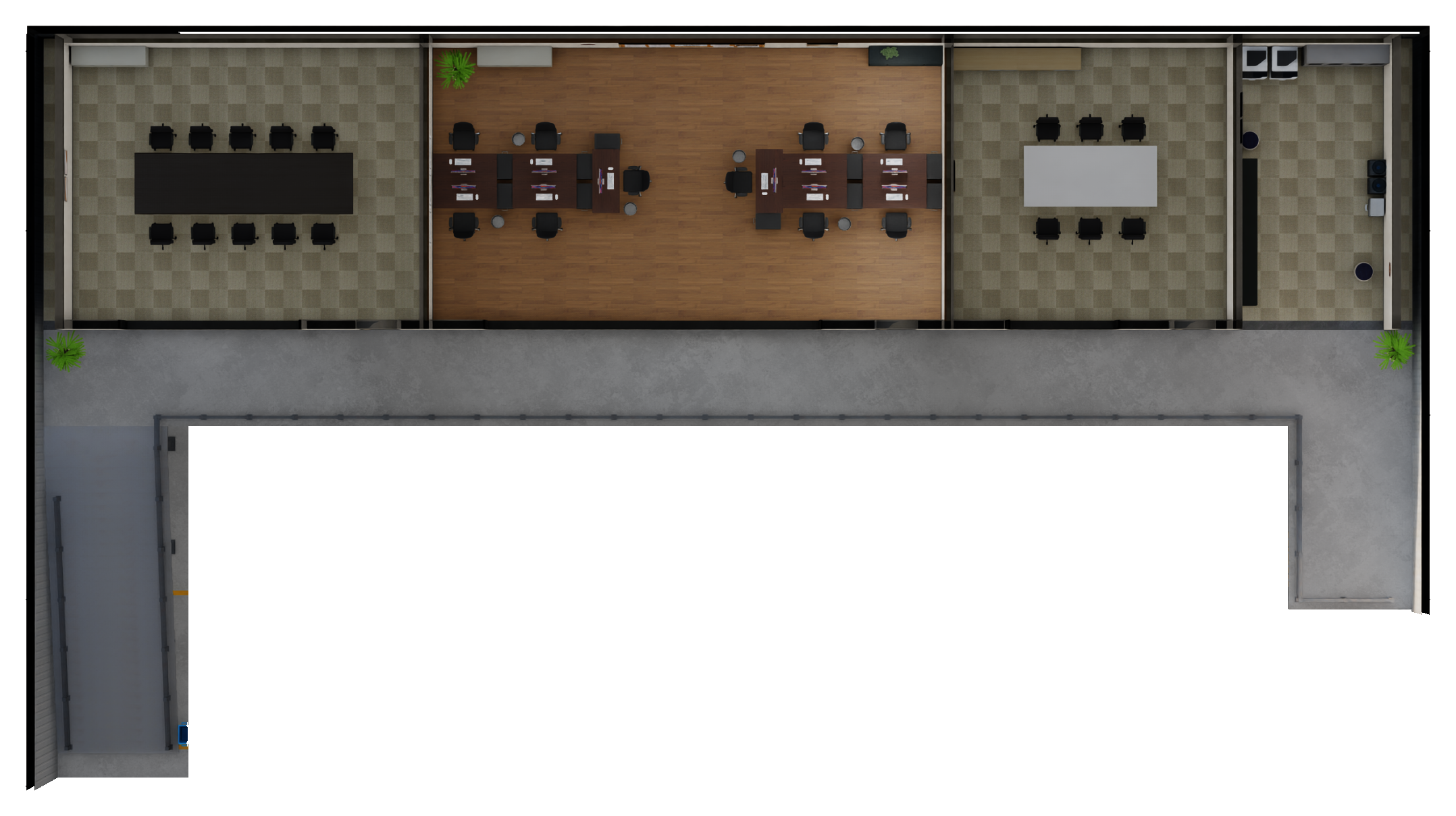}}{30.4}{16.4}{.018}{.031}}{(c) Second floor}\par}
\captionof{figure}{Warehouse, \protect\hyperlink{item-41}{Tasks 41--50}. A paved yard surrounds the warehouse. The first floor contains storage racks, workbenches and conveyors. Stairs lead to the walkway and offices on the mezzanine.}\label{fig:scene_layouts_d}
\clearpage

\appSubsection{Object assets}\label{app:objects}
\begingroup
\appBody
We group objects by the interactions they support. An object can belong to several groups. A parcel, for example, moves with the conveyor belt and behaves as a rigid body once the robot lifts it.\par
\newcommand{\assetView}[2]{\begin{minipage}[c]{.243\linewidth}
    \centering
    \vbox to .082\textheight{\vfil
      \hbox to \linewidth{\hfil#1\hfil}\vfil}\vskip 2.5pt
    {\appSmall\strut #2\par}\end{minipage}}
\newcommand{\assetGroup}[8]{\noindent\begin{minipage}[c]{.257\linewidth}\raggedright
    {\bfseries #1\par}\vskip 2pt
    {\appSmall #2\par}\end{minipage}\hfill
  \assetView{#3}{#4}\hfill
  \assetView{#5}{#6}\hfill
  \assetView{#7}{#8}\par}
\newcommand{\assetBreak}{\vfill\appLine\vfill}
\medskip\appLine\vfill
\assetGroup{Rigid objects}{The robot can lift and rotate the object while its shape stays fixed.}
  {\includegraphics[width=.94\linewidth,height=.082\textheight,keepaspectratio]{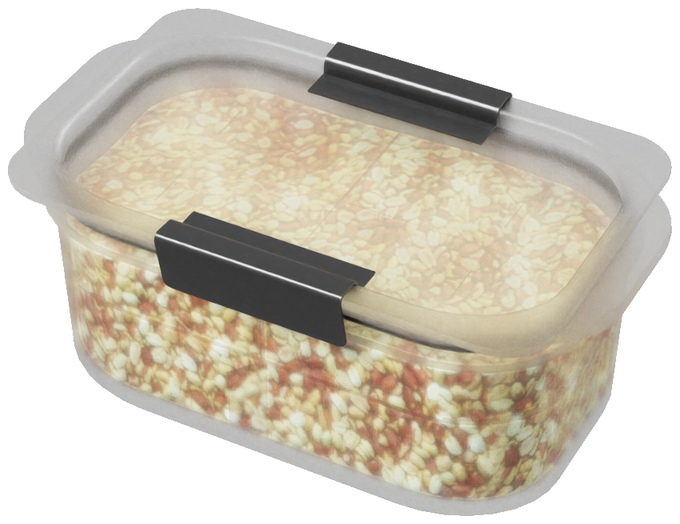}}{Meal box}{\includegraphics[width=.94\linewidth,height=.082\textheight,keepaspectratio]{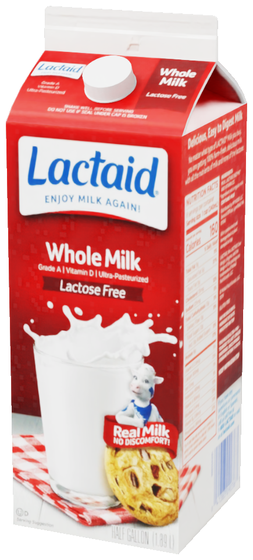}}{Milk carton}{\includegraphics[width=.94\linewidth,height=.082\textheight,keepaspectratio]{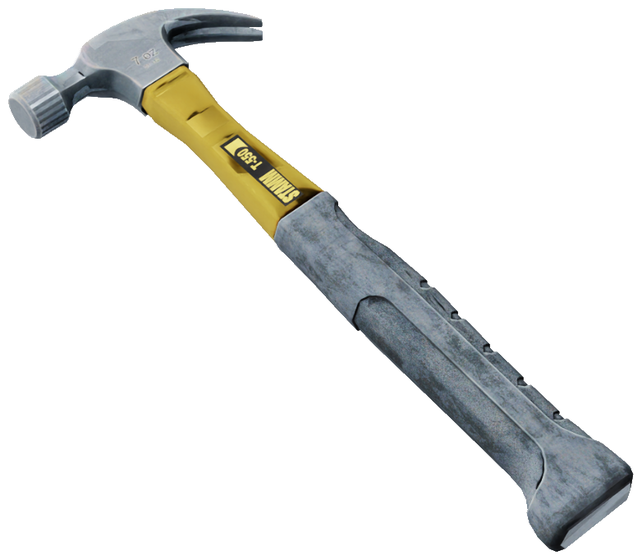}}{Hammer}
\assetBreak
\assetGroup{Deformable objects}{Contact can bend, fold or compress the material.}
  {\includegraphics[width=.94\linewidth,height=.082\textheight,keepaspectratio]{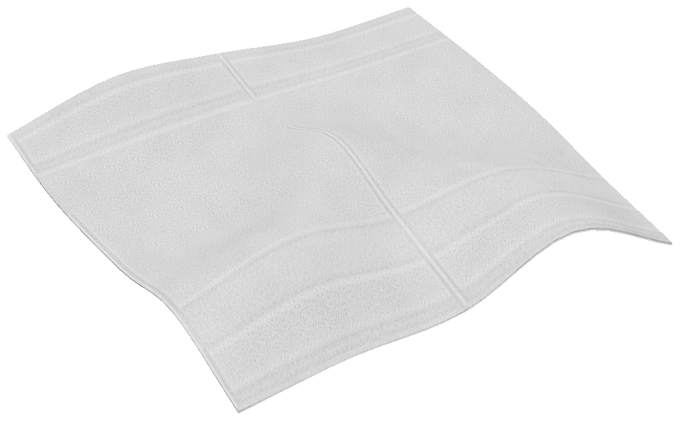}}{Towel}{\includegraphics[width=.94\linewidth,height=.082\textheight,keepaspectratio]{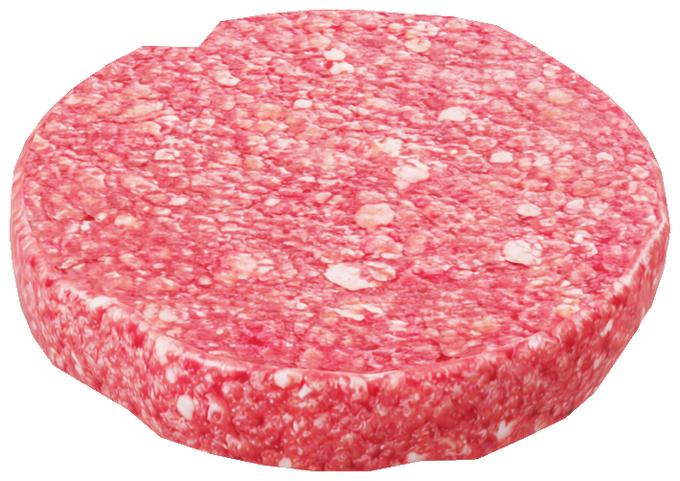}}{Burger patty}{\includegraphics[width=.94\linewidth,height=.082\textheight,keepaspectratio]{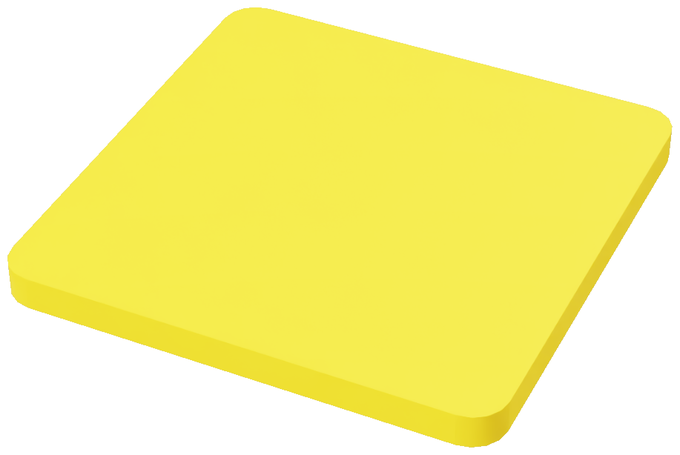}}{Cheese slice}
\assetBreak
\assetGroup{Articulated objects}{Hinges guide the motion of doors, lids and folding panels.}
  {\includegraphics[width=.94\linewidth,height=.082\textheight,keepaspectratio]{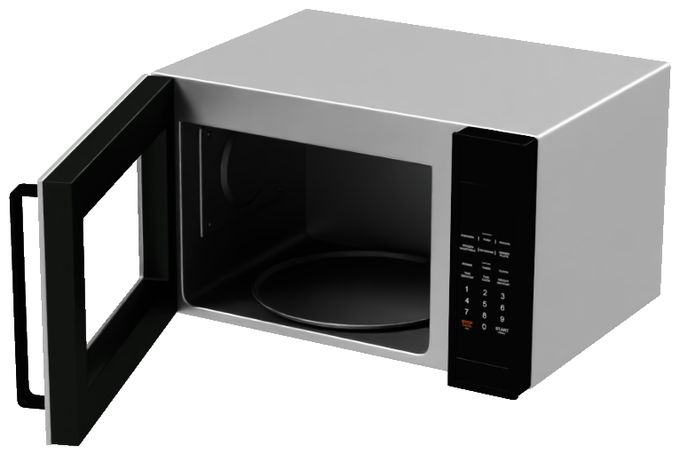}}{Microwave}{\includegraphics[width=.94\linewidth,height=.082\textheight,keepaspectratio]{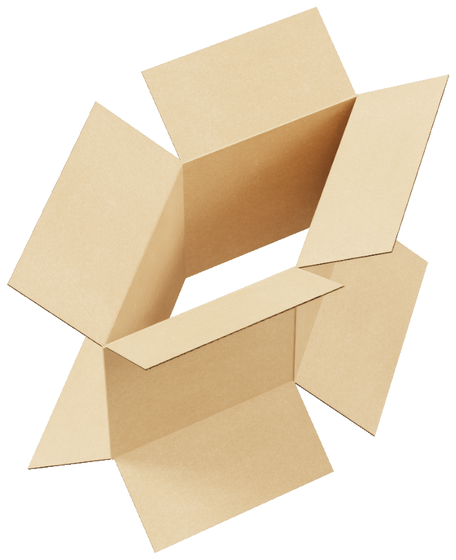}}{Folding carton}{\includegraphics[width=.94\linewidth,height=.082\textheight,keepaspectratio]{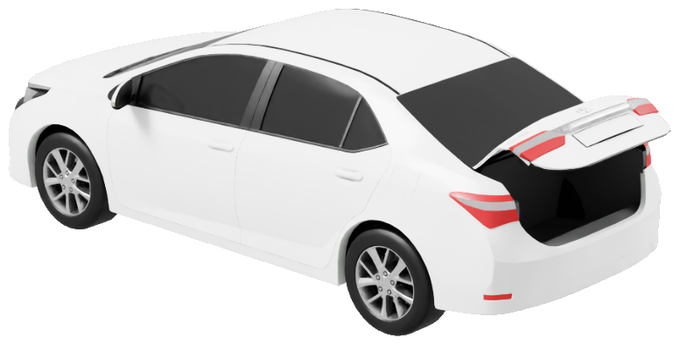}}{Car trunk}
\assetBreak
\assetGroup{Wheeled objects}{The robot steers a load by pushing or pulling its carrier.}
  {\includegraphics[width=.94\linewidth,height=.082\textheight,keepaspectratio]{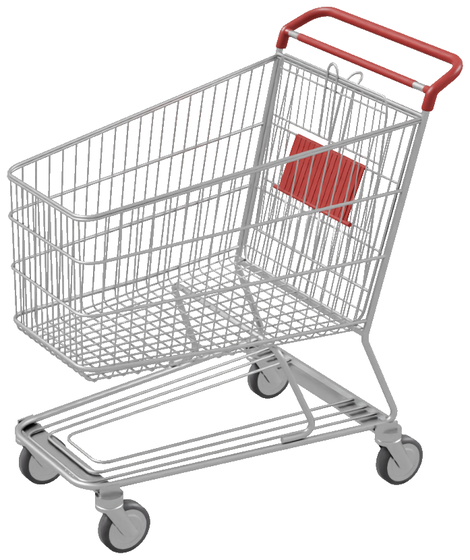}}{Shopping cart}{\includegraphics[width=.94\linewidth,height=.082\textheight,keepaspectratio]{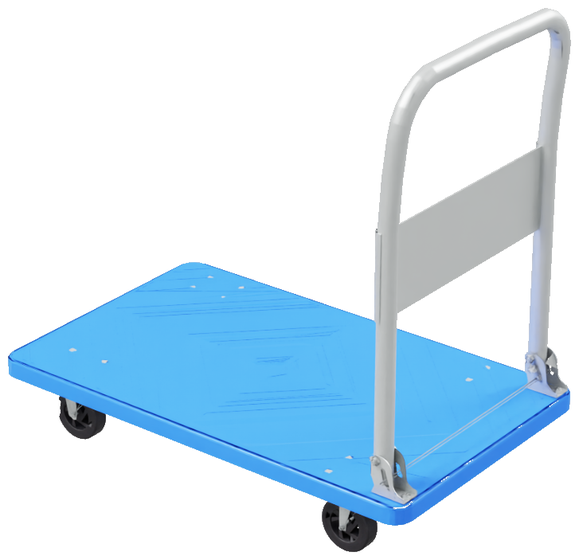}}{Platform cart}{\includegraphics[width=.94\linewidth,height=.082\textheight,keepaspectratio]{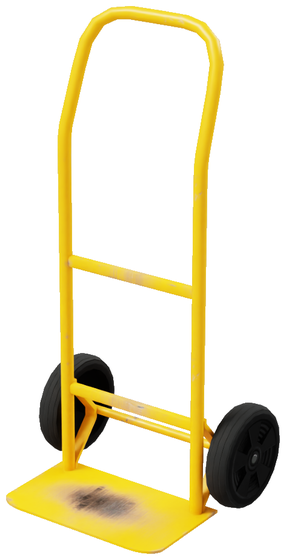}}{Hand truck}
\assetBreak
\assetGroup{Moving objects}{The robot must anticipate where a moving object will be.}
  {\includegraphics[width=.94\linewidth,height=.082\textheight,keepaspectratio]{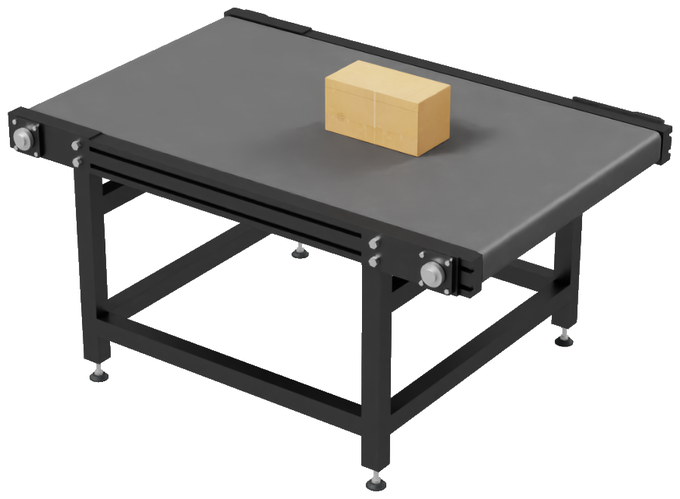}}{Parcel on a conveyor}{\includegraphics[width=.94\linewidth,height=.082\textheight,keepaspectratio]{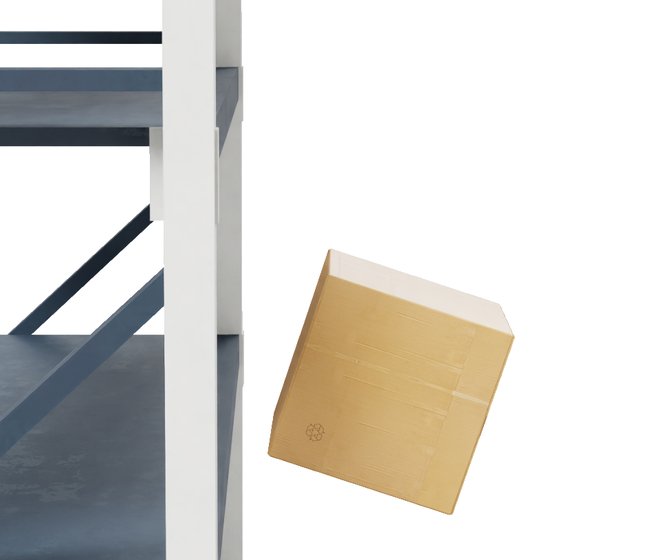}}{Falling carton}{\includegraphics[width=.94\linewidth,height=.082\textheight,keepaspectratio]{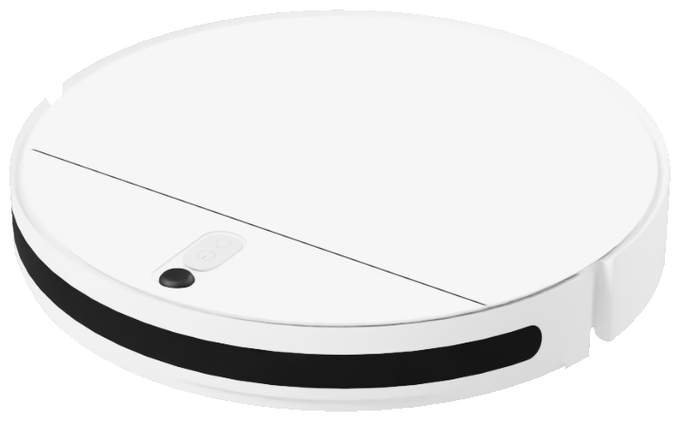}}{Robot vacuum}
\assetBreak
\assetGroup{Attachable objects}{The robot aligns a part with a matching fixture to secure it in place.}
  {\includegraphics[width=.94\linewidth,height=.082\textheight,keepaspectratio]{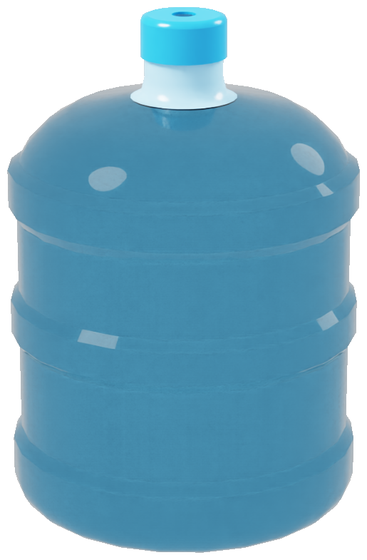}}{Water jug}{\includegraphics[width=.94\linewidth,height=.082\textheight,keepaspectratio]{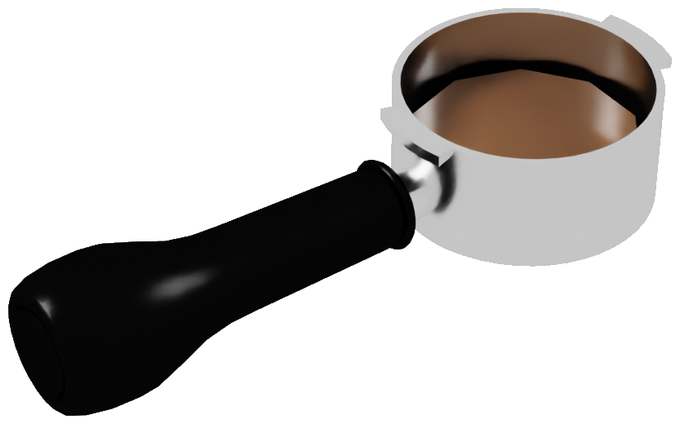}}{Portafilter}{\includegraphics[width=.94\linewidth,height=.082\textheight,keepaspectratio]{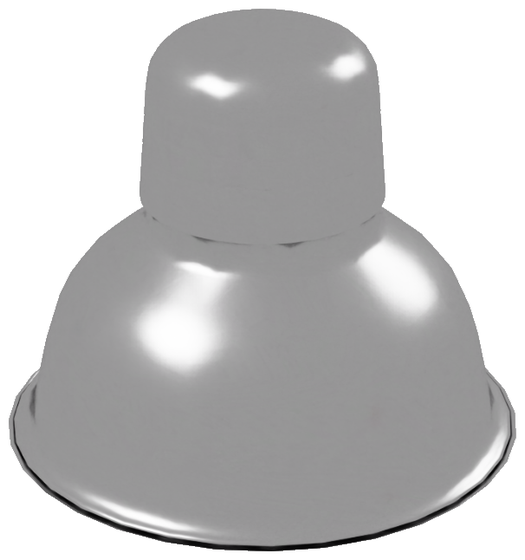}}{Shaker lid}
\assetBreak
\assetGroup{Sliceable objects}{A knife separates the object into pieces that the robot can move individually.}
  {\includegraphics[width=.94\linewidth,height=.082\textheight,keepaspectratio]{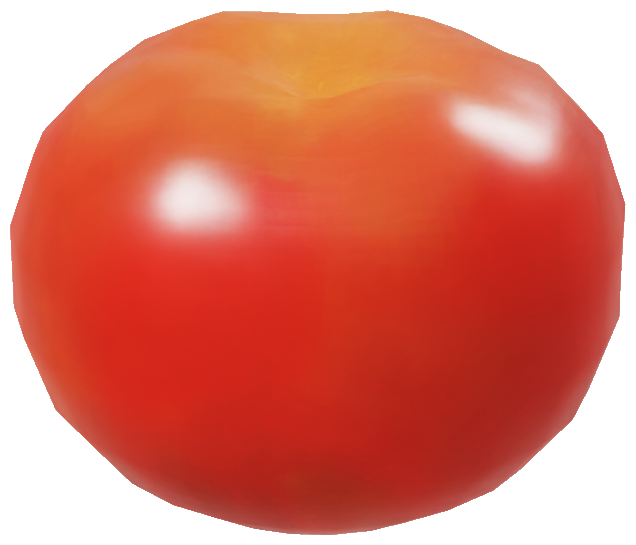}}{Tomato}{\includegraphics[width=.94\linewidth,height=.082\textheight,keepaspectratio]{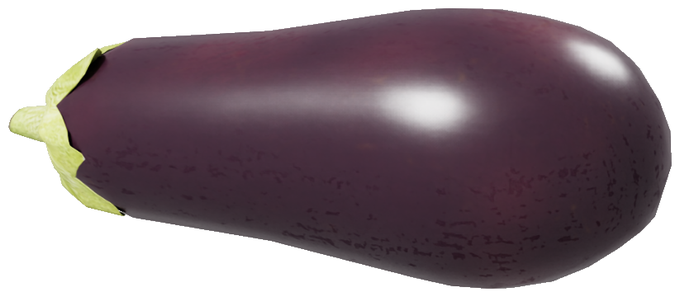}}{Eggplant}{\includegraphics[width=.94\linewidth,height=.082\textheight,keepaspectratio]{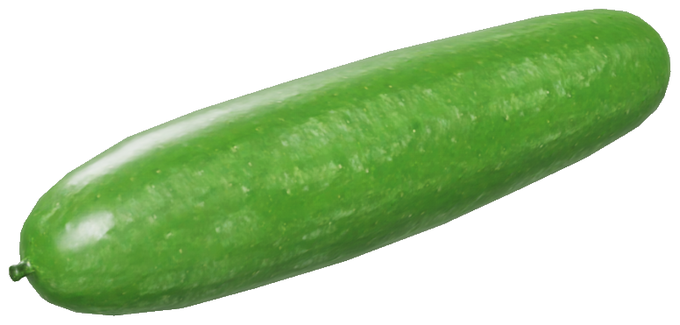}}{Cucumber}
\vfill\appLine\vskip 4pt
\captionof{figure}{Representative assets rendered in Isaac Sim. Each view is scaled independently.}\label{fig:object_assets}
\clearpage
\endgroup

\appSubsection{Task inventory}\label{app:task_inventory}
\captionof{table}{Task instructions and first-person views from one recorded episode per task.}\label{tab:task_appendix}
\smallskip
{\appSmall
For each of the 50 tasks, the step count is the number of sub-stages in the illustrated demonstration. The mean demonstration time is computed over all 200 demonstrations of the task from frame counts at 50\,Hz.
\par\smallskip
\textbf{Task and sub-stage instructions.} Each task has a full-task
instruction that remains fixed throughout an episode and a sequence of
sub-stage instructions. We pair each sub-stage instruction with a first-person
image from a recorded demonstration. For tasks with variable object counts, we specify which steps
are repeated or omitted.
\par\smallskip
\textbf{Object names and ordering.} Braces denote placeholders for object
names, with possible values listed below each task instruction. For example,
\texttt{\{grocery\}} in task~04 may be replaced with ``avocado.'' For groups of
objects, we use a shared name or a generic term if the objects differ.
\par\quad
The suffix \texttt{\#k} denotes the $k$th object, and \texttt{\#*} denotes
the ordered list of all objects. For example, in task~06, if
\texttt{\{grocery\#1\}} and \texttt{\{grocery\#2\}} correspond to
``avocado'' and ``tomato,'' respectively, \texttt{\{grocery\#*\}} becomes
``the avocado and the tomato.''
\par\quad
In demonstrations, objects are indexed by their first pickup order. During
policy rollouts, we assign indices at reset based on the initial object
positions relative to the robot, from nearest to farthest (tasks~06, 15, 27,
and 33) or from right to left (tasks~12, 16, and 50).
\par\smallskip
\textbf{Randomization.} For Problem~0 (in-distribution) and Problem~1 (out-of-distribution), we mark each factor as randomized
(\ding{51}) or fixed (\ding{55}). Object counts refer to the initial
configuration. Poses include position and orientation.\par}

\begingroup
\raggedbottom
\newcommand{\taskGap}{\par\vspace{14pt}}
\newcommand{\taskTitle}[3]{{\normalfont\fontsize{11}{13}\selectfont\bfseries #1\quad #2\hfill{\appBody\mdseries\itshape #3}}}
\newcommand{\taskStart}[3]{\par\noindent\taskTitle{#1}{#2}{#3}\par
  \vspace{3pt minus 1pt}}
\newcommand{\taskInstruction}[1]{{\appBody\raggedright\emph{Task instruction.} #1\par}\vspace{3pt minus 1pt}}
\newcommand{\taskNames}[2]{{\appSmall\raggedright #1\enspace #2\par}\vspace{3pt minus 1pt}}
\newcommand{\taskNote}[1]{{\appSmall\raggedright #1\par}\vspace{3pt minus 1pt}}
\newcommand{\taskDetails}[4]{\hrule height .6pt\nointerlineskip
  {\appSmall\renewcommand{\arraystretch}{1.0}\begin{tabular*}{\linewidth}{@{\extracolsep{\fill}}ccccccccc@{}}
  Steps & Mean demo time (s) & Variant & Object model & Object count & Robot pose & Object pose & Texture & Lighting\\
  \hline
  \multirow{2}{*}{#1} & \multirow{2}{*}{#2} & Problem 0 & #3\\
  & & Problem 1 & #4
  \end{tabular*}\par}}
\newdimen\taskKeep
\taskKeep=122pt
\newcommand{\taskImageHeight}{49pt}
\newdimen\taskNeed
\newsavebox{\taskHeadBox}
\newenvironment{taskHeader}{\par\penalty10000
  \setbox\taskHeadBox\vbox\bgroup\hsize\linewidth\parindent0pt}{\par\egroup
  \taskNeed=\dimexpr\ht\taskHeadBox+\dp\taskHeadBox+\taskKeep\relax
  \ifdim\pagegoal<\maxdimen
    \ifdim\dimexpr\pagegoal-\pagetotal\relax<\taskNeed\newpage\fi
  \fi
  \box\taskHeadBox\nobreak}
\setlength{\LTpre}{0pt}\setlength{\LTpost}{0pt}
\setlength{\LTleft}{0pt}\setlength{\LTright}{0pt}
\newcommand{\taskColumnHeader}{\specialrule{.6pt}{0pt}{1pt}\bfseries Step & \bfseries Sub-stage & \bfseries Robot view\tabularnewline
  \specialrule{.4pt}{1pt}{2pt}}
\newenvironment{taskSteps}[3]{\appBody\renewcommand{\arraystretch}{1.0}\def\theHtable{task-#1}\begin{longtable}{@{}>{\centering\arraybackslash}m{.075\linewidth}@{\hspace{5pt}}>{\raggedright\arraybackslash}m{\dimexpr.925\linewidth-112pt\relax}@{\hspace{16.9pt}}>{\centering\arraybackslash}m{90.1pt}@{}}
  \taskColumnHeader
  \endfirsthead
  \multicolumn{3}{@{}p{\linewidth}@{}}{\taskTitle{#1}{#2 \textnormal{\emph{(continued)}}}{#3}}\tabularnewline
  \noalign{\vskip 3pt}\taskColumnHeader
  \endhead
  \specialrule{.6pt}{0pt}{0pt}\endfoot
  \specialrule{.6pt}{0pt}{0pt}\endlastfoot}{\end{longtable}\addtocounter{table}{-1}}
\newcommand{\taskRow}[3]{#1 & #2 & #3\par\tabularnewline
  \noalign{\vskip 1.5pt}}
\medskip
\begin{taskHeader}
\hypertarget{item-01}{}\taskStart{01.}{\appTaskName{pick_grocery_from_refrigerator_low_level_to_cart}}{Supermarket}
\taskInstruction{Push the shopping cart to the refrigerator, open the door, take the \texttt{\{grocery\}} from the lower shelf, and put the \texttt{\{grocery\}} inside the shopping cart.}
\taskNames{\texttt{\{grocery\}}}{bag of romaine lettuce, bag of ground coffee, pack of chocolate chip cookies, bag of cheese crackers, box of honey oat cereal, box of penne pasta, box of crackers, box of instant oatmeal, box of fruit ring cereal, bottle of lemonade, bottle of iced tea, bottle of water, bottle of iced coffee, can of sprite, can of coca cola, box of milk}
\taskDetails{5}{51.4}{\ding{51} & \ding{55} & \ding{51} & \ding{51} & \ding{51} & \ding{55}}{\ding{51} & \ding{55} & \ding{51} & \ding{51} & \ding{51} & \ding{51}}
\end{taskHeader}
\begin{taskSteps}{01.}{\appTaskName{pick_grocery_from_refrigerator_low_level_to_cart}}{Supermarket}
\taskRow{1}{Grab the shopping cart.}{\includegraphics[height=\taskImageHeight,width=\linewidth,keepaspectratio]{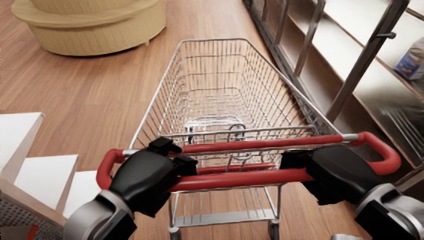}}
\taskRow{2}{Push the shopping cart to the refrigerator.}{\includegraphics[height=\taskImageHeight,width=\linewidth,keepaspectratio]{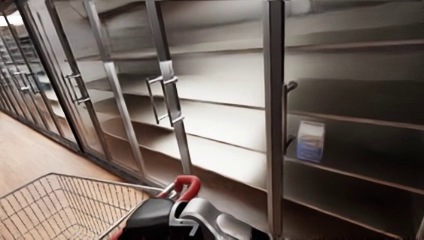}}
\taskRow{3}{Open the refrigerator door in front of the \texttt{\{grocery\}}.}{\includegraphics[height=\taskImageHeight,width=\linewidth,keepaspectratio]{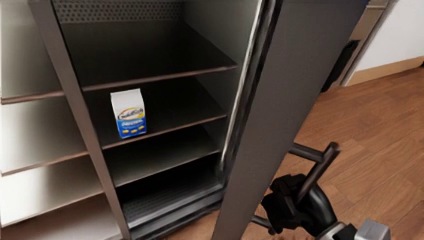}}
\taskRow{4}{Pick up the \texttt{\{grocery\}} from the lower refrigerator shelf.}{\includegraphics[height=\taskImageHeight,width=\linewidth,keepaspectratio]{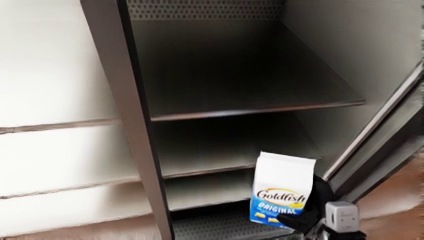}}
\taskRow{5}{Put the \texttt{\{grocery\}} inside the shopping cart.}{\includegraphics[height=\taskImageHeight,width=\linewidth,keepaspectratio]{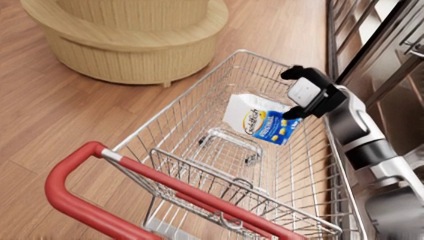}}
\end{taskSteps}
\taskGap
\begin{taskHeader}
\hypertarget{item-02}{}\taskStart{02.}{\appTaskName{pick_grocery_from_refrigerator_high_level_to_cart}}{Supermarket}
\taskInstruction{Push the shopping cart to the refrigerator, open the door, take the \texttt{\{grocery\}} from the upper shelf, and put the \texttt{\{grocery\}} inside the shopping cart.}
\taskNames{\texttt{\{grocery\}}}{bag of romaine lettuce, bag of ground coffee, pack of chocolate chip cookies, bag of cheese crackers, box of honey oat cereal, box of penne pasta, box of crackers, box of instant oatmeal, box of fruit ring cereal, bottle of lemonade, bottle of iced tea, bottle of water, bottle of iced coffee, can of sprite, can of coca cola, box of milk}
\taskDetails{5}{47.2}{\ding{51} & \ding{55} & \ding{51} & \ding{51} & \ding{51} & \ding{55}}{\ding{51} & \ding{55} & \ding{51} & \ding{51} & \ding{51} & \ding{51}}
\end{taskHeader}
\begin{taskSteps}{02.}{\appTaskName{pick_grocery_from_refrigerator_high_level_to_cart}}{Supermarket}
\taskRow{1}{Grab the shopping cart.}{\includegraphics[height=\taskImageHeight,width=\linewidth,keepaspectratio]{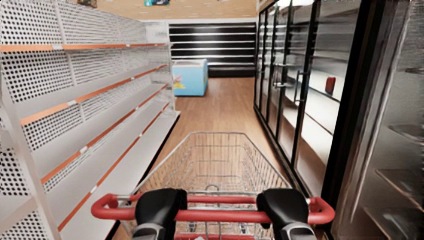}}
\taskRow{2}{Push the shopping cart to the refrigerator.}{\includegraphics[height=\taskImageHeight,width=\linewidth,keepaspectratio]{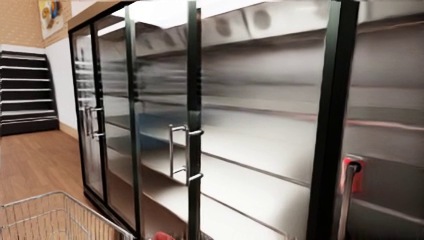}}
\taskRow{3}{Open the refrigerator door in front of the \texttt{\{grocery\}}.}{\includegraphics[height=\taskImageHeight,width=\linewidth,keepaspectratio]{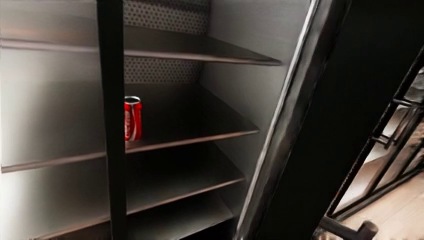}}
\taskRow{4}{Pick up the \texttt{\{grocery\}} from the upper refrigerator shelf.}{\includegraphics[height=\taskImageHeight,width=\linewidth,keepaspectratio]{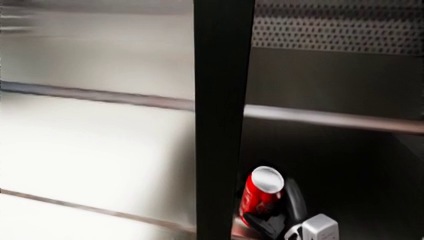}}
\taskRow{5}{Put the \texttt{\{grocery\}} inside the shopping cart.}{\includegraphics[height=\taskImageHeight,width=\linewidth,keepaspectratio]{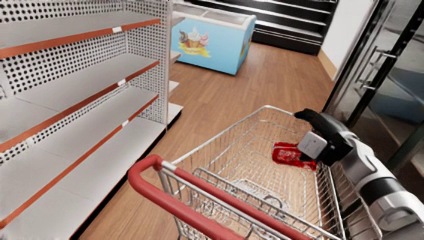}}
\end{taskSteps}
\taskGap
\begin{taskHeader}
\hypertarget{item-03}{}\taskStart{03.}{\appTaskName{pick_grocery_from_right_shelf_to_cart}}{Supermarket}
\taskInstruction{Push the shopping cart to the \texttt{\{grocery\}} on the right aisle shelf, pick up the \texttt{\{grocery\}}, and put the \texttt{\{grocery\}} inside the shopping cart.}
\taskNames{\texttt{\{grocery\}}}{bag of romaine lettuce, bag of ground coffee, pack of chocolate chip cookies, bag of cheese crackers, box of honey oat cereal, box of penne pasta, box of crackers, box of instant oatmeal, box of fruit ring cereal, bottle of lemonade, bottle of iced tea, bottle of water, bottle of iced coffee, can of sprite, can of coca cola, box of milk}
\taskDetails{4}{25.4}{\ding{51} & \ding{55} & \ding{51} & \ding{51} & \ding{51} & \ding{55}}{\ding{51} & \ding{55} & \ding{51} & \ding{51} & \ding{51} & \ding{51}}
\end{taskHeader}
\begin{taskSteps}{03.}{\appTaskName{pick_grocery_from_right_shelf_to_cart}}{Supermarket}
\taskRow{1}{Grab the shopping cart.}{\includegraphics[height=\taskImageHeight,width=\linewidth,keepaspectratio]{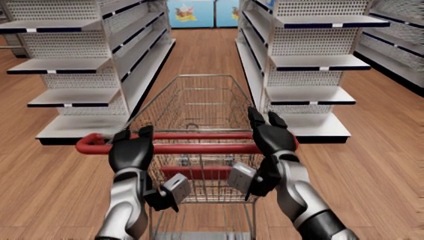}}
\taskRow{2}{Push the shopping cart to the \texttt{\{grocery\}} on the right aisle shelf.}{\includegraphics[height=\taskImageHeight,width=\linewidth,keepaspectratio]{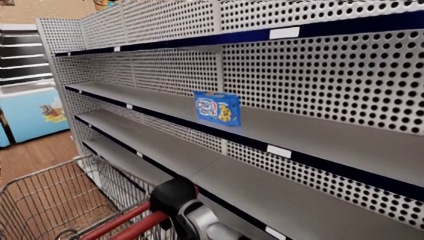}}
\taskRow{3}{Pick up the \texttt{\{grocery\}} from the right aisle shelf.}{\includegraphics[height=\taskImageHeight,width=\linewidth,keepaspectratio]{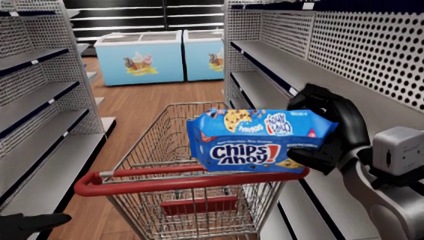}}
\taskRow{4}{Put the \texttt{\{grocery\}} inside the shopping cart.}{\includegraphics[height=\taskImageHeight,width=\linewidth,keepaspectratio]{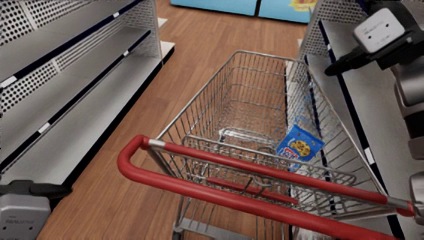}}
\end{taskSteps}
\taskGap
\begin{taskHeader}
\hypertarget{item-04}{}\taskStart{04.}{\appTaskName{checkout_grocery_at_self_checkout_counter}}{Supermarket}
\taskInstruction{Take the \texttt{\{grocery\}} from the shopping basket, scan the \texttt{\{grocery\}} at the self-checkout counter, walk to the paper grocery bag, and put the \texttt{\{grocery\}} inside.}
\taskNames{\texttt{\{grocery\}}}{avocado, tomato, potato, pineapple, apple, orange, banana, bag of romaine lettuce, bag of ground coffee, pack of chocolate chip cookies, bag of cheese crackers, box of honey oat cereal, box of penne pasta, box of crackers, box of instant oatmeal, box of fruit ring cereal, bottle of lemonade, bottle of iced tea, bottle of water, bottle of iced coffee, can of sprite, can of coca cola, box of milk}
\taskDetails{4}{26.6}{\ding{51} & \ding{55} & \ding{51} & \ding{51} & \ding{51} & \ding{55}}{\ding{51} & \ding{55} & \ding{51} & \ding{51} & \ding{51} & \ding{51}}
\end{taskHeader}
\begin{taskSteps}{04.}{\appTaskName{checkout_grocery_at_self_checkout_counter}}{Supermarket}
\taskRow{1}{Pick up the \texttt{\{grocery\}} from the shopping basket.}{\includegraphics[height=\taskImageHeight,width=\linewidth,keepaspectratio]{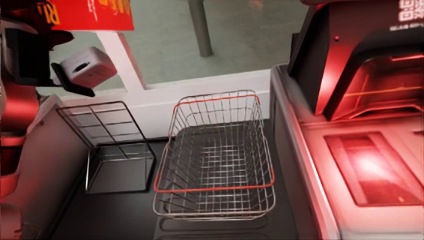}}
\taskRow{2}{Scan the \texttt{\{grocery\}} at the self-checkout counter.}{\includegraphics[height=\taskImageHeight,width=\linewidth,keepaspectratio]{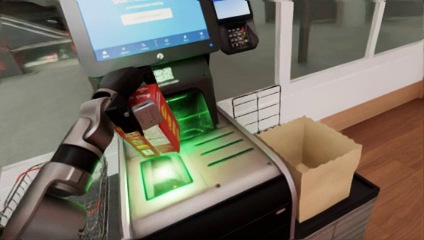}}
\taskRow{3}{Walk to the paper grocery bag.}{\includegraphics[height=\taskImageHeight,width=\linewidth,keepaspectratio]{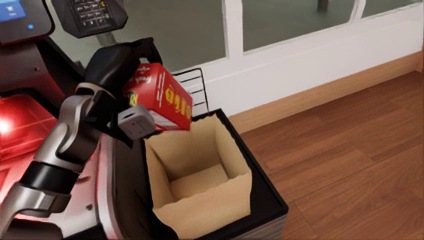}}
\taskRow{4}{Put the \texttt{\{grocery\}} inside the paper grocery bag.}{\includegraphics[height=\taskImageHeight,width=\linewidth,keepaspectratio]{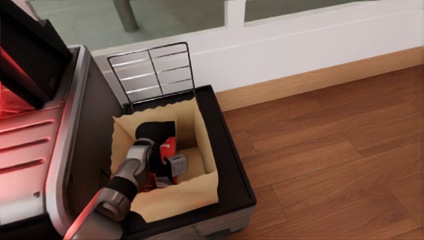}}
\end{taskSteps}
\taskGap
\begin{taskHeader}
\hypertarget{item-05}{}\taskStart{05.}{\appTaskName{mop_supermarket_floor}}{Supermarket}
\taskInstruction{Grab the mop and mop the dirty patch on the supermarket floor.}
\taskDetails{2}{17.0}{\ding{55} & \ding{55} & \ding{51} & \ding{51} & \ding{51} & \ding{55}}{\ding{55} & \ding{55} & \ding{51} & \ding{51} & \ding{51} & \ding{51}}
\end{taskHeader}
\begin{taskSteps}{05.}{\appTaskName{mop_supermarket_floor}}{Supermarket}
\taskRow{1}{Grab the mop.}{\includegraphics[height=\taskImageHeight,width=\linewidth,keepaspectratio]{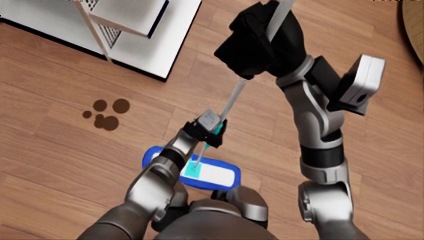}}
\taskRow{2}{Mop the dirty spot on the floor.}{\includegraphics[height=\taskImageHeight,width=\linewidth,keepaspectratio]{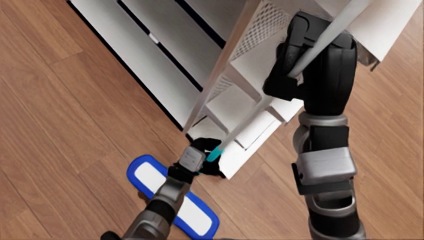}}
\end{taskSteps}
\taskGap
\begin{taskHeader}
\hypertarget{item-06}{}\taskStart{06.}{\appTaskName{checkout_grocery_at_checkout_counter}}{Supermarket}
\taskInstruction{Scan \texttt{\{grocery\#*\}} from the checkout counter over the scanner, one at a time, and put each into the paper grocery bag.}
\taskNames{\texttt{\{grocery\#k\}}}{avocado, tomato, potato, pineapple, apple, orange, banana, bag of romaine lettuce, bag of ground coffee, pack of chocolate chip cookies, bag of cheese crackers, box of honey oat cereal, box of penne pasta, box of crackers, box of instant oatmeal, box of fruit ring cereal, bottle of lemonade, bottle of iced tea, bottle of water, bottle of iced coffee, can of sprite, can of coca cola, box of milk}
\taskNote{Repeat steps 1--3 for each item (one to three), changing \texttt{\#1} to \texttt{\#2} and then \texttt{\#3}.}
\taskDetails{3}{14.8}{\ding{51} & \ding{51} & \ding{51} & \ding{51} & \ding{51} & \ding{55}}{\ding{51} & \ding{51} & \ding{51} & \ding{51} & \ding{51} & \ding{51}}
\end{taskHeader}
\begin{taskSteps}{06.}{\appTaskName{checkout_grocery_at_checkout_counter}}{Supermarket}
\taskRow{1}{Pick up the \texttt{\{grocery\#1\}} from the checkout counter.}{\includegraphics[height=\taskImageHeight,width=\linewidth,keepaspectratio]{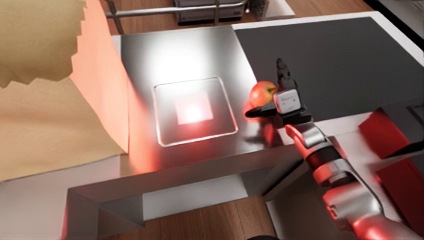}}
\taskRow{2}{Scan the \texttt{\{grocery\#1\}} over the checkout scanner.}{\includegraphics[height=\taskImageHeight,width=\linewidth,keepaspectratio]{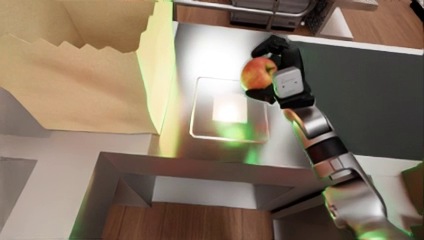}}
\taskRow{3}{Put the \texttt{\{grocery\#1\}} inside the paper grocery bag.}{\includegraphics[height=\taskImageHeight,width=\linewidth,keepaspectratio]{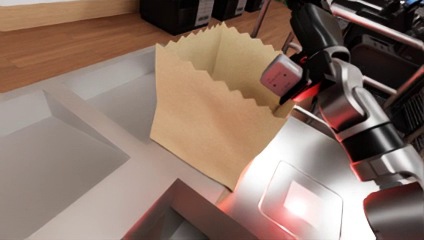}}
\end{taskSteps}
\taskGap
\begin{taskHeader}
\hypertarget{item-07}{}\taskStart{07.}{\appTaskName{load_grocery_from_storage_to_freezer_shelf}}{Supermarket}
\taskInstruction{Put the box of groceries from the storage shelf on the platform trolley, push the trolley through the swing door, and put the box on the freezer shelf.}
\taskDetails{8}{101.5}{\ding{55} & \ding{55} & \ding{51} & \ding{51} & \ding{51} & \ding{55}}{\ding{55} & \ding{55} & \ding{51} & \ding{51} & \ding{51} & \ding{51}}
\end{taskHeader}
\begin{taskSteps}{07.}{\appTaskName{load_grocery_from_storage_to_freezer_shelf}}{Supermarket}
\taskRow{1}{Move to the box of groceries on the storage shelf.}{\includegraphics[height=\taskImageHeight,width=\linewidth,keepaspectratio]{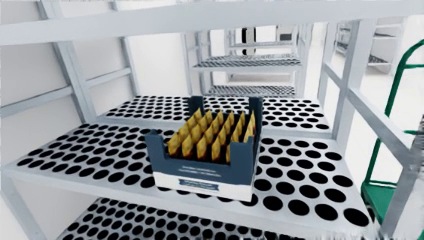}}
\taskRow{2}{Pick up the box of groceries from the storage shelf.}{\includegraphics[height=\taskImageHeight,width=\linewidth,keepaspectratio]{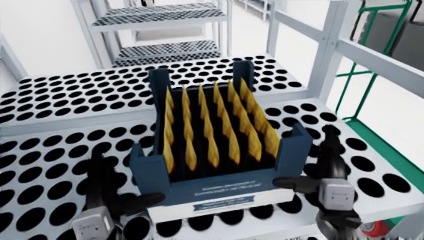}}
\taskRow{3}{Put the box of groceries on the platform trolley.}{\includegraphics[height=\taskImageHeight,width=\linewidth,keepaspectratio]{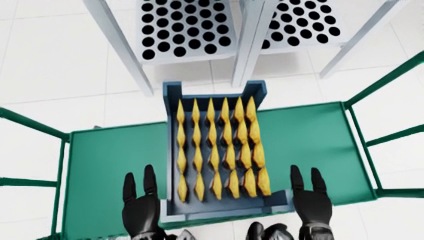}}
\taskRow{4}{Grab the platform trolley.}{\includegraphics[height=\taskImageHeight,width=\linewidth,keepaspectratio]{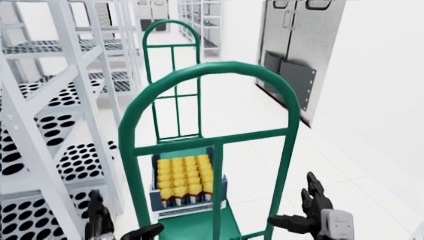}}
\taskRow{5}{Push the platform trolley to open the swing door.}{\includegraphics[height=\taskImageHeight,width=\linewidth,keepaspectratio]{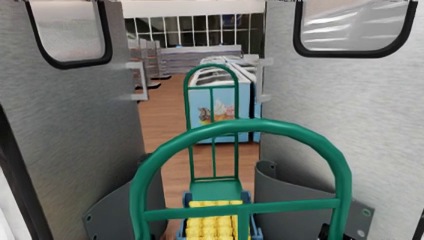}}
\taskRow{6}{Move the loaded platform trolley to the freezer shelf.}{\includegraphics[height=\taskImageHeight,width=\linewidth,keepaspectratio]{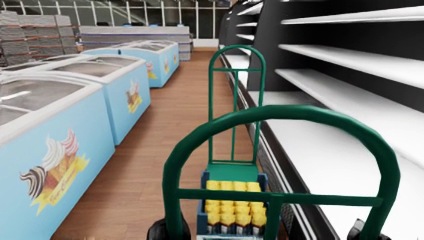}}
\taskRow{7}{Pick up the box of groceries from the platform trolley.}{\includegraphics[height=\taskImageHeight,width=\linewidth,keepaspectratio]{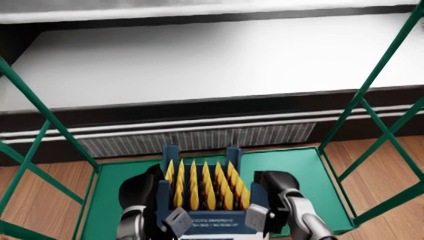}}
\taskRow{8}{Put the box of groceries on the bottom shelf of the freezer.}{\includegraphics[height=\taskImageHeight,width=\linewidth,keepaspectratio]{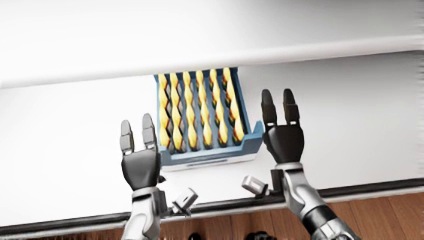}}
\end{taskSteps}
\taskGap
\begin{taskHeader}
\hypertarget{item-08}{}\taskStart{08.}{\appTaskName{load_produce_from_cold_storage_to_shelf}}{Supermarket}
\taskInstruction{Put the cube cardboard box from the storage shelf on the platform trolley, push the platform trolley through the swing door, and pour the \texttt{\{produce\}} onto the produce shelf.}
\taskNames{\texttt{\{produce\}}}{avocado, tomato, potato, pineapple, apple, orange, banana, produce (mixed group)}
\taskDetails{8}{156.4}{\ding{51} & \ding{51} & \ding{51} & \ding{51} & \ding{51} & \ding{55}}{\ding{51} & \ding{51} & \ding{51} & \ding{51} & \ding{51} & \ding{51}}
\end{taskHeader}
\begin{taskSteps}{08.}{\appTaskName{load_produce_from_cold_storage_to_shelf}}{Supermarket}
\taskRow{1}{Move to the cube cardboard box on the storage shelf.}{\includegraphics[height=\taskImageHeight,width=\linewidth,keepaspectratio]{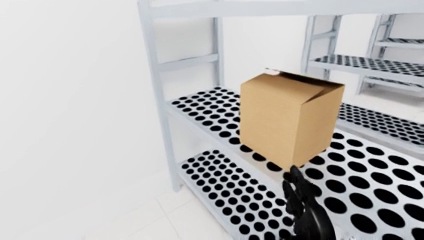}}
\taskRow{2}{Pick up the cube cardboard box from the storage shelf.}{\includegraphics[height=\taskImageHeight,width=\linewidth,keepaspectratio]{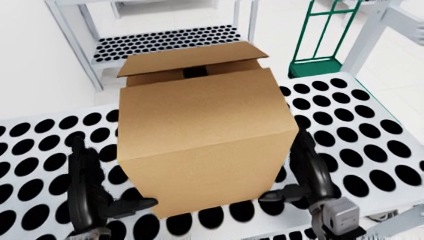}}
\taskRow{3}{Put the cube cardboard box on the platform trolley.}{\includegraphics[height=\taskImageHeight,width=\linewidth,keepaspectratio]{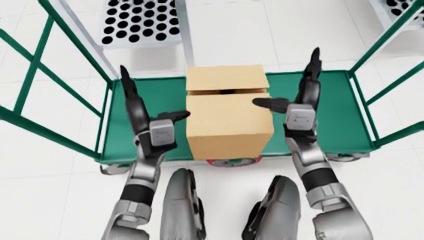}}
\taskRow{4}{Grab the platform trolley.}{\includegraphics[height=\taskImageHeight,width=\linewidth,keepaspectratio]{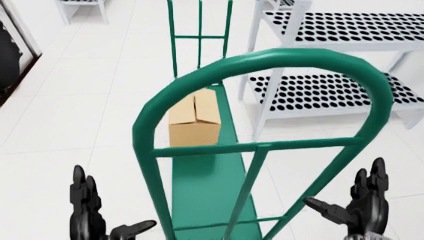}}
\taskRow{5}{Push the platform trolley to open the swing door.}{\includegraphics[height=\taskImageHeight,width=\linewidth,keepaspectratio]{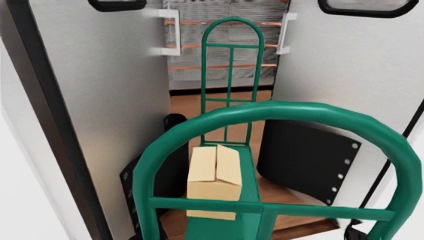}}
\taskRow{6}{Move the loaded platform trolley to the produce shelf.}{\includegraphics[height=\taskImageHeight,width=\linewidth,keepaspectratio]{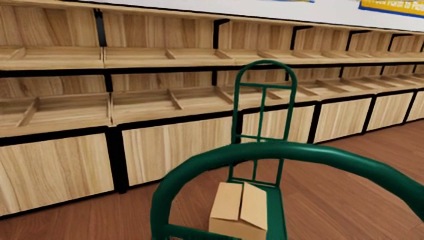}}
\taskRow{7}{Open the cube cardboard box.}{\includegraphics[height=\taskImageHeight,width=\linewidth,keepaspectratio]{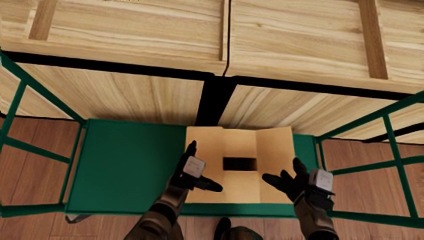}}
\taskRow{8}{Move the \texttt{\{produce\}} from the box onto a single produce shelf.}{\includegraphics[height=\taskImageHeight,width=\linewidth,keepaspectratio]{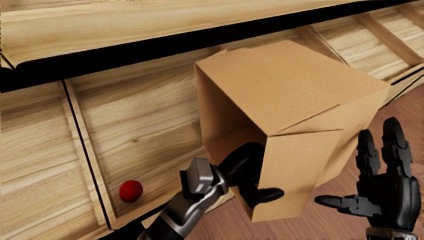}}
\end{taskSteps}
\taskGap
\begin{taskHeader}
\hypertarget{item-09}{}\taskStart{09.}{\appTaskName{pick_grocery_from_left_shelf_to_cart}}{Supermarket}
\taskInstruction{Push the shopping cart to the \texttt{\{grocery\}} on the left aisle shelf, pick up the \texttt{\{grocery\}}, and put the \texttt{\{grocery\}} inside the shopping cart.}
\taskNames{\texttt{\{grocery\}}}{bag of romaine lettuce, bag of ground coffee, pack of chocolate chip cookies, bag of cheese crackers, box of honey oat cereal, box of penne pasta, box of crackers, box of instant oatmeal, box of fruit ring cereal, bottle of lemonade, bottle of iced tea, bottle of water, bottle of iced coffee, can of sprite, can of coca cola, box of milk}
\taskDetails{4}{29.2}{\ding{51} & \ding{55} & \ding{51} & \ding{51} & \ding{51} & \ding{55}}{\ding{51} & \ding{55} & \ding{51} & \ding{51} & \ding{51} & \ding{51}}
\end{taskHeader}
\begin{taskSteps}{09.}{\appTaskName{pick_grocery_from_left_shelf_to_cart}}{Supermarket}
\taskRow{1}{Grab the shopping cart.}{\includegraphics[height=\taskImageHeight,width=\linewidth,keepaspectratio]{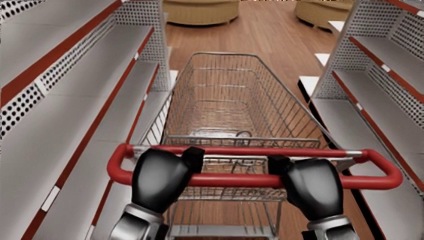}}
\taskRow{2}{Push the shopping cart to the \texttt{\{grocery\}} on the left aisle shelf.}{\includegraphics[height=\taskImageHeight,width=\linewidth,keepaspectratio]{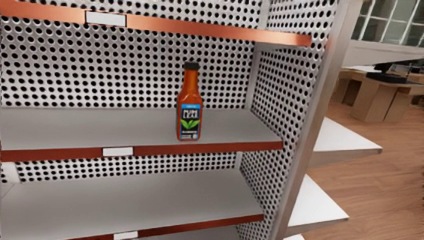}}
\taskRow{3}{Pick up the \texttt{\{grocery\}} from the left aisle shelf.}{\includegraphics[height=\taskImageHeight,width=\linewidth,keepaspectratio]{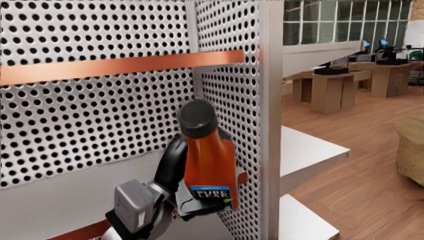}}
\taskRow{4}{Put the \texttt{\{grocery\}} inside the shopping cart.}{\includegraphics[height=\taskImageHeight,width=\linewidth,keepaspectratio]{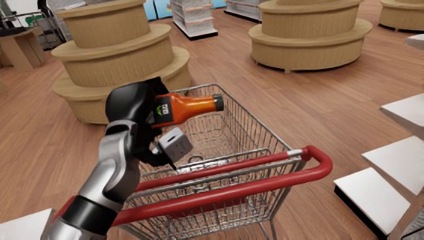}}
\end{taskSteps}
\taskGap
\begin{taskHeader}
\hypertarget{item-10}{}\taskStart{10.}{\appTaskName{pick_produce_from_shelf_to_bucket}}{Supermarket}
\taskInstruction{Pick up the shopping basket, walk to the \texttt{\{produce\}} on the shelf, pick up the \texttt{\{produce\}}, and put the \texttt{\{produce\}} inside the shopping basket.}
\taskNames{\texttt{\{produce\}}}{avocado, tomato, potato, pineapple, apple, orange, banana}
\taskDetails{3}{24.5}{\ding{51} & \ding{55} & \ding{51} & \ding{51} & \ding{51} & \ding{55}}{\ding{51} & \ding{55} & \ding{51} & \ding{51} & \ding{51} & \ding{51}}
\end{taskHeader}
\begin{taskSteps}{10.}{\appTaskName{pick_produce_from_shelf_to_bucket}}{Supermarket}
\taskRow{1}{Pick up the shopping basket and move next to the \texttt{\{produce\}} on the shelf.}{\includegraphics[height=\taskImageHeight,width=\linewidth,keepaspectratio]{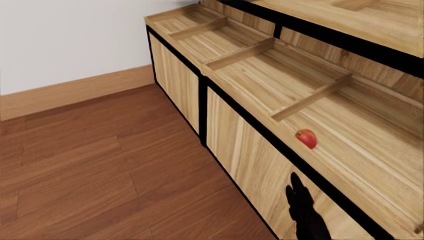}}
\taskRow{2}{Pick up the \texttt{\{produce\}} from the shelf.}{\includegraphics[height=\taskImageHeight,width=\linewidth,keepaspectratio]{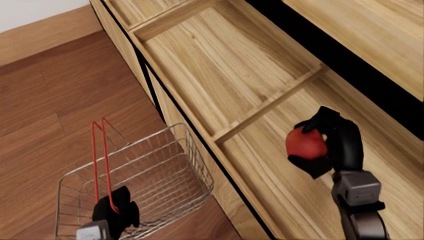}}
\taskRow{3}{Put the \texttt{\{produce\}} inside the shopping basket.}{\includegraphics[height=\taskImageHeight,width=\linewidth,keepaspectratio]{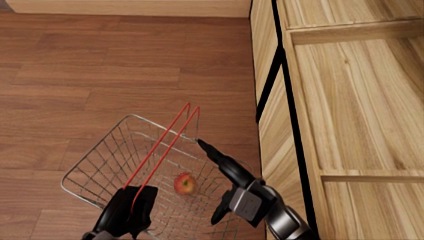}}
\end{taskSteps}
\taskGap
\begin{taskHeader}
\hypertarget{item-11}{}\taskStart{11.}{\appTaskName{pour_trash_from_trash_bin_into_trash_cart}}{Office}
\taskInstruction{Push the janitor cart to each of the three trash cans, empty every trash can into the janitor cart, and put each trash can back on the floor.}
\taskDetails{10}{154.7}{\ding{51} & \ding{51} & \ding{51} & \ding{51} & \ding{51} & \ding{55}}{\ding{51} & \ding{51} & \ding{51} & \ding{51} & \ding{51} & \ding{51}}
\end{taskHeader}
\begin{taskSteps}{11.}{\appTaskName{pour_trash_from_trash_bin_into_trash_cart}}{Office}
\taskRow{1}{Grab the janitor cart.}{\includegraphics[height=\taskImageHeight,width=\linewidth,keepaspectratio]{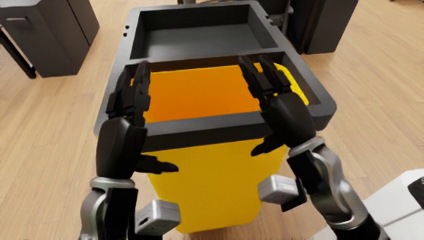}}
\taskRow{2}{Approach the first trash can.}{\includegraphics[height=\taskImageHeight,width=\linewidth,keepaspectratio]{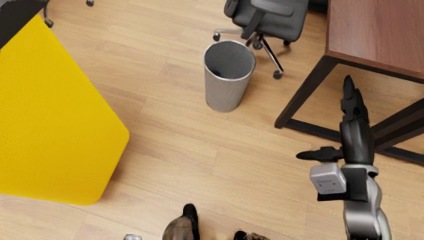}}
\taskRow{3}{Pick up the first trash can from the floor.}{\includegraphics[height=\taskImageHeight,width=\linewidth,keepaspectratio]{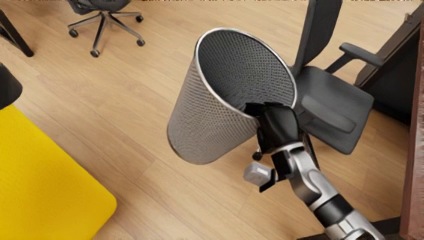}}
\taskRow{4}{Empty the first trash can into the janitor cart and put the trash can back on the floor.}{\includegraphics[height=\taskImageHeight,width=\linewidth,keepaspectratio]{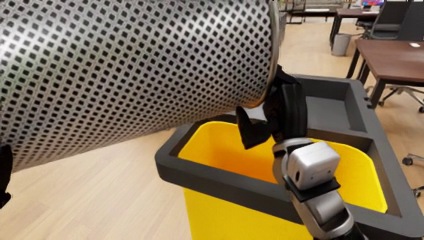}}
\taskRow{5}{Push the janitor cart to the second trash can.}{\includegraphics[height=\taskImageHeight,width=\linewidth,keepaspectratio]{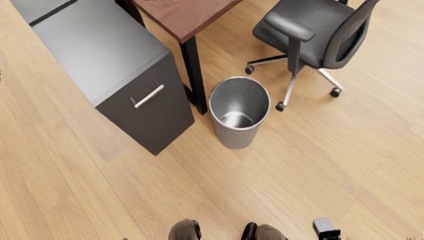}}
\taskRow{6}{Pick up the second trash can from the floor.}{\includegraphics[height=\taskImageHeight,width=\linewidth,keepaspectratio]{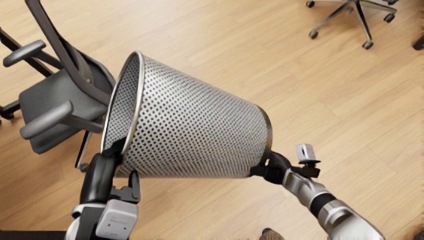}}
\taskRow{7}{Empty the second trash can into the janitor cart and put the trash can back on the floor.}{\includegraphics[height=\taskImageHeight,width=\linewidth,keepaspectratio]{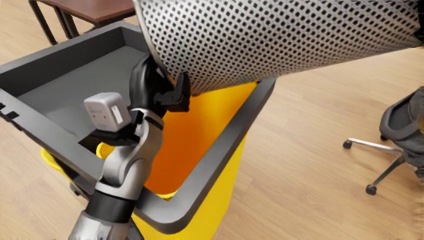}}
\taskRow{8}{Push the janitor cart to the third trash can.}{\includegraphics[height=\taskImageHeight,width=\linewidth,keepaspectratio]{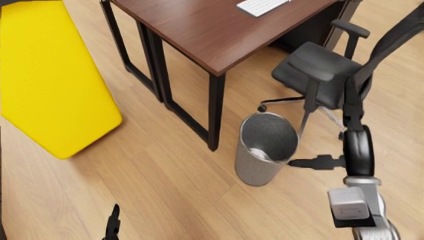}}
\taskRow{9}{Pick up the third trash can from the floor.}{\includegraphics[height=\taskImageHeight,width=\linewidth,keepaspectratio]{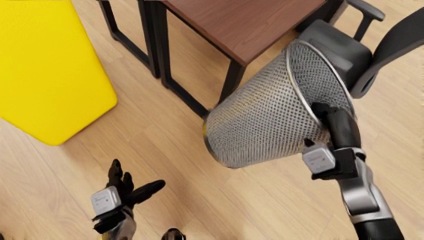}}
\taskRow{10}{Empty the third trash can into the janitor cart and put the trash can back on the floor.}{\includegraphics[height=\taskImageHeight,width=\linewidth,keepaspectratio]{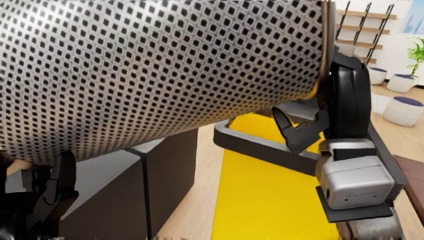}}
\end{taskSteps}
\taskGap
\begin{taskHeader}
\hypertarget{item-12}{}\taskStart{12.}{\appTaskName{step_on_trash_bin_and_throw_trash}}{Office}
\taskInstruction{Pick up the \texttt{\{trash\#1\}} on the right and the \texttt{\{trash\#2\}} on the left, walk to the pedal trash bin, step on the pedal, and throw the trash inside.}
\taskNames{\texttt{\{trash\#k\}}}{crushed water bottle, McDonald's cup, paper ball}
\taskDetails{7}{41.6}{\ding{51} & \ding{55} & \ding{51} & \ding{51} & \ding{51} & \ding{55}}{\ding{51} & \ding{55} & \ding{51} & \ding{51} & \ding{51} & \ding{51}}
\end{taskHeader}
\begin{taskSteps}{12.}{\appTaskName{step_on_trash_bin_and_throw_trash}}{Office}
\taskRow{1}{Approach the \texttt{\{trash\#1\}} on the right.}{\includegraphics[height=\taskImageHeight,width=\linewidth,keepaspectratio]{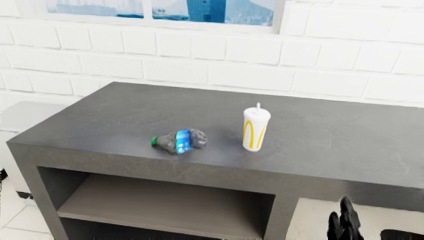}}
\taskRow{2}{Pick up the \texttt{\{trash\#1\}} on the right.}{\includegraphics[height=\taskImageHeight,width=\linewidth,keepaspectratio]{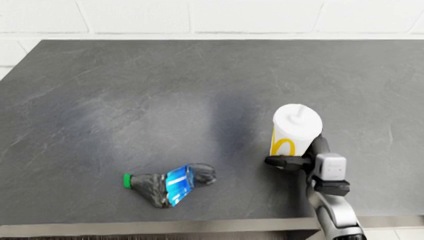}}
\taskRow{3}{Approach the \texttt{\{trash\#2\}} on the left.}{\includegraphics[height=\taskImageHeight,width=\linewidth,keepaspectratio]{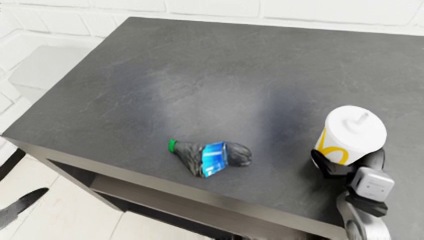}}
\taskRow{4}{Pick up the \texttt{\{trash\#2\}} on the left.}{\includegraphics[height=\taskImageHeight,width=\linewidth,keepaspectratio]{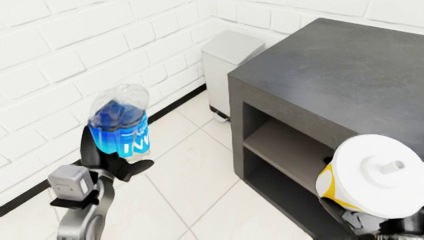}}
\taskRow{5}{Carry the trash to the pedal trash bin.}{\includegraphics[height=\taskImageHeight,width=\linewidth,keepaspectratio]{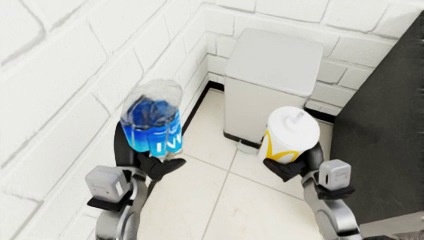}}
\taskRow{6}{Step on the pedal to open the lid of the pedal trash bin.}{\includegraphics[height=\taskImageHeight,width=\linewidth,keepaspectratio]{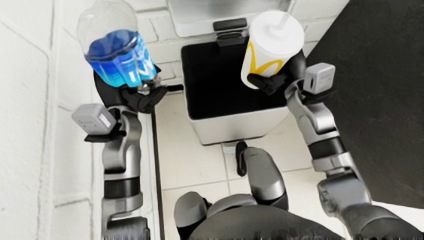}}
\taskRow{7}{Put both pieces of trash in the pedal trash bin.}{\includegraphics[height=\taskImageHeight,width=\linewidth,keepaspectratio]{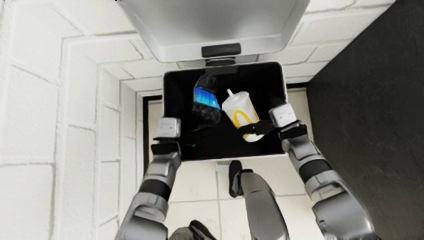}}
\end{taskSteps}
\taskGap
\begin{taskHeader}
\hypertarget{item-13}{}\taskStart{13.}{\appTaskName{open_door_and_put_folder_on_the_desk}}{Office}
\taskInstruction{Pick up the folder from the long white table, open the wooden door, walk through the wooden door, and put the folder on the conference table.}
\taskDetails{6}{60.2}{\ding{51} & \ding{55} & \ding{51} & \ding{51} & \ding{51} & \ding{55}}{\ding{51} & \ding{55} & \ding{51} & \ding{51} & \ding{51} & \ding{51}}
\end{taskHeader}
\begin{taskSteps}{13.}{\appTaskName{open_door_and_put_folder_on_the_desk}}{Office}
\taskRow{1}{Move to the folder on the long white table.}{\includegraphics[height=\taskImageHeight,width=\linewidth,keepaspectratio]{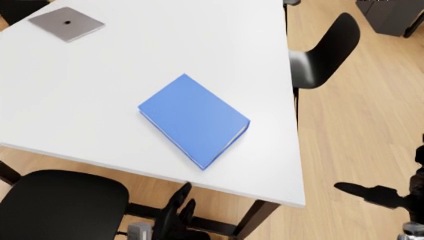}}
\taskRow{2}{Pick up the folder from the long white table.}{\includegraphics[height=\taskImageHeight,width=\linewidth,keepaspectratio]{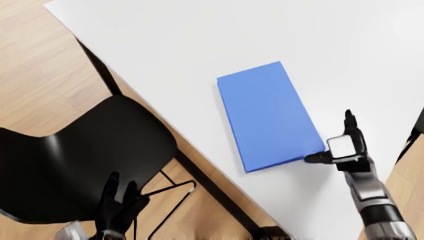}}
\taskRow{3}{Move to the wooden door.}{\includegraphics[height=\taskImageHeight,width=\linewidth,keepaspectratio]{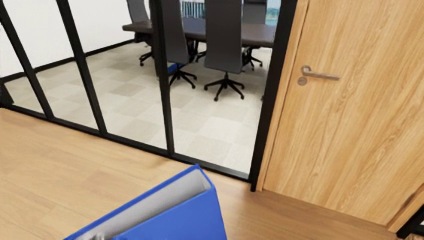}}
\taskRow{4}{Open the wooden door.}{\includegraphics[height=\taskImageHeight,width=\linewidth,keepaspectratio]{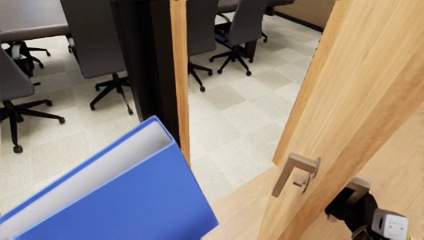}}
\taskRow{5}{Move to the conference table.}{\includegraphics[height=\taskImageHeight,width=\linewidth,keepaspectratio]{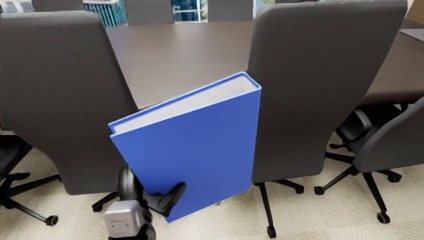}}
\taskRow{6}{Put the folder on the conference table.}{\includegraphics[height=\taskImageHeight,width=\linewidth,keepaspectratio]{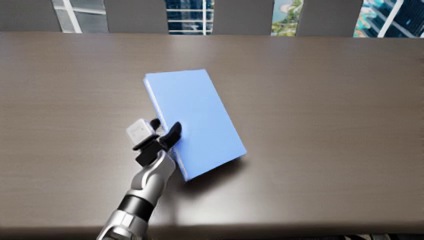}}
\end{taskSteps}
\taskGap
\begin{taskHeader}
\hypertarget{item-14}{}\taskStart{14.}{\appTaskName{load_paper_to_printer}}{Office}
\taskInstruction{Take the stack of paper from the desk, put the stack of paper inside the office printer, and close the office printer.}
\taskDetails{6}{46.6}{\ding{55} & \ding{55} & \ding{51} & \ding{51} & \ding{51} & \ding{55}}{\ding{55} & \ding{55} & \ding{51} & \ding{51} & \ding{51} & \ding{51}}
\end{taskHeader}
\begin{taskSteps}{14.}{\appTaskName{load_paper_to_printer}}{Office}
\taskRow{1}{Move to the stack of paper on the desk.}{\includegraphics[height=\taskImageHeight,width=\linewidth,keepaspectratio]{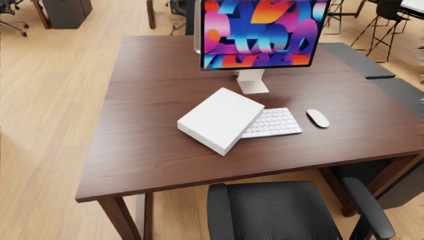}}
\taskRow{2}{Pick up the stack of paper from the desk.}{\includegraphics[height=\taskImageHeight,width=\linewidth,keepaspectratio]{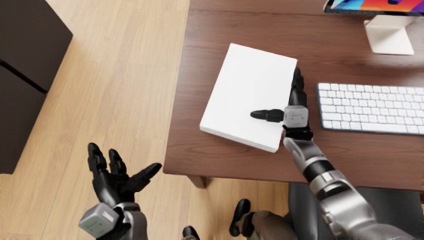}}
\taskRow{3}{Move to the office printer.}{\includegraphics[height=\taskImageHeight,width=\linewidth,keepaspectratio]{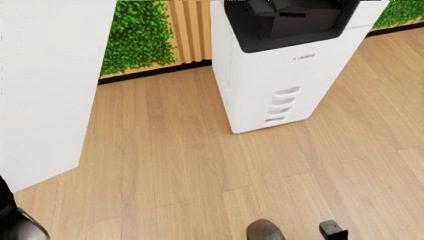}}
\taskRow{4}{Open the printer's top paper drawer.}{\includegraphics[height=\taskImageHeight,width=\linewidth,keepaspectratio]{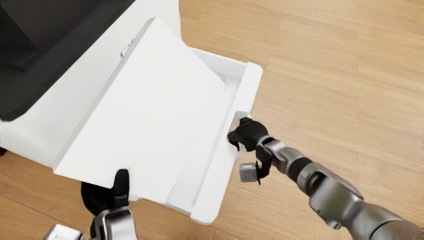}}
\taskRow{5}{Put the stack of paper in the printer's top drawer.}{\includegraphics[height=\taskImageHeight,width=\linewidth,keepaspectratio]{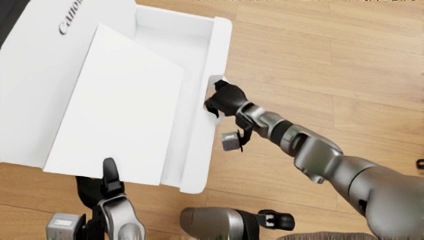}}
\taskRow{6}{Close the printer's top drawer.}{\includegraphics[height=\taskImageHeight,width=\linewidth,keepaspectratio]{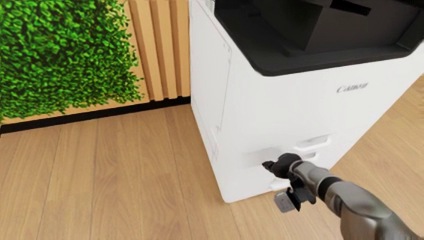}}
\end{taskSteps}
\taskGap
\begin{taskHeader}
\hypertarget{item-15}{}\taskStart{15.}{\appTaskName{collect_folders_into_box}}{Office}
\taskInstruction{Put \texttt{\{folder\#*\}} from the long white table inside the large cardboard box.}
\taskNames{\texttt{\{folder\#k\}}}{black folder, red folder, blue folder, green folder, yellow folder}
\taskNote{Repeat steps 1--2 for each item (one to three), changing \texttt{\#1} to \texttt{\#2} and then \texttt{\#3}.}
\taskDetails{2}{41.9}{\ding{51} & \ding{51} & \ding{51} & \ding{51} & \ding{51} & \ding{55}}{\ding{51} & \ding{51} & \ding{51} & \ding{51} & \ding{51} & \ding{51}}
\end{taskHeader}
\begin{taskSteps}{15.}{\appTaskName{collect_folders_into_box}}{Office}
\taskRow{1}{Pick up the \texttt{\{folder\#1\}} from the long white table.}{\includegraphics[height=\taskImageHeight,width=\linewidth,keepaspectratio]{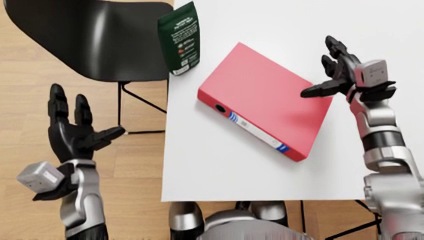}}
\taskRow{2}{Put the \texttt{\{folder\#1\}} inside the large cardboard box.}{\includegraphics[height=\taskImageHeight,width=\linewidth,keepaspectratio]{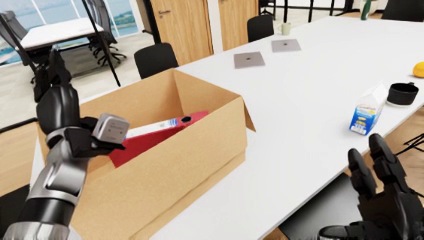}}
\end{taskSteps}
\taskGap
\begin{taskHeader}
\hypertarget{item-16}{}\taskStart{16.}{\appTaskName{clean_up_desktop}}{Office}
\taskInstruction{Throw \texttt{\{trash\#*\}} from the desk into the trash can one at a time.}
\taskNames{\texttt{\{trash\#k\}}}{crushed water bottle, McDonald's cup, paper ball}
\taskNote{Repeat steps 1--4 for each item (one to three), changing \texttt{\#1} to \texttt{\#2} and then \texttt{\#3}.}
\taskDetails{4}{26.8}{\ding{51} & \ding{51} & \ding{51} & \ding{51} & \ding{51} & \ding{55}}{\ding{51} & \ding{51} & \ding{51} & \ding{51} & \ding{51} & \ding{51}}
\end{taskHeader}
\begin{taskSteps}{16.}{\appTaskName{clean_up_desktop}}{Office}
\taskRow{1}{Move to the \texttt{\{trash\#1\}} on the desk.}{\includegraphics[height=\taskImageHeight,width=\linewidth,keepaspectratio]{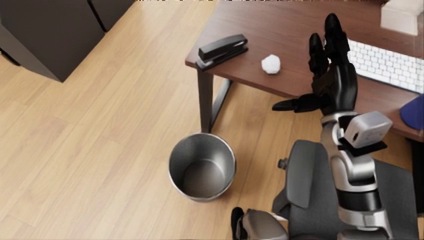}}
\taskRow{2}{Pick up the \texttt{\{trash\#1\}} from the desk.}{\includegraphics[height=\taskImageHeight,width=\linewidth,keepaspectratio]{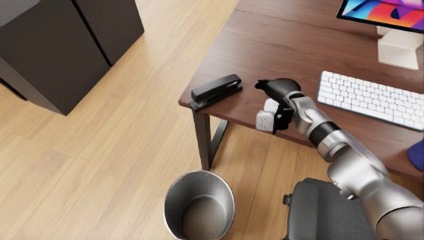}}
\taskRow{3}{Carry the \texttt{\{trash\#1\}} to a trash can.}{\includegraphics[height=\taskImageHeight,width=\linewidth,keepaspectratio]{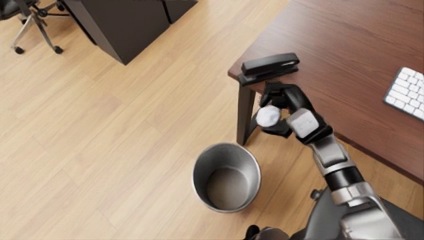}}
\taskRow{4}{Put the \texttt{\{trash\#1\}} in the trash can.}{\includegraphics[height=\taskImageHeight,width=\linewidth,keepaspectratio]{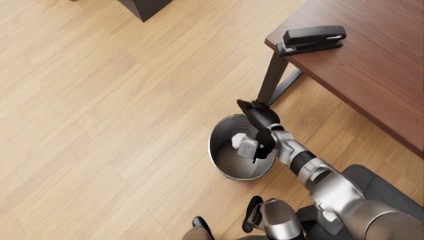}}
\end{taskSteps}
\taskGap
\begin{taskHeader}
\hypertarget{item-17}{}\taskStart{17.}{\appTaskName{load_water_bottle_onto_dispenser}}{Office}
\taskInstruction{Pick up the water jug from the floor and put the water jug on the water dispenser.}
\taskDetails{2}{34.4}{\ding{55} & \ding{55} & \ding{51} & \ding{51} & \ding{51} & \ding{55}}{\ding{55} & \ding{55} & \ding{51} & \ding{51} & \ding{51} & \ding{51}}
\end{taskHeader}
\begin{taskSteps}{17.}{\appTaskName{load_water_bottle_onto_dispenser}}{Office}
\taskRow{1}{Pick up the water jug from the floor.}{\includegraphics[height=\taskImageHeight,width=\linewidth,keepaspectratio]{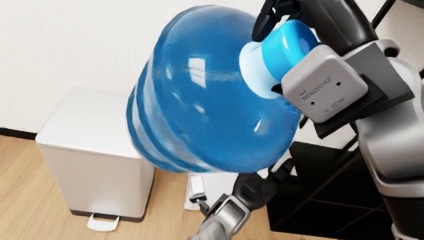}}
\taskRow{2}{Attach the water jug to the water dispenser.}{\includegraphics[height=\taskImageHeight,width=\linewidth,keepaspectratio]{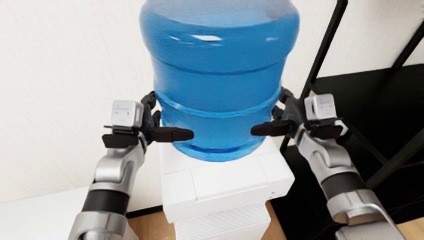}}
\end{taskSteps}
\taskGap
\begin{taskHeader}
\hypertarget{item-18}{}\taskStart{18.}{\appTaskName{heat_meal_box}}{Office\quad\hyperref[lst:heat_meal_box]{Listing~\ref*{lst:heat_meal_box}}}
\taskInstruction{Take the meal box out of the refrigerator, heat the meal box in the microwave, and put the meal box on the kitchen island.}
\taskDetails{12}{113.8}{\ding{55} & \ding{55} & \ding{51} & \ding{51} & \ding{51} & \ding{55}}{\ding{55} & \ding{55} & \ding{51} & \ding{51} & \ding{51} & \ding{51}}
\end{taskHeader}
\begin{taskSteps}{18.}{\appTaskName{heat_meal_box}}{Office}
\taskRow{1}{Open the refrigerator.}{\includegraphics[height=\taskImageHeight,width=\linewidth,keepaspectratio]{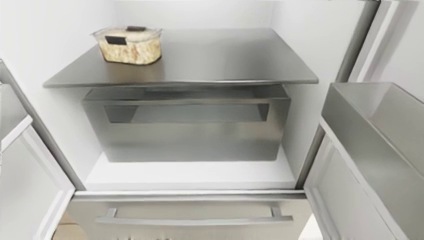}}
\taskRow{2}{Pick up the meal box from the refrigerator.}{\includegraphics[height=\taskImageHeight,width=\linewidth,keepaspectratio]{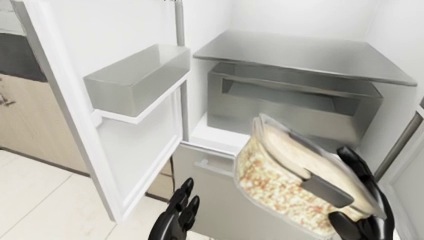}}
\taskRow{3}{Close the refrigerator.}{\includegraphics[height=\taskImageHeight,width=\linewidth,keepaspectratio]{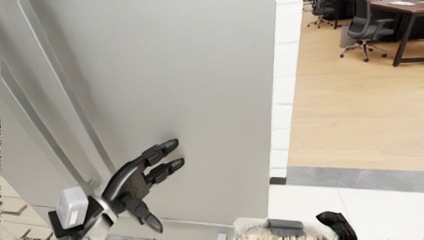}}
\taskRow{4}{Move to the microwave.}{\includegraphics[height=\taskImageHeight,width=\linewidth,keepaspectratio]{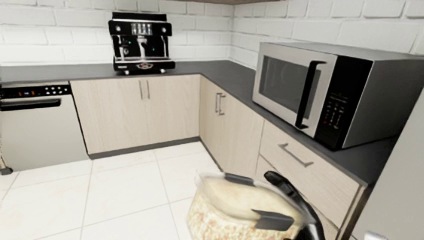}}
\taskRow{5}{Open the microwave.}{\includegraphics[height=\taskImageHeight,width=\linewidth,keepaspectratio]{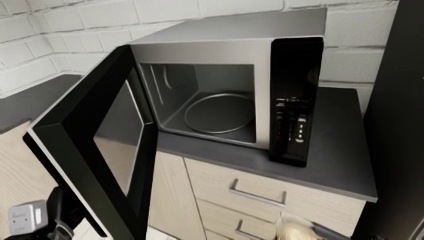}}
\taskRow{6}{Put the meal box inside the microwave.}{\includegraphics[height=\taskImageHeight,width=\linewidth,keepaspectratio]{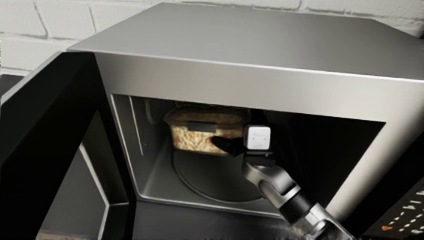}}
\taskRow{7}{Close the microwave.}{\includegraphics[height=\taskImageHeight,width=\linewidth,keepaspectratio]{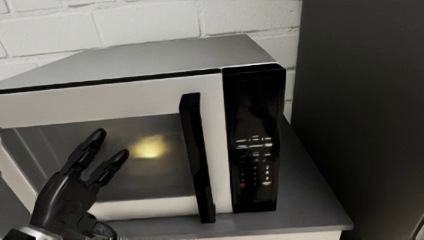}}
\taskRow{8}{Heat the meal box in the microwave.}{\includegraphics[height=\taskImageHeight,width=\linewidth,keepaspectratio]{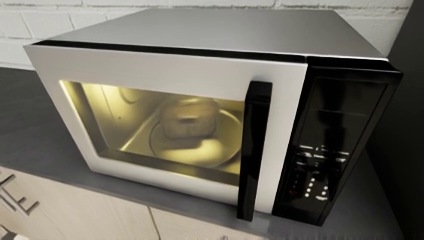}}
\taskRow{9}{Open the microwave again.}{\includegraphics[height=\taskImageHeight,width=\linewidth,keepaspectratio]{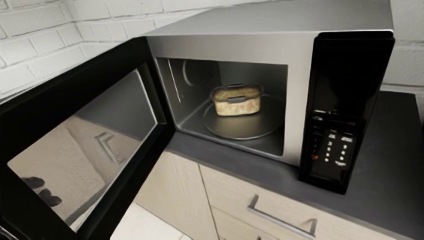}}
\taskRow{10}{Take the meal box out of the microwave.}{\includegraphics[height=\taskImageHeight,width=\linewidth,keepaspectratio]{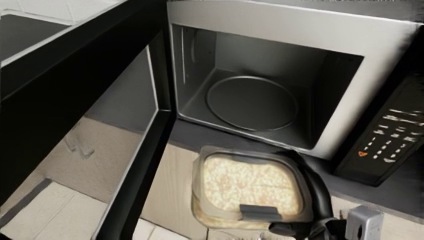}}
\taskRow{11}{Close the microwave again.}{\includegraphics[height=\taskImageHeight,width=\linewidth,keepaspectratio]{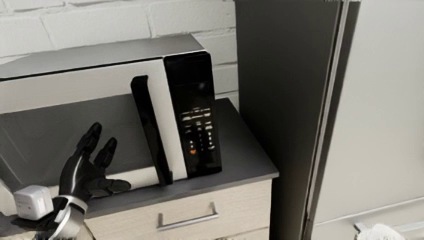}}
\taskRow{12}{Put the meal box on the kitchen island.}{\includegraphics[height=\taskImageHeight,width=\linewidth,keepaspectratio]{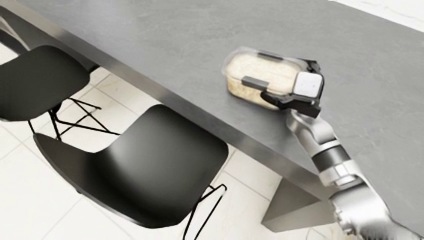}}
\end{taskSteps}
\taskGap
\begin{taskHeader}
\hypertarget{item-19}{}\taskStart{19.}{\appTaskName{make_coffee}}{Office}
\taskInstruction{Tamp the coffee and attach the portafilter, fill the black mug with coffee, and put the black mug on the kitchen island.}
\taskDetails{11}{155.9}{\ding{55} & \ding{55} & \ding{51} & \ding{51} & \ding{51} & \ding{55}}{\ding{55} & \ding{55} & \ding{51} & \ding{51} & \ding{51} & \ding{51}}
\end{taskHeader}
\begin{taskSteps}{19.}{\appTaskName{make_coffee}}{Office}
\taskRow{1}{Pick up the espresso tamper from the coffee machine.}{\includegraphics[height=\taskImageHeight,width=\linewidth,keepaspectratio]{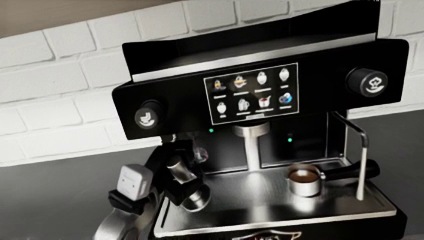}}
\taskRow{2}{Put the espresso tamper inside the portafilter.}{\includegraphics[height=\taskImageHeight,width=\linewidth,keepaspectratio]{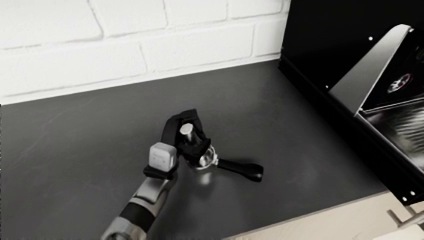}}
\taskRow{3}{Remove the espresso tamper from the portafilter.}{\includegraphics[height=\taskImageHeight,width=\linewidth,keepaspectratio]{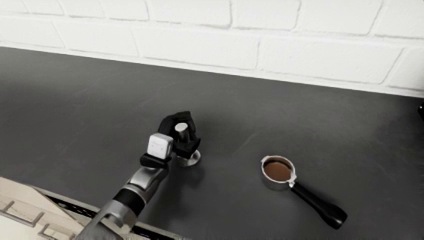}}
\taskRow{4}{Attach the portafilter to the coffee machine.}{\includegraphics[height=\taskImageHeight,width=\linewidth,keepaspectratio]{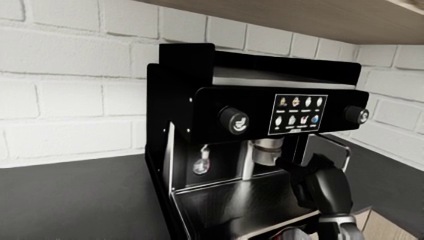}}
\taskRow{5}{Move to the dishwasher.}{\includegraphics[height=\taskImageHeight,width=\linewidth,keepaspectratio]{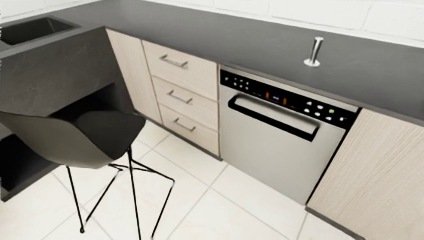}}
\taskRow{6}{Open the dishwasher.}{\includegraphics[height=\taskImageHeight,width=\linewidth,keepaspectratio]{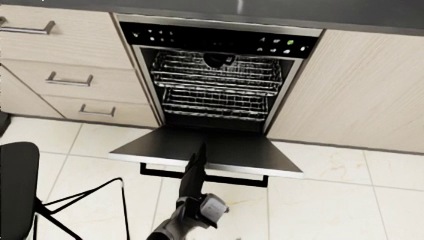}}
\taskRow{7}{Pick up the black mug from the dishwasher.}{\includegraphics[height=\taskImageHeight,width=\linewidth,keepaspectratio]{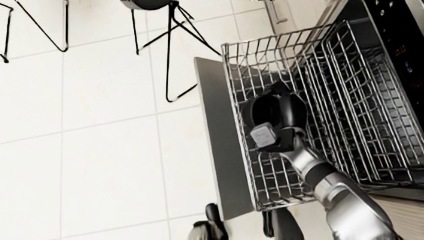}}
\taskRow{8}{Close the dishwasher.}{\includegraphics[height=\taskImageHeight,width=\linewidth,keepaspectratio]{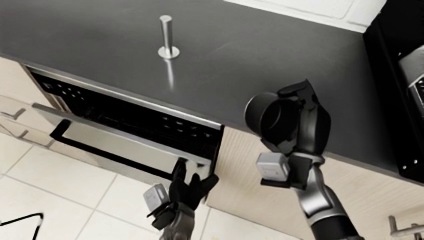}}
\taskRow{9}{Place the black mug under the portafilter.}{\includegraphics[height=\taskImageHeight,width=\linewidth,keepaspectratio]{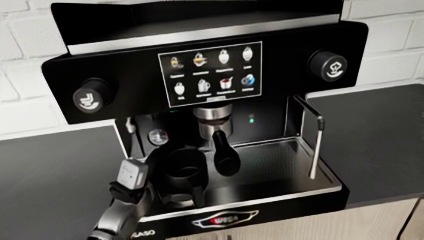}}
\taskRow{10}{Fill the black mug with coffee.}{\includegraphics[height=\taskImageHeight,width=\linewidth,keepaspectratio]{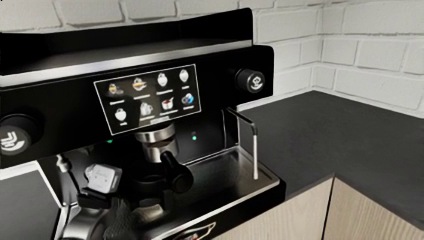}}
\taskRow{11}{Put the black mug on the kitchen island.}{\includegraphics[height=\taskImageHeight,width=\linewidth,keepaspectratio]{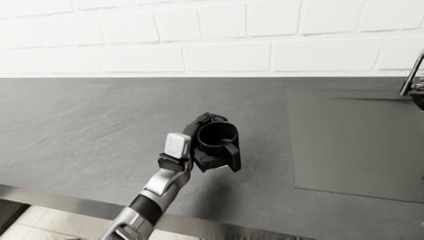}}
\end{taskSteps}
\taskGap
\begin{taskHeader}
\hypertarget{item-20}{}\taskStart{20.}{\appTaskName{pick_up_stapler_from_ground_and_put_on_desk}}{Office}
\taskInstruction{Walk to the stapler on the floor, pick up the stapler, and put the stapler on the desk.}
\taskDetails{3}{36.2}{\ding{55} & \ding{55} & \ding{51} & \ding{51} & \ding{51} & \ding{55}}{\ding{55} & \ding{55} & \ding{51} & \ding{51} & \ding{51} & \ding{51}}
\end{taskHeader}
\begin{taskSteps}{20.}{\appTaskName{pick_up_stapler_from_ground_and_put_on_desk}}{Office}
\taskRow{1}{Move to the stapler on the floor.}{\includegraphics[height=\taskImageHeight,width=\linewidth,keepaspectratio]{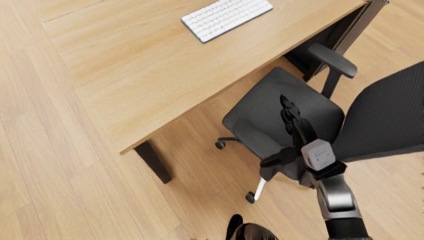}}
\taskRow{2}{Pick up the stapler from the floor.}{\includegraphics[height=\taskImageHeight,width=\linewidth,keepaspectratio]{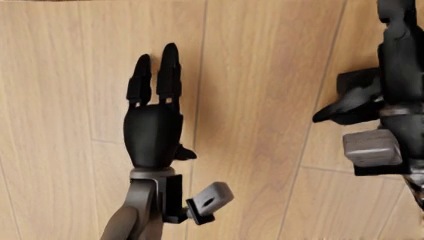}}
\taskRow{3}{Put the stapler on the desk.}{\includegraphics[height=\taskImageHeight,width=\linewidth,keepaspectratio]{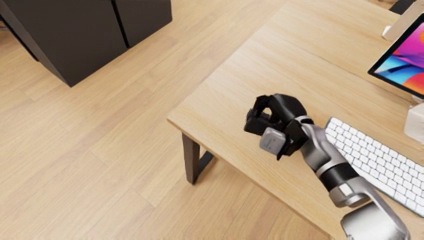}}
\end{taskSteps}
\taskGap
\begin{taskHeader}
\hypertarget{item-21}{}\taskStart{21.}{\appTaskName{cut_vegetables}}{Restaurant}
\taskInstruction{Pick up the knife, cut the \texttt{\{vegetable\}} into four pieces, and put all four pieces into the cooking pot.}
\taskNames{\texttt{\{vegetable\}}}{tomato, onion, cucumber, eggplant}
\taskDetails{8}{80.2}{\ding{51} & \ding{55} & \ding{51} & \ding{51} & \ding{51} & \ding{55}}{\ding{51} & \ding{55} & \ding{51} & \ding{51} & \ding{51} & \ding{51}}
\end{taskHeader}
\begin{taskSteps}{21.}{\appTaskName{cut_vegetables}}{Restaurant}
\taskRow{1}{Pick up the knife from the long dining table.}{\includegraphics[height=\taskImageHeight,width=\linewidth,keepaspectratio]{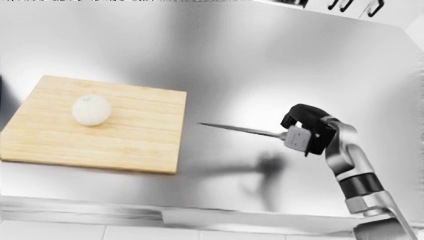}}
\taskRow{2}{Cut the \texttt{\{vegetable\}} in half.}{\includegraphics[height=\taskImageHeight,width=\linewidth,keepaspectratio]{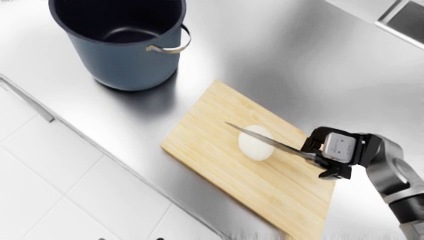}}
\taskRow{3}{Cut one half of the \texttt{\{vegetable\}} in half.}{\includegraphics[height=\taskImageHeight,width=\linewidth,keepaspectratio]{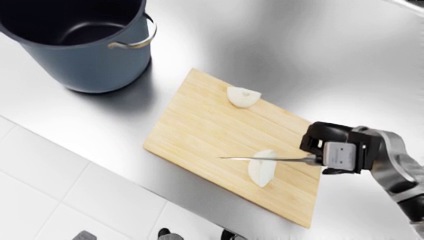}}
\taskRow{4}{Cut the other half of the \texttt{\{vegetable\}} in half.}{\includegraphics[height=\taskImageHeight,width=\linewidth,keepaspectratio]{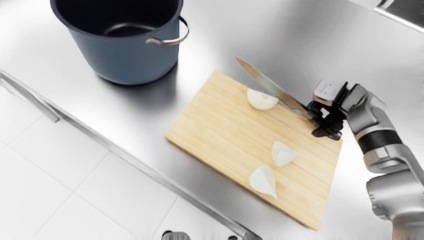}}
\taskRow{5}{Put the first piece of \texttt{\{vegetable\}} into the cooking pot.}{\includegraphics[height=\taskImageHeight,width=\linewidth,keepaspectratio]{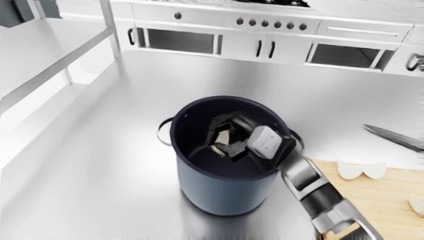}}
\taskRow{6}{Put the second piece of \texttt{\{vegetable\}} into the cooking pot.}{\includegraphics[height=\taskImageHeight,width=\linewidth,keepaspectratio]{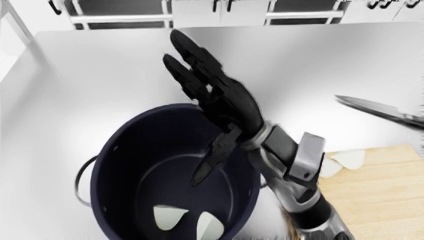}}
\taskRow{7}{Put the third piece of \texttt{\{vegetable\}} into the cooking pot.}{\includegraphics[height=\taskImageHeight,width=\linewidth,keepaspectratio]{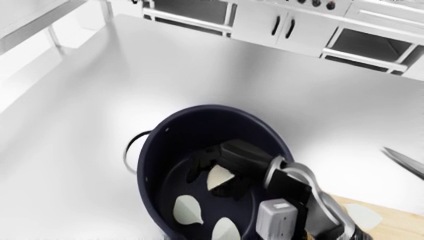}}
\taskRow{8}{Put the fourth piece of \texttt{\{vegetable\}} into the cooking pot.}{\includegraphics[height=\taskImageHeight,width=\linewidth,keepaspectratio]{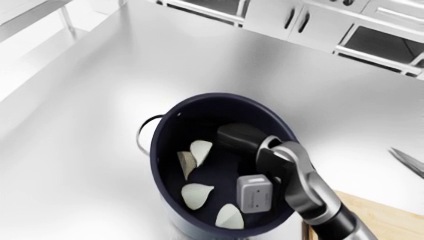}}
\end{taskSteps}
\taskGap
\begin{taskHeader}
\hypertarget{item-22}{}\taskStart{22.}{\appTaskName{flip_patty}}{Restaurant}
\taskInstruction{Turn on the stove, flip the burger patty over with the spatula, and let the burger patty cook on the stove.}
\taskDetails{4}{29.3}{\ding{55} & \ding{55} & \ding{51} & \ding{51} & \ding{51} & \ding{55}}{\ding{55} & \ding{55} & \ding{51} & \ding{51} & \ding{51} & \ding{51}}
\end{taskHeader}
\begin{taskSteps}{22.}{\appTaskName{flip_patty}}{Restaurant}
\taskRow{1}{Turn on the stove.}{\includegraphics[height=\taskImageHeight,width=\linewidth,keepaspectratio]{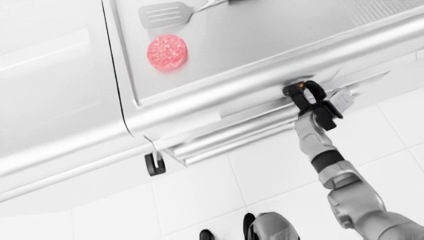}}
\taskRow{2}{Pick up the spatula from the stove.}{\includegraphics[height=\taskImageHeight,width=\linewidth,keepaspectratio]{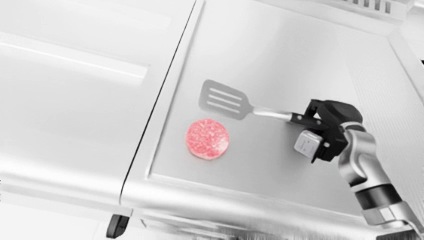}}
\taskRow{3}{Flip the burger patty over on the stove.}{\includegraphics[height=\taskImageHeight,width=\linewidth,keepaspectratio]{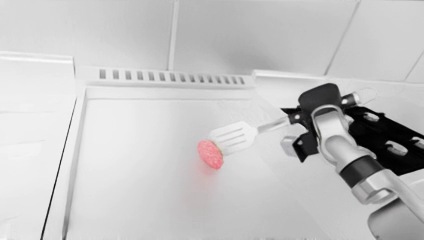}}
\taskRow{4}{Cook the burger patty on the stove.}{\includegraphics[height=\taskImageHeight,width=\linewidth,keepaspectratio]{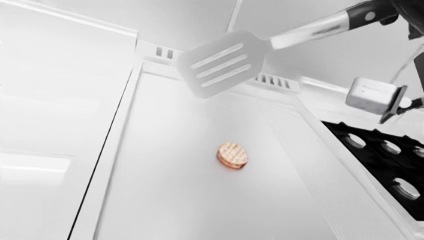}}
\end{taskSteps}
\taskGap
\begin{taskHeader}
\hypertarget{item-23}{}\taskStart{23.}{\appTaskName{make_soup}}{Restaurant}
\taskInstruction{Pour from the \texttt{\{broth\}} into the cooking pot with the \texttt{\{pieces\}}, put the cooking pot on the stove, and turn on the stove to cook the soup.}
\taskNames{\texttt{\{broth\}}}{box of chicken broth, box of beef broth}
\taskNames{\texttt{\{pieces\}}}{quarter cucumber, quarter eggplant, quarter onion, quarter tomato, vegetables (mixed group)}
\taskDetails{6}{76.9}{\ding{51} & \ding{55} & \ding{51} & \ding{51} & \ding{51} & \ding{55}}{\ding{51} & \ding{55} & \ding{51} & \ding{51} & \ding{51} & \ding{51}}
\end{taskHeader}
\begin{taskSteps}{23.}{\appTaskName{make_soup}}{Restaurant}
\taskRow{1}{Pick up the \texttt{\{broth\}} from the long dining table.}{\includegraphics[height=\taskImageHeight,width=\linewidth,keepaspectratio]{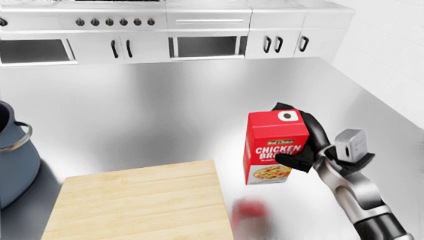}}
\taskRow{2}{Pour from the \texttt{\{broth\}} into the cooking pot.}{\includegraphics[height=\taskImageHeight,width=\linewidth,keepaspectratio]{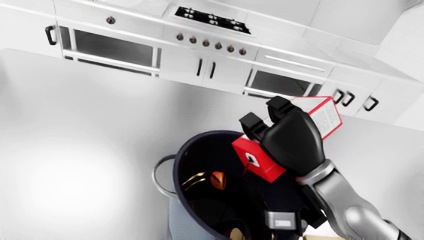}}
\taskRow{3}{Pick up the cooking pot from the long dining table.}{\includegraphics[height=\taskImageHeight,width=\linewidth,keepaspectratio]{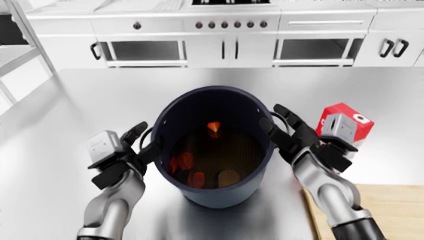}}
\taskRow{4}{Put the cooking pot on the stove.}{\includegraphics[height=\taskImageHeight,width=\linewidth,keepaspectratio]{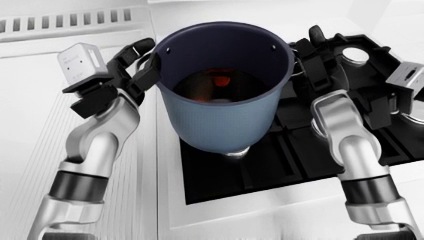}}
\taskRow{5}{Turn on the stove.}{\includegraphics[height=\taskImageHeight,width=\linewidth,keepaspectratio]{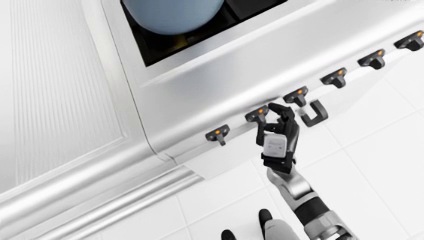}}
\taskRow{6}{Cook the \texttt{\{pieces\}} in the cooking pot.}{\includegraphics[height=\taskImageHeight,width=\linewidth,keepaspectratio]{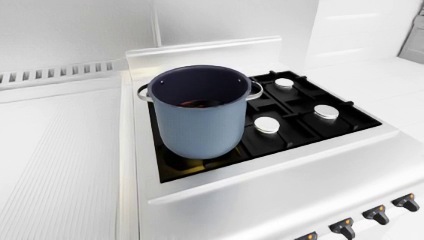}}
\end{taskSteps}
\taskGap
\begin{taskHeader}
\hypertarget{item-24}{}\taskStart{24.}{\appTaskName{pour_wine_into_glass}}{Restaurant}
\taskInstruction{Take the bottle of red wine from the wine rack shelf, put the \texttt{\{glass\}} on the bar counter, pour wine into the \texttt{\{glass\}}, and put the bottle on the bar counter.}
\taskNames{\texttt{\{glass\}}}{red wine glass, champagne flute, wine goblet, martini glass, stemmed glass}
\taskDetails{7}{39.4}{\ding{51} & \ding{55} & \ding{51} & \ding{51} & \ding{51} & \ding{55}}{\ding{51} & \ding{55} & \ding{51} & \ding{51} & \ding{51} & \ding{51}}
\end{taskHeader}
\begin{taskSteps}{24.}{\appTaskName{pour_wine_into_glass}}{Restaurant}
\taskRow{1}{Move to the bottle of red wine.}{\includegraphics[height=\taskImageHeight,width=\linewidth,keepaspectratio]{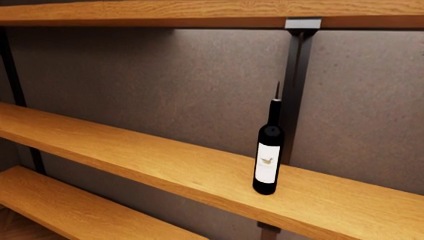}}
\taskRow{2}{Pick up the bottle of red wine from the wine rack shelf.}{\includegraphics[height=\taskImageHeight,width=\linewidth,keepaspectratio]{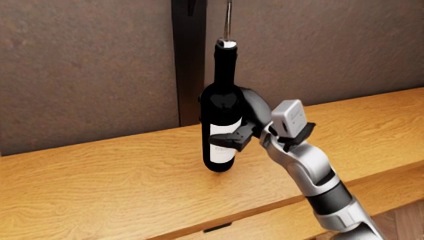}}
\taskRow{3}{Move to the \texttt{\{glass\}}.}{\includegraphics[height=\taskImageHeight,width=\linewidth,keepaspectratio]{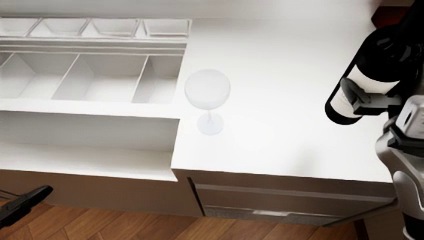}}
\taskRow{4}{Pick up the \texttt{\{glass\}} from the bar ice bin unit.}{\includegraphics[height=\taskImageHeight,width=\linewidth,keepaspectratio]{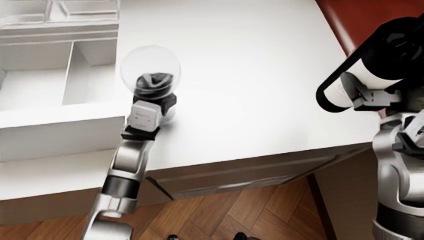}}
\taskRow{5}{Put the \texttt{\{glass\}} on the bar counter.}{\includegraphics[height=\taskImageHeight,width=\linewidth,keepaspectratio]{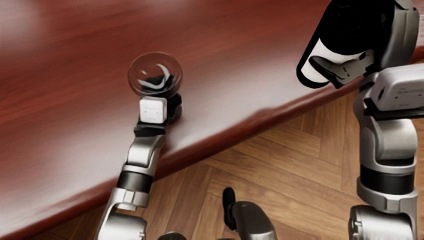}}
\taskRow{6}{Pour the wine into the \texttt{\{glass\}}.}{\includegraphics[height=\taskImageHeight,width=\linewidth,keepaspectratio]{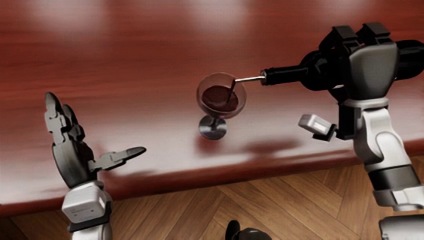}}
\taskRow{7}{Put the bottle of red wine on the bar counter.}{\includegraphics[height=\taskImageHeight,width=\linewidth,keepaspectratio]{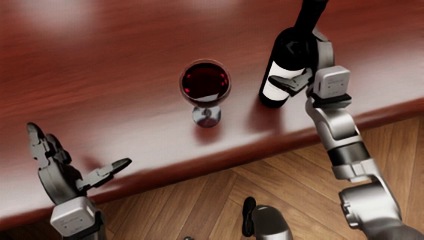}}
\end{taskSteps}
\taskGap
\begin{taskHeader}
\hypertarget{item-25}{}\taskStart{25.}{\appTaskName{scoop_ice_into_shaker}}{Restaurant}
\taskInstruction{Pick up the ice scoop, scoop up some ice cubes, and put the ice cubes into the cocktail shaker.}
\taskDetails{3}{35.2}{\ding{55} & \ding{55} & \ding{51} & \ding{51} & \ding{51} & \ding{55}}{\ding{55} & \ding{55} & \ding{51} & \ding{51} & \ding{51} & \ding{51}}
\end{taskHeader}
\begin{taskSteps}{25.}{\appTaskName{scoop_ice_into_shaker}}{Restaurant}
\taskRow{1}{Pick up the ice scoop.}{\includegraphics[height=\taskImageHeight,width=\linewidth,keepaspectratio]{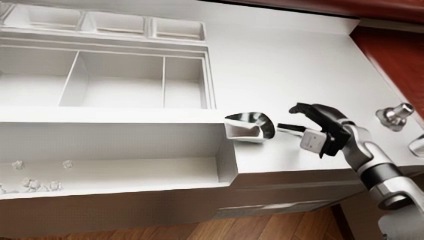}}
\taskRow{2}{Scoop ice cubes with the ice scoop.}{\includegraphics[height=\taskImageHeight,width=\linewidth,keepaspectratio]{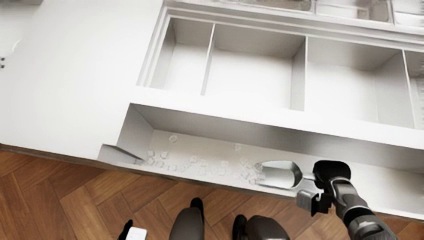}}
\taskRow{3}{Put the ice cubes into the cocktail shaker.}{\includegraphics[height=\taskImageHeight,width=\linewidth,keepaspectratio]{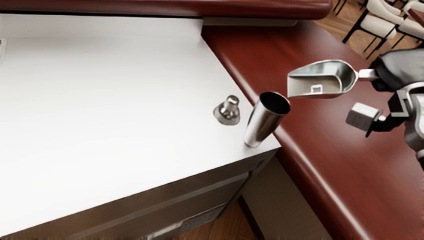}}
\end{taskSteps}
\taskGap
\begin{taskHeader}
\hypertarget{item-26}{}\taskStart{26.}{\appTaskName{serve_dish}}{Restaurant}
\taskInstruction{Move the serving tray from the service trolley to the dining table next to the trolley, keeping the dish on the plate and the plate on the tray.}
\taskDetails{2}{28.4}{\ding{51} & \ding{55} & \ding{51} & \ding{51} & \ding{51} & \ding{55}}{\ding{51} & \ding{55} & \ding{51} & \ding{51} & \ding{51} & \ding{51}}
\end{taskHeader}
\begin{taskSteps}{26.}{\appTaskName{serve_dish}}{Restaurant}
\taskRow{1}{Pick up the serving tray from the service trolley.}{\includegraphics[height=\taskImageHeight,width=\linewidth,keepaspectratio]{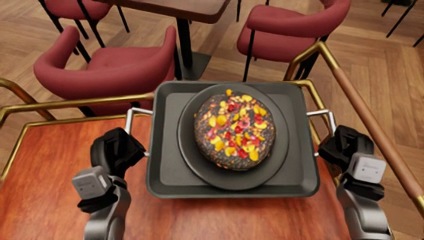}}
\taskRow{2}{Keep the dish on the plate and the plate on the tray. Put the serving tray on the dining table next to the service trolley.}{\includegraphics[height=\taskImageHeight,width=\linewidth,keepaspectratio]{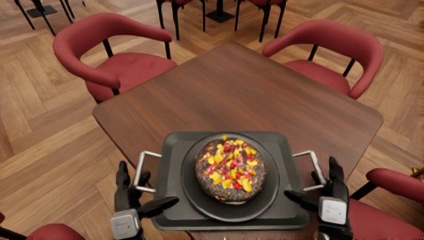}}
\end{taskSteps}
\taskGap
\begin{taskHeader}
\hypertarget{item-27}{}\taskStart{27.}{\appTaskName{shake_cocktail}}{Restaurant}
\taskInstruction{Pour the \texttt{\{liquor\#1\}} and the \texttt{\{liquor\#2\}} into the cocktail shaker, put on the lid, shake, remove the lid, pour the cocktail into the \texttt{\{glass\}}, and put the shaker on the bar counter.}
\taskNames{\texttt{\{liquor\#k\}}}{bottle of vodka, bottle of gin, bottle of bourbon, bottle of rum}
\taskNames{\texttt{\{glass\}}}{beer mug, highball glass, pint glass, glass tumbler, water glass, rocks glass, red wine glass, champagne flute, wine goblet, martini glass, stemmed glass}
\taskDetails{11}{87.9}{\ding{51} & \ding{55} & \ding{51} & \ding{51} & \ding{51} & \ding{55}}{\ding{51} & \ding{55} & \ding{51} & \ding{51} & \ding{51} & \ding{51}}
\end{taskHeader}
\begin{taskSteps}{27.}{\appTaskName{shake_cocktail}}{Restaurant}
\taskRow{1}{Pick up the \texttt{\{liquor\#1\}} from the bar counter.}{\includegraphics[height=\taskImageHeight,width=\linewidth,keepaspectratio]{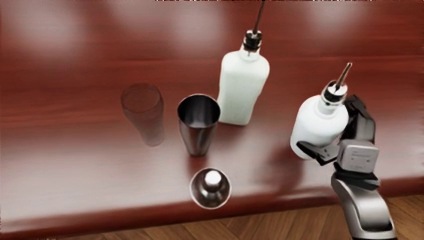}}
\taskRow{2}{Pour the \texttt{\{liquor\#1\}} into the cocktail shaker.}{\includegraphics[height=\taskImageHeight,width=\linewidth,keepaspectratio]{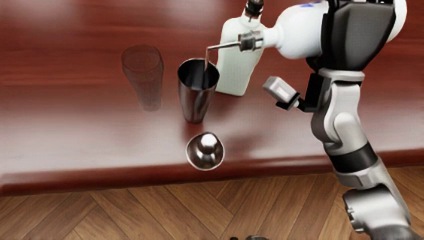}}
\taskRow{3}{Pick up the \texttt{\{liquor\#2\}} from the bar counter.}{\includegraphics[height=\taskImageHeight,width=\linewidth,keepaspectratio]{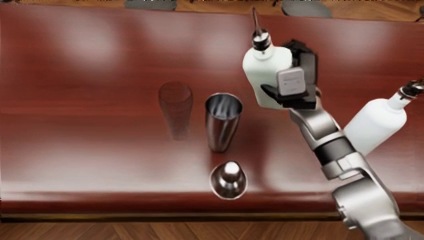}}
\taskRow{4}{Pour the \texttt{\{liquor\#2\}} into the cocktail shaker.}{\includegraphics[height=\taskImageHeight,width=\linewidth,keepaspectratio]{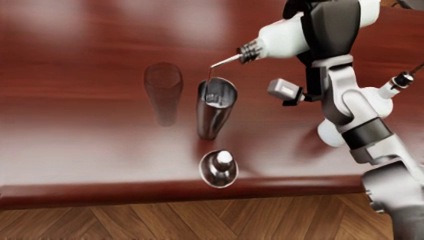}}
\taskRow{5}{Pick up the cocktail shaker from the bar counter.}{\includegraphics[height=\taskImageHeight,width=\linewidth,keepaspectratio]{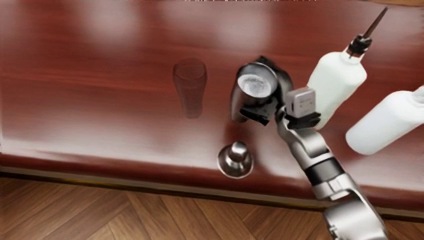}}
\taskRow{6}{Pick up the cocktail shaker lid from the bar counter.}{\includegraphics[height=\taskImageHeight,width=\linewidth,keepaspectratio]{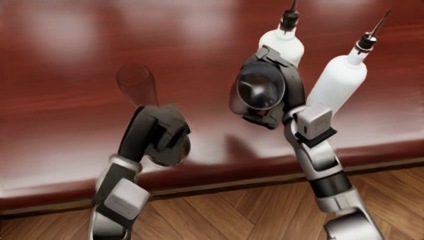}}
\taskRow{7}{Put the cocktail shaker lid on the cocktail shaker.}{\includegraphics[height=\taskImageHeight,width=\linewidth,keepaspectratio]{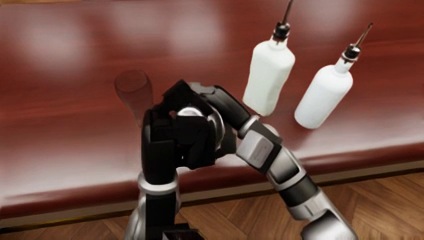}}
\taskRow{8}{Shake the cocktail shaker.}{\includegraphics[height=\taskImageHeight,width=\linewidth,keepaspectratio]{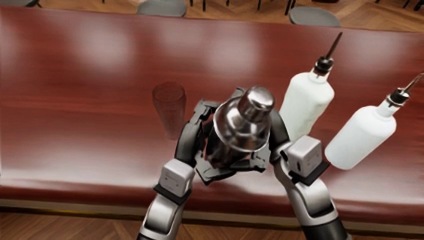}}
\taskRow{9}{Take the cocktail shaker lid off.}{\includegraphics[height=\taskImageHeight,width=\linewidth,keepaspectratio]{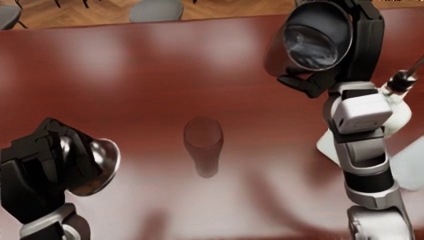}}
\taskRow{10}{Pour the cocktail into the \texttt{\{glass\}}.}{\includegraphics[height=\taskImageHeight,width=\linewidth,keepaspectratio]{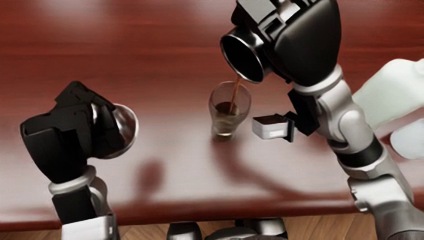}}
\taskRow{11}{Put the cocktail shaker on the bar counter.}{\includegraphics[height=\taskImageHeight,width=\linewidth,keepaspectratio]{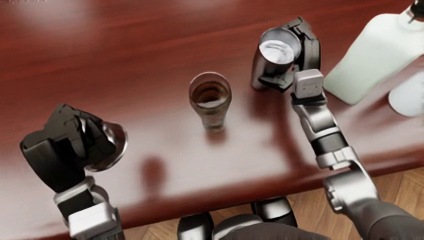}}
\end{taskSteps}
\taskGap
\begin{taskHeader}
\hypertarget{item-28}{}\taskStart{28.}{\appTaskName{tap_beer}}{Restaurant}
\taskInstruction{Pick up the \texttt{\{glass\}} from the bar counter, fill the \texttt{\{glass\}} with beer from the tap, and put the \texttt{\{glass\}} back on the bar counter.}
\taskNames{\texttt{\{glass\}}}{beer mug, highball glass, pint glass, glass tumbler, water glass, rocks glass}
\taskDetails{4}{32.5}{\ding{51} & \ding{55} & \ding{51} & \ding{51} & \ding{51} & \ding{55}}{\ding{51} & \ding{55} & \ding{51} & \ding{51} & \ding{51} & \ding{51}}
\end{taskHeader}
\begin{taskSteps}{28.}{\appTaskName{tap_beer}}{Restaurant}
\taskRow{1}{Pick up the \texttt{\{glass\}} from the bar counter.}{\includegraphics[height=\taskImageHeight,width=\linewidth,keepaspectratio]{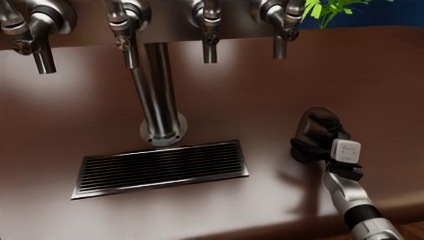}}
\taskRow{2}{Open the beer tap.}{\includegraphics[height=\taskImageHeight,width=\linewidth,keepaspectratio]{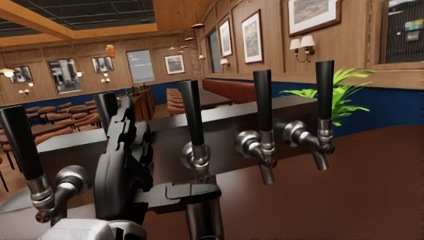}}
\taskRow{3}{Fill the \texttt{\{glass\}} with beer.}{\includegraphics[height=\taskImageHeight,width=\linewidth,keepaspectratio]{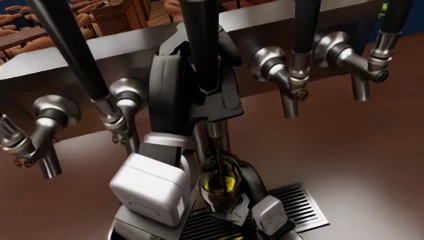}}
\taskRow{4}{Put the \texttt{\{glass\}} on the bar counter.}{\includegraphics[height=\taskImageHeight,width=\linewidth,keepaspectratio]{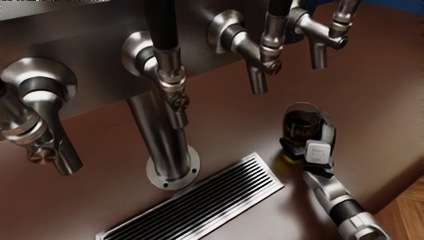}}
\end{taskSteps}
\taskGap
\begin{taskHeader}
\hypertarget{item-29}{}\taskStart{29.}{\appTaskName{wash_plate}}{Restaurant}
\taskInstruction{Pick up the towel from the kitchen sink and wipe the plate in the kitchen sink until the plate is clean.}
\taskDetails{2}{25.9}{\ding{51} & \ding{55} & \ding{51} & \ding{51} & \ding{51} & \ding{55}}{\ding{51} & \ding{55} & \ding{51} & \ding{51} & \ding{51} & \ding{51}}
\end{taskHeader}
\begin{taskSteps}{29.}{\appTaskName{wash_plate}}{Restaurant}
\taskRow{1}{Pick up the towel from the kitchen sink.}{\includegraphics[height=\taskImageHeight,width=\linewidth,keepaspectratio]{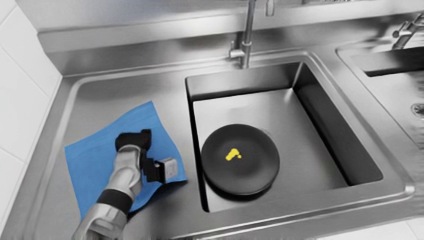}}
\taskRow{2}{Wipe the plate clean.}{\includegraphics[height=\taskImageHeight,width=\linewidth,keepaspectratio]{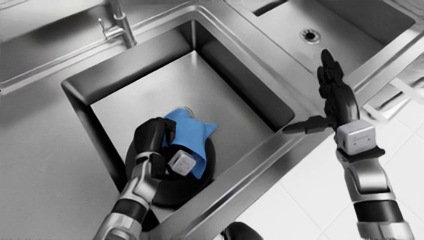}}
\end{taskSteps}
\taskGap
\begin{taskHeader}
\hypertarget{item-30}{}\taskStart{30.}{\appTaskName{wipe_table}}{Restaurant}
\taskInstruction{Pick up the towel from the dining table and wipe the table clean.}
\taskDetails{2}{10.6}{\ding{55} & \ding{55} & \ding{51} & \ding{51} & \ding{51} & \ding{55}}{\ding{55} & \ding{55} & \ding{51} & \ding{51} & \ding{51} & \ding{51}}
\end{taskHeader}
\begin{taskSteps}{30.}{\appTaskName{wipe_table}}{Restaurant}
\taskRow{1}{Pick up the towel from the dining table.}{\includegraphics[height=\taskImageHeight,width=\linewidth,keepaspectratio]{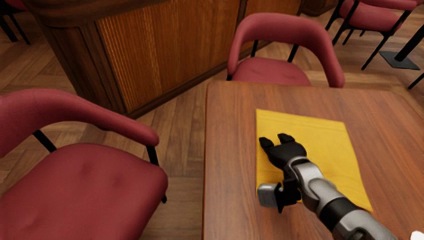}}
\taskRow{2}{Wipe the dining table clean.}{\includegraphics[height=\taskImageHeight,width=\linewidth,keepaspectratio]{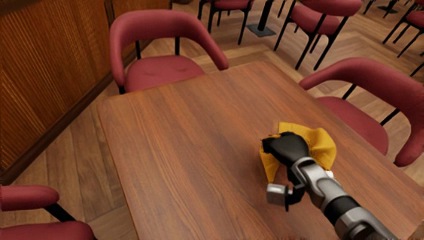}}
\end{taskSteps}
\taskGap
\begin{taskHeader}
\hypertarget{item-31}{}\taskStart{31.}{\appTaskName{clean_up_cheese_before_robot_vacuum}}{House}
\taskInstruction{Turn on the vacuum cleaner and vacuum up the slice of cheese on the floor before the robot vacuum reaches the slice of cheese.}
\taskDetails{2}{39.6}{\ding{55} & \ding{55} & \ding{51} & \ding{51} & \ding{51} & \ding{55}}{\ding{55} & \ding{55} & \ding{51} & \ding{51} & \ding{51} & \ding{51}}
\end{taskHeader}
\begin{taskSteps}{31.}{\appTaskName{clean_up_cheese_before_robot_vacuum}}{House}
\taskRow{1}{Turn on the vacuum cleaner.}{\includegraphics[height=\taskImageHeight,width=\linewidth,keepaspectratio]{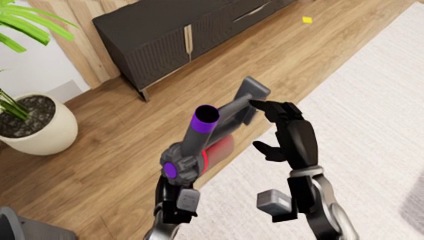}}
\taskRow{2}{Vacuum up the slice of cheese before the robot vacuum does.}{\includegraphics[height=\taskImageHeight,width=\linewidth,keepaspectratio]{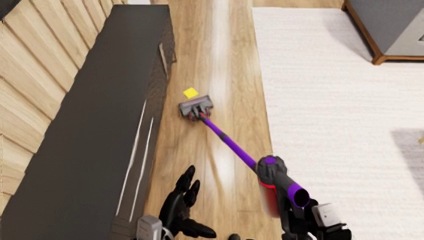}}
\end{taskSteps}
\taskGap
\begin{taskHeader}
\hypertarget{item-32}{}\taskStart{32.}{\appTaskName{clean_up_dog_poop}}{House}
\taskInstruction{Pick up the dog poop with the poop picker, drop the dog poop into the trash can, and close the trash can.}
\taskDetails{5}{77.3}{\ding{55} & \ding{55} & \ding{51} & \ding{51} & \ding{51} & \ding{55}}{\ding{55} & \ding{55} & \ding{51} & \ding{51} & \ding{51} & \ding{51}}
\end{taskHeader}
\begin{taskSteps}{32.}{\appTaskName{clean_up_dog_poop}}{House}
\taskRow{1}{Pick up the poop picker from the trash can.}{\includegraphics[height=\taskImageHeight,width=\linewidth,keepaspectratio]{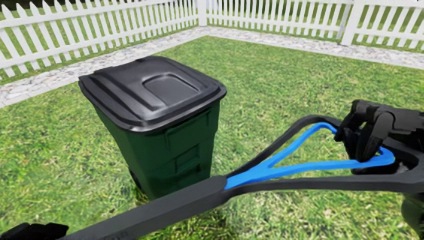}}
\taskRow{2}{Pick up the dog poop from the ground with the poop picker.}{\includegraphics[height=\taskImageHeight,width=\linewidth,keepaspectratio]{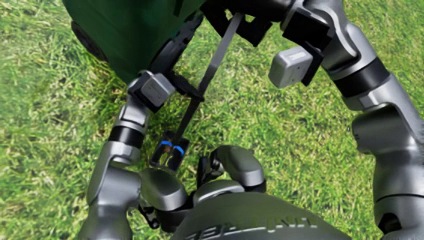}}
\taskRow{3}{Open the trash can.}{\includegraphics[height=\taskImageHeight,width=\linewidth,keepaspectratio]{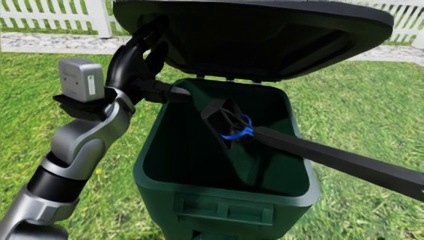}}
\taskRow{4}{Put the dog poop in the trash can and leave the picker outside the can.}{\includegraphics[height=\taskImageHeight,width=\linewidth,keepaspectratio]{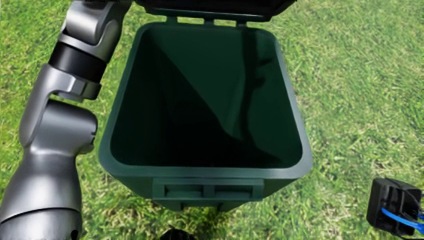}}
\taskRow{5}{Close the trash can.}{\includegraphics[height=\taskImageHeight,width=\linewidth,keepaspectratio]{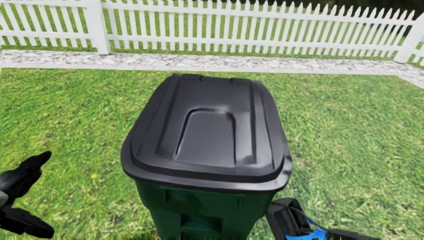}}
\end{taskSteps}
\taskGap
\begin{taskHeader}
\hypertarget{item-33}{}\taskStart{33.}{\appTaskName{collect_toys_from_ground_to_box}}{House}
\taskInstruction{Put \texttt{\{toy\#*\}} from the floor into the toy box one at a time.}
\taskNames{\texttt{\{toy\#k\}}}{yellow toy car, pink toy car, green toy car, blue toy car, teddy bear, letter block, toy airplane, toy rocket, toy lion, toy giraffe, toy train}
\taskDetails{12}{99.2}{\ding{51} & \ding{55} & \ding{51} & \ding{51} & \ding{51} & \ding{55}}{\ding{51} & \ding{55} & \ding{51} & \ding{51} & \ding{51} & \ding{51}}
\end{taskHeader}
\begin{taskSteps}{33.}{\appTaskName{collect_toys_from_ground_to_box}}{House}
\taskRow{1}{Move to the \texttt{\{toy\#1\}} on the floor.}{\includegraphics[height=\taskImageHeight,width=\linewidth,keepaspectratio]{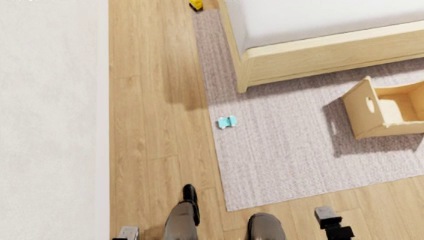}}
\taskRow{2}{Pick up the \texttt{\{toy\#1\}} from the floor.}{\includegraphics[height=\taskImageHeight,width=\linewidth,keepaspectratio]{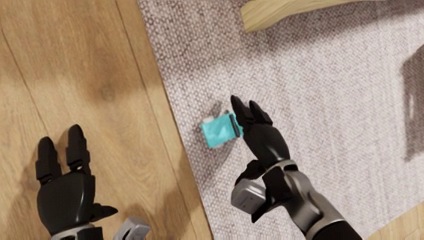}}
\taskRow{3}{Carry the \texttt{\{toy\#1\}} to the toy box.}{\includegraphics[height=\taskImageHeight,width=\linewidth,keepaspectratio]{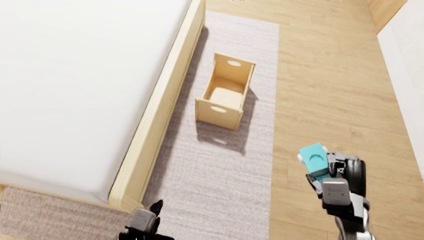}}
\taskRow{4}{Put the \texttt{\{toy\#1\}} in the toy box.}{\includegraphics[height=\taskImageHeight,width=\linewidth,keepaspectratio]{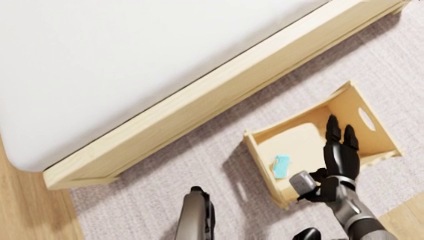}}
\taskRow{5}{Move to the \texttt{\{toy\#2\}} on the floor.}{\includegraphics[height=\taskImageHeight,width=\linewidth,keepaspectratio]{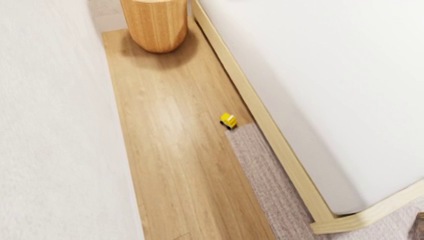}}
\taskRow{6}{Pick up the \texttt{\{toy\#2\}} from the floor.}{\includegraphics[height=\taskImageHeight,width=\linewidth,keepaspectratio]{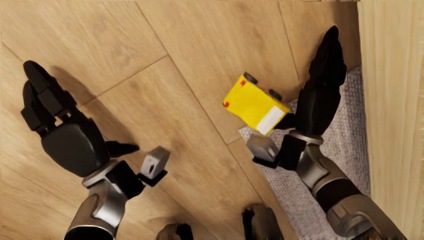}}
\taskRow{7}{Carry the \texttt{\{toy\#2\}} to the toy box.}{\includegraphics[height=\taskImageHeight,width=\linewidth,keepaspectratio]{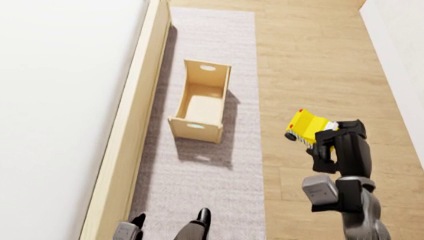}}
\taskRow{8}{Put the \texttt{\{toy\#2\}} in the toy box.}{\includegraphics[height=\taskImageHeight,width=\linewidth,keepaspectratio]{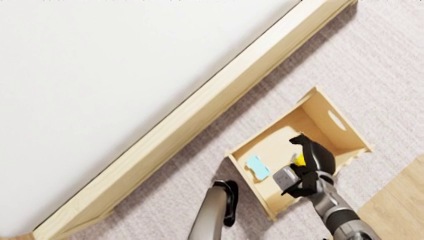}}
\taskRow{9}{Move to the \texttt{\{toy\#3\}} on the floor.}{\includegraphics[height=\taskImageHeight,width=\linewidth,keepaspectratio]{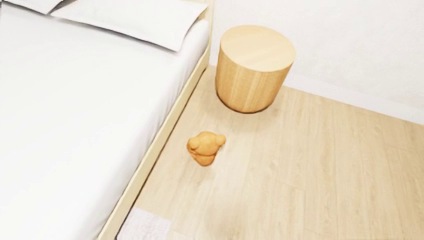}}
\taskRow{10}{Pick up the \texttt{\{toy\#3\}} from the floor.}{\includegraphics[height=\taskImageHeight,width=\linewidth,keepaspectratio]{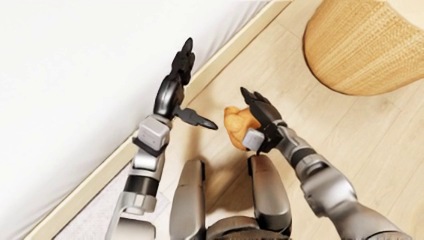}}
\taskRow{11}{Carry the \texttt{\{toy\#3\}} to the toy box.}{\includegraphics[height=\taskImageHeight,width=\linewidth,keepaspectratio]{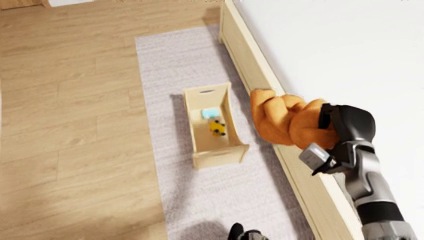}}
\taskRow{12}{Put the \texttt{\{toy\#3\}} in the toy box.}{\includegraphics[height=\taskImageHeight,width=\linewidth,keepaspectratio]{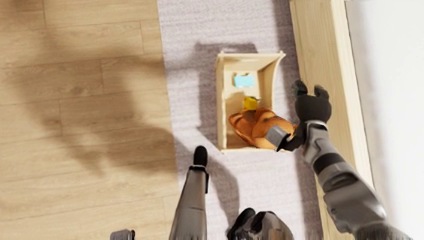}}
\end{taskSteps}
\taskGap
\begin{taskHeader}
\hypertarget{item-34}{}\taskStart{34.}{\appTaskName{insert_flower_into_vase}}{House}
\taskInstruction{Pick up the \texttt{\{flower\}} from the table and put the \texttt{\{flower\}} in the \texttt{\{vase\}} without knocking the \texttt{\{vase\}} over.}
\taskNames{\texttt{\{flower\}}}{red gerbera, yellow gerbera, pink lily, yellow daisy}
\taskNames{\texttt{\{vase\}}}{glass vase, blue and white ceramic vase, brown vase}
\taskDetails{2}{38.7}{\ding{51} & \ding{55} & \ding{51} & \ding{51} & \ding{51} & \ding{55}}{\ding{51} & \ding{55} & \ding{51} & \ding{51} & \ding{51} & \ding{51}}
\end{taskHeader}
\begin{taskSteps}{34.}{\appTaskName{insert_flower_into_vase}}{House}
\taskRow{1}{Pick up the \texttt{\{flower\}} from the table.}{\includegraphics[height=\taskImageHeight,width=\linewidth,keepaspectratio]{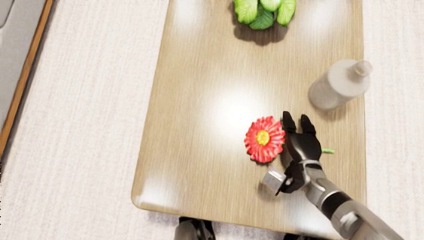}}
\taskRow{2}{Put the \texttt{\{flower\}} in the \texttt{\{vase\}} and keep the vase upright.}{\includegraphics[height=\taskImageHeight,width=\linewidth,keepaspectratio]{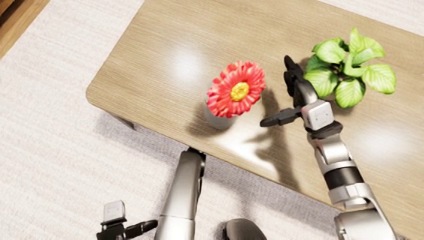}}
\end{taskSteps}
\taskGap
\begin{taskHeader}
\hypertarget{item-35}{}\taskStart{35.}{\appTaskName{make_chocolate_toast}}{House}
\taskInstruction{Toast both slices of bread in the toaster, put both slices on the large black plate, squeeze chocolate syrup onto each slice, and put the bottle back upright on the kitchen counter.}
\taskDetails{14}{114.2}{\ding{55} & \ding{55} & \ding{51} & \ding{51} & \ding{51} & \ding{55}}{\ding{55} & \ding{55} & \ding{51} & \ding{51} & \ding{51} & \ding{51}}
\end{taskHeader}
\begin{taskSteps}{35.}{\appTaskName{make_chocolate_toast}}{House}
\taskRow{1}{Pick up a slice of bread from the large black plate.}{\includegraphics[height=\taskImageHeight,width=\linewidth,keepaspectratio]{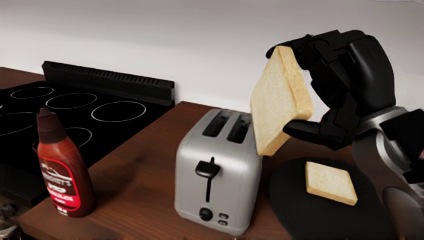}}
\taskRow{2}{Put the slice of bread into the toaster.}{\includegraphics[height=\taskImageHeight,width=\linewidth,keepaspectratio]{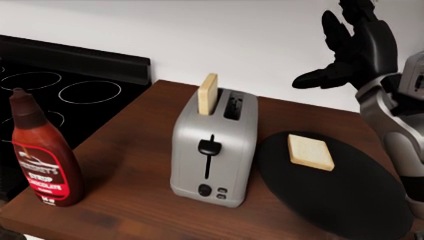}}
\taskRow{3}{Pick up the other slice of bread from the large black plate.}{\includegraphics[height=\taskImageHeight,width=\linewidth,keepaspectratio]{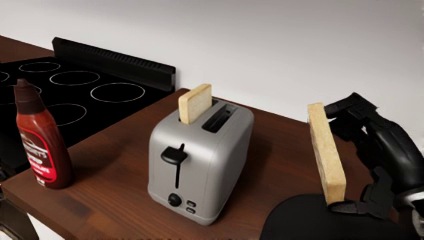}}
\taskRow{4}{Put the other slice of bread into the toaster.}{\includegraphics[height=\taskImageHeight,width=\linewidth,keepaspectratio]{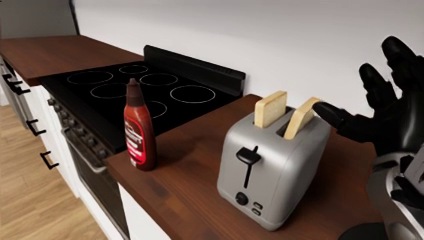}}
\taskRow{5}{Push down the toaster lever.}{\includegraphics[height=\taskImageHeight,width=\linewidth,keepaspectratio]{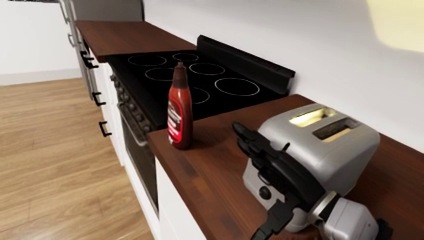}}
\taskRow{6}{Wait until both slices of bread are toasted.}{\includegraphics[height=\taskImageHeight,width=\linewidth,keepaspectratio]{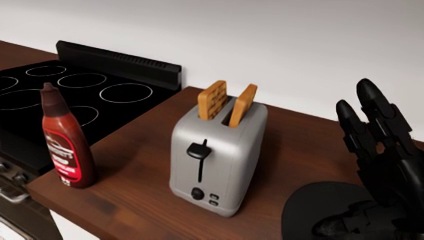}}
\taskRow{7}{Pick up a slice of toast from the toaster.}{\includegraphics[height=\taskImageHeight,width=\linewidth,keepaspectratio]{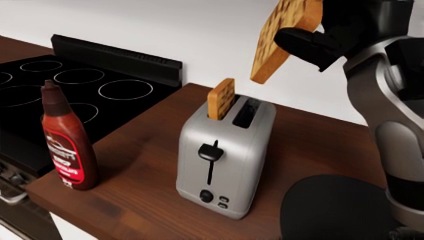}}
\taskRow{8}{Put the slice of toast on the large black plate.}{\includegraphics[height=\taskImageHeight,width=\linewidth,keepaspectratio]{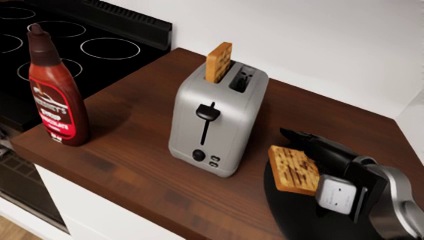}}
\taskRow{9}{Pick up the other slice of toast from the toaster.}{\includegraphics[height=\taskImageHeight,width=\linewidth,keepaspectratio]{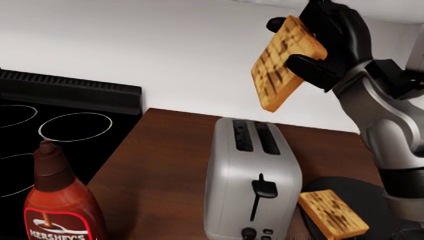}}
\taskRow{10}{Put the other slice of toast on the large black plate.}{\includegraphics[height=\taskImageHeight,width=\linewidth,keepaspectratio]{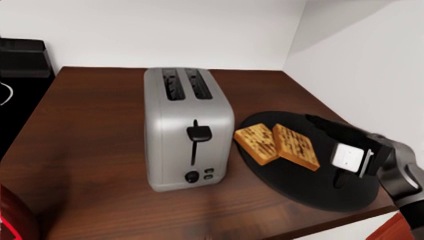}}
\taskRow{11}{Pick up the chocolate syrup bottle from the kitchen counter.}{\includegraphics[height=\taskImageHeight,width=\linewidth,keepaspectratio]{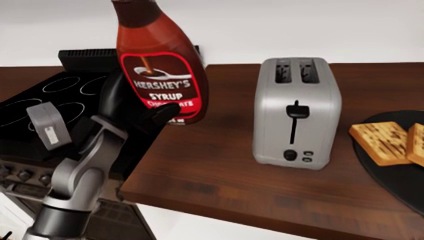}}
\taskRow{12}{Squeeze chocolate syrup onto a slice of toast.}{\includegraphics[height=\taskImageHeight,width=\linewidth,keepaspectratio]{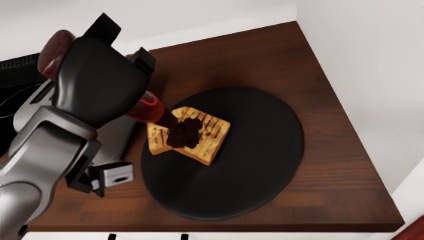}}
\taskRow{13}{Squeeze chocolate syrup onto the other slice of toast.}{\includegraphics[height=\taskImageHeight,width=\linewidth,keepaspectratio]{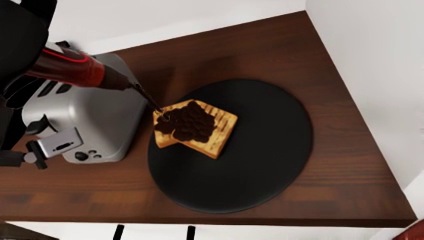}}
\taskRow{14}{Put the chocolate syrup bottle back upright on the kitchen counter.}{\includegraphics[height=\taskImageHeight,width=\linewidth,keepaspectratio]{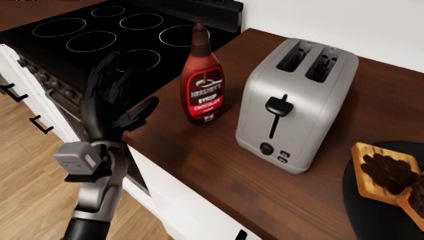}}
\end{taskSteps}
\taskGap
\begin{taskHeader}
\hypertarget{item-36}{}\taskStart{36.}{\appTaskName{open_car_trunk_and_unload_bags}}{House}
\taskInstruction{Open the trunk of the car, take both bags out of the trunk and put the bags on the floor, and close the trunk.}
\taskDetails{4}{45.2}{\ding{55} & \ding{55} & \ding{51} & \ding{51} & \ding{51} & \ding{55}}{\ding{55} & \ding{55} & \ding{51} & \ding{51} & \ding{51} & \ding{51}}
\end{taskHeader}
\begin{taskSteps}{36.}{\appTaskName{open_car_trunk_and_unload_bags}}{House}
\taskRow{1}{Open the trunk of the car.}{\includegraphics[height=\taskImageHeight,width=\linewidth,keepaspectratio]{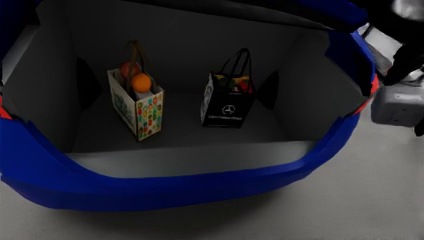}}
\taskRow{2}{Take a bag out of the trunk and put the bag on the floor.}{\includegraphics[height=\taskImageHeight,width=\linewidth,keepaspectratio]{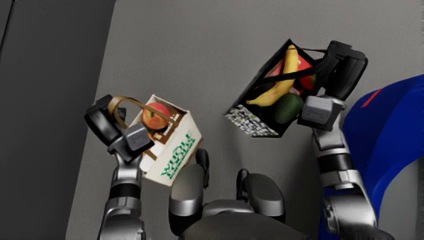}}
\taskRow{3}{Take the other bag out of the trunk and put the bag on the floor.}{\includegraphics[height=\taskImageHeight,width=\linewidth,keepaspectratio]{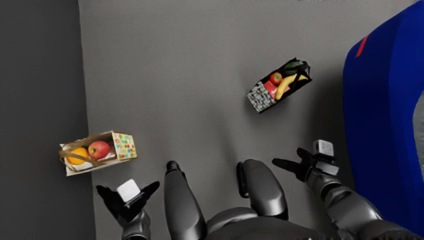}}
\taskRow{4}{Close the trunk of the car.}{\includegraphics[height=\taskImageHeight,width=\linewidth,keepaspectratio]{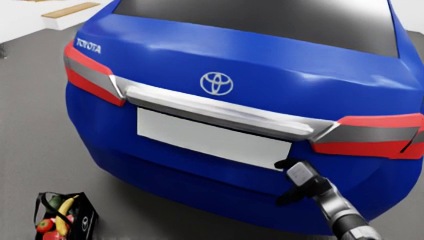}}
\end{taskSteps}
\taskGap
\begin{taskHeader}
\hypertarget{item-37}{}\taskStart{37.}{\appTaskName{put_dirty_plates_into_dishwasher}}{House}
\taskInstruction{Open the dishwasher, put both plates from the kitchen island into the dishwasher, and close the dishwasher.}
\taskNames{Problem 0\enspace \texttt{\{plate\#k\}}}{deep dinner plate, large black plate, black dinner plate, white dinner plate}
\taskNames{Problem 1\enspace \texttt{\{plate\#k\}}}{patterned dinner plate, patterned plate, plain white plate, rimmed plate, deep grey plate}
\taskDetails{6}{124.7}{\ding{51} & \ding{55} & \ding{51} & \ding{51} & \ding{51} & \ding{55}}{\ding{51} & \ding{55} & \ding{51} & \ding{51} & \ding{51} & \ding{51}}
\end{taskHeader}
\begin{taskSteps}{37.}{\appTaskName{put_dirty_plates_into_dishwasher}}{House}
\taskRow{1}{Open the dishwasher.}{\includegraphics[height=\taskImageHeight,width=\linewidth,keepaspectratio]{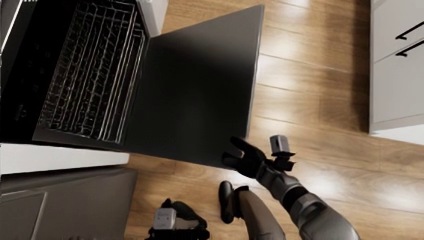}}
\taskRow{2}{Pick up the \texttt{\{plate\#1\}} from the kitchen island.}{\includegraphics[height=\taskImageHeight,width=\linewidth,keepaspectratio]{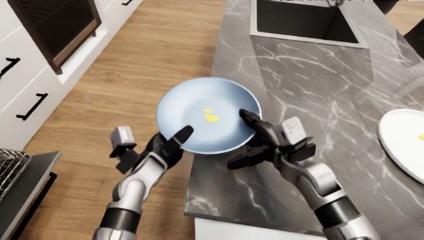}}
\taskRow{3}{Put the \texttt{\{plate\#1\}} in the dishwasher.}{\includegraphics[height=\taskImageHeight,width=\linewidth,keepaspectratio]{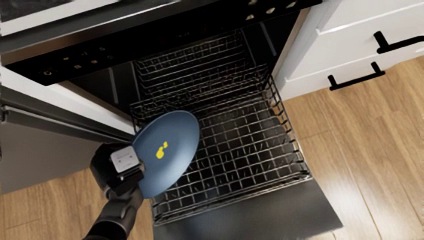}}
\taskRow{4}{Pick up the \texttt{\{plate\#2\}} from the kitchen island.}{\includegraphics[height=\taskImageHeight,width=\linewidth,keepaspectratio]{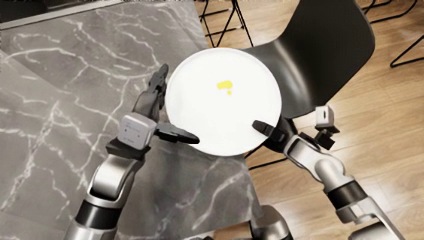}}
\taskRow{5}{Put the \texttt{\{plate\#2\}} in the dishwasher.}{\includegraphics[height=\taskImageHeight,width=\linewidth,keepaspectratio]{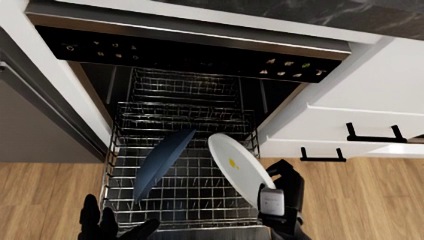}}
\taskRow{6}{Close the dishwasher.}{\includegraphics[height=\taskImageHeight,width=\linewidth,keepaspectratio]{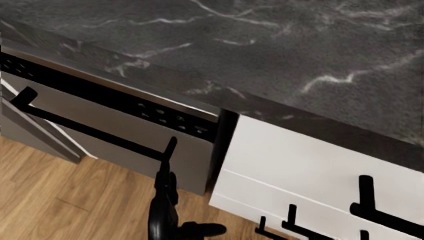}}
\end{taskSteps}
\taskGap
\begin{taskHeader}
\hypertarget{item-38}{}\taskStart{38.}{\appTaskName{put_pizza_from_refrigerator_to_oven}}{House}
\taskInstruction{Take the serving tray with the pizza out of the refrigerator, close the refrigerator, put the serving tray inside the oven, and close the oven.}
\taskDetails{7}{125.6}{\ding{55} & \ding{55} & \ding{51} & \ding{51} & \ding{51} & \ding{55}}{\ding{55} & \ding{55} & \ding{51} & \ding{51} & \ding{51} & \ding{51}}
\end{taskHeader}
\begin{taskSteps}{38.}{\appTaskName{put_pizza_from_refrigerator_to_oven}}{House}
\taskRow{1}{Open the refrigerator.}{\includegraphics[height=\taskImageHeight,width=\linewidth,keepaspectratio]{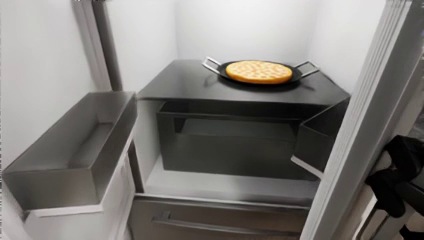}}
\taskRow{2}{Pick up the serving tray with the pizza from the refrigerator.}{\includegraphics[height=\taskImageHeight,width=\linewidth,keepaspectratio]{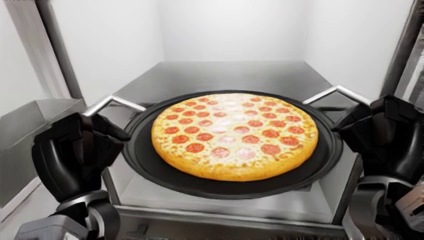}}
\taskRow{3}{Close the refrigerator.}{\includegraphics[height=\taskImageHeight,width=\linewidth,keepaspectratio]{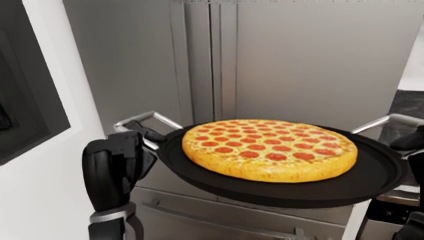}}
\taskRow{4}{Carry the serving tray to the oven.}{\includegraphics[height=\taskImageHeight,width=\linewidth,keepaspectratio]{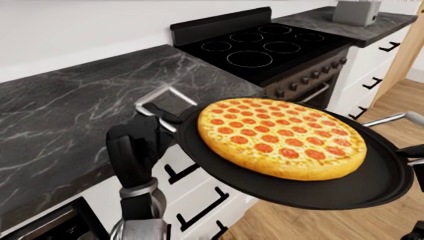}}
\taskRow{5}{Open the oven.}{\includegraphics[height=\taskImageHeight,width=\linewidth,keepaspectratio]{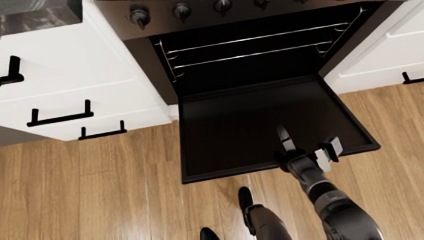}}
\taskRow{6}{Put the serving tray with the pizza inside the oven.}{\includegraphics[height=\taskImageHeight,width=\linewidth,keepaspectratio]{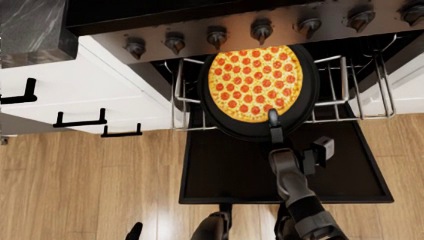}}
\taskRow{7}{Close the oven.}{\includegraphics[height=\taskImageHeight,width=\linewidth,keepaspectratio]{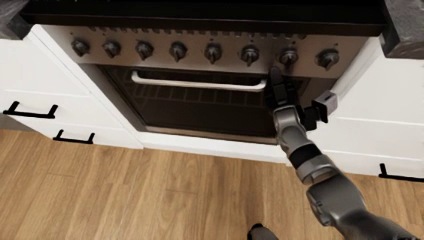}}
\end{taskSteps}
\taskGap
\begin{taskHeader}
\hypertarget{item-39}{}\taskStart{39.}{\appTaskName{put_shoes_onto_shelf}}{House}
\taskInstruction{Pick up each \texttt{\{shoe\}} from the floor by the door and put the \texttt{\{shoe\}} on the shoe rack.}
\taskNames{\texttt{\{shoe\}}}{blue sneaker, beige sneaker, high heel, basketball shoe, soccer cleat}
\taskDetails{4}{56.9}{\ding{51} & \ding{55} & \ding{51} & \ding{51} & \ding{51} & \ding{55}}{\ding{51} & \ding{55} & \ding{51} & \ding{51} & \ding{51} & \ding{51}}
\end{taskHeader}
\begin{taskSteps}{39.}{\appTaskName{put_shoes_onto_shelf}}{House}
\taskRow{1}{Pick up one \texttt{\{shoe\}} from the floor.}{\includegraphics[height=\taskImageHeight,width=\linewidth,keepaspectratio]{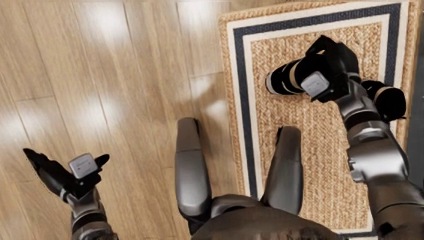}}
\taskRow{2}{Put the \texttt{\{shoe\}} on the shoe rack.}{\includegraphics[height=\taskImageHeight,width=\linewidth,keepaspectratio]{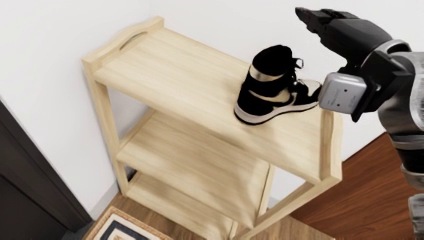}}
\taskRow{3}{Pick up the other \texttt{\{shoe\}} from the floor.}{\includegraphics[height=\taskImageHeight,width=\linewidth,keepaspectratio]{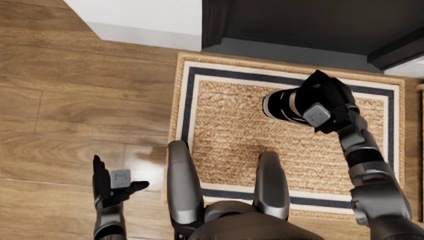}}
\taskRow{4}{Put the other \texttt{\{shoe\}} on the shoe rack.}{\includegraphics[height=\taskImageHeight,width=\linewidth,keepaspectratio]{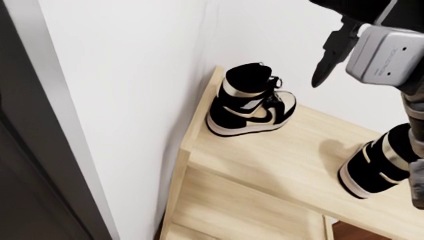}}
\end{taskSteps}
\taskGap
\begin{taskHeader}
\hypertarget{item-40}{}\taskStart{40.}{\appTaskName{wash_toilet}}{House}
\taskInstruction{Pick up the toilet brush from the bathroom sink, walk to the toilet, and scrub the toilet clean with the toilet brush.}
\taskDetails{3}{18.5}{\ding{55} & \ding{55} & \ding{51} & \ding{51} & \ding{51} & \ding{55}}{\ding{55} & \ding{55} & \ding{51} & \ding{51} & \ding{51} & \ding{51}}
\end{taskHeader}
\begin{taskSteps}{40.}{\appTaskName{wash_toilet}}{House}
\taskRow{1}{Pick up the toilet brush from the bathroom sink.}{\includegraphics[height=\taskImageHeight,width=\linewidth,keepaspectratio]{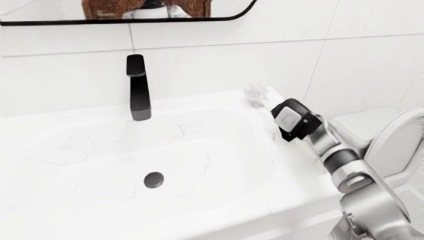}}
\taskRow{2}{Carry the toilet brush to the dirty toilet.}{\includegraphics[height=\taskImageHeight,width=\linewidth,keepaspectratio]{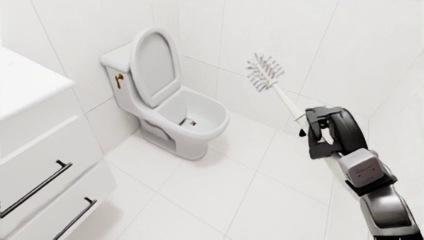}}
\taskRow{3}{Scrub the toilet clean with the toilet brush.}{\includegraphics[height=\taskImageHeight,width=\linewidth,keepaspectratio]{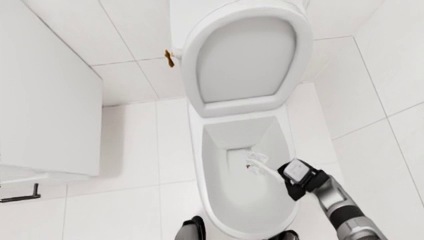}}
\end{taskSteps}
\taskGap
\begin{taskHeader}
\hypertarget{item-41}{}\taskStart{41.}{\appTaskName{catch_falling_box_from_shelf}}{Warehouse}
\taskInstruction{Catch the cardboard box falling off the pallet rack and put the box on the workbench.}
\taskDetails{2}{15.7}{\ding{55} & \ding{55} & \ding{51} & \ding{51} & \ding{51} & \ding{55}}{\ding{55} & \ding{55} & \ding{51} & \ding{51} & \ding{51} & \ding{51}}
\end{taskHeader}
\begin{taskSteps}{41.}{\appTaskName{catch_falling_box_from_shelf}}{Warehouse}
\taskRow{1}{Catch the cardboard box falling off the pallet rack.}{\includegraphics[height=\taskImageHeight,width=\linewidth,keepaspectratio]{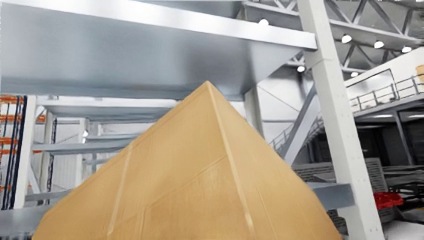}}
\taskRow{2}{Put the cardboard box on the workbench next to the rack it fell from.}{\includegraphics[height=\taskImageHeight,width=\linewidth,keepaspectratio]{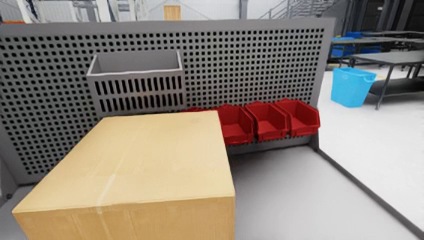}}
\end{taskSteps}
\taskGap
\begin{taskHeader}
\hypertarget{item-42}{}\taskStart{42.}{\appTaskName{flatten_carton_into_bin}}{Warehouse}
\taskInstruction{Pick up and flatten the cardboard box from the steel work table, then carry the box to the blue trash bin and put the box inside.}
\taskDetails{3}{135.3}{\ding{55} & \ding{55} & \ding{51} & \ding{51} & \ding{51} & \ding{55}}{\ding{55} & \ding{55} & \ding{51} & \ding{51} & \ding{51} & \ding{51}}
\end{taskHeader}
\begin{taskSteps}{42.}{\appTaskName{flatten_carton_into_bin}}{Warehouse}
\taskRow{1}{Pick up the cardboard box from the steel work table.}{\includegraphics[height=\taskImageHeight,width=\linewidth,keepaspectratio]{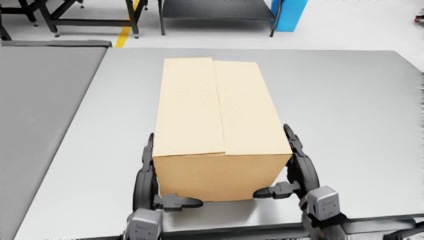}}
\taskRow{2}{Flatten the cardboard box and carry the box to the blue bin beside the steel work table.}{\includegraphics[height=\taskImageHeight,width=\linewidth,keepaspectratio]{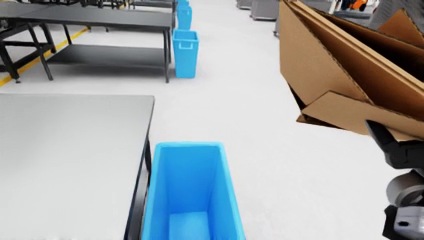}}
\taskRow{3}{Put the flattened cardboard box in the blue bin.}{\includegraphics[height=\taskImageHeight,width=\linewidth,keepaspectratio]{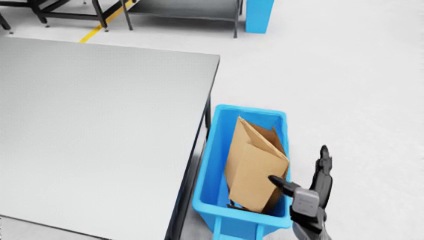}}
\end{taskSteps}
\taskGap
\begin{taskHeader}
\hypertarget{item-43}{}\taskStart{43.}{\appTaskName{kick_box_into_zone}}{Warehouse}
\taskInstruction{Kick the \texttt{\{box\}} into the marked area on the floor.}
\taskNames{\texttt{\{box\}}}{cube cardboard box, small cardboard box, large cardboard box}
\taskDetails{1}{9.1}{\ding{51} & \ding{55} & \ding{51} & \ding{51} & \ding{51} & \ding{55}}{\ding{51} & \ding{55} & \ding{51} & \ding{51} & \ding{51} & \ding{51}}
\end{taskHeader}
\begin{taskSteps}{43.}{\appTaskName{kick_box_into_zone}}{Warehouse}
\taskRow{1}{Kick the \texttt{\{box\}} into the marked area on the floor.}{\includegraphics[height=\taskImageHeight,width=\linewidth,keepaspectratio]{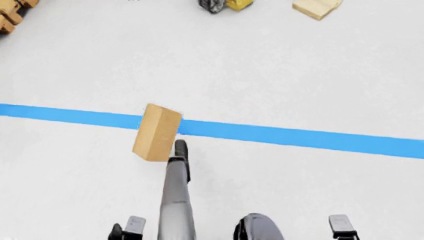}}
\end{taskSteps}
\taskGap
\begin{taskHeader}
\hypertarget{item-44}{}\taskStart{44.}{\appTaskName{pick_parcel_from_conveyor}}{Warehouse}
\taskInstruction{Transfer the \texttt{\{parcel\}} from the main conveyor belt to a side conveyor belt.}
\taskNames{\texttt{\{parcel\}}}{courier bag, small cardboard box, small cube cardboard box}
\taskDetails{2}{23.2}{\ding{51} & \ding{55} & \ding{51} & \ding{51} & \ding{51} & \ding{55}}{\ding{51} & \ding{55} & \ding{51} & \ding{51} & \ding{51} & \ding{51}}
\end{taskHeader}
\begin{taskSteps}{44.}{\appTaskName{pick_parcel_from_conveyor}}{Warehouse}
\taskRow{1}{Pick up the \texttt{\{parcel\}} from the main conveyor belt.}{\includegraphics[height=\taskImageHeight,width=\linewidth,keepaspectratio]{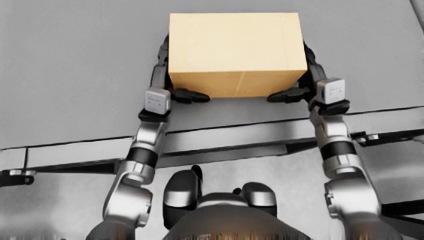}}
\taskRow{2}{Place the \texttt{\{parcel\}} on a side conveyor belt.}{\includegraphics[height=\taskImageHeight,width=\linewidth,keepaspectratio]{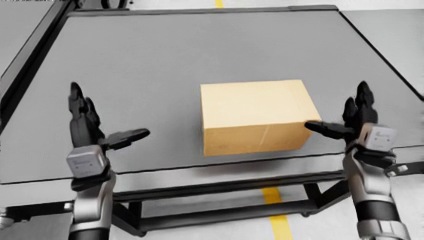}}
\end{taskSteps}
\taskGap
\begin{taskHeader}
\hypertarget{item-45}{}\taskStart{45.}{\appTaskName{pick_up_box_from_workstation_to_shelf}}{Warehouse}
\taskInstruction{Pick up the \texttt{\{box\}} from the workbench and place the \texttt{\{box\}} on the second shelf of the pallet rack.}
\taskNames{\texttt{\{box\}}}{cube cardboard box, small cardboard box, small cube cardboard box, large cardboard box}
\taskDetails{3}{18.9}{\ding{51} & \ding{55} & \ding{51} & \ding{51} & \ding{51} & \ding{55}}{\ding{51} & \ding{55} & \ding{51} & \ding{51} & \ding{51} & \ding{51}}
\end{taskHeader}
\begin{taskSteps}{45.}{\appTaskName{pick_up_box_from_workstation_to_shelf}}{Warehouse}
\taskRow{1}{Pick up the \texttt{\{box\}} from the workbench.}{\includegraphics[height=\taskImageHeight,width=\linewidth,keepaspectratio]{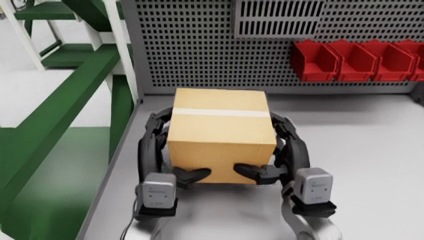}}
\taskRow{2}{Carry the \texttt{\{box\}} to the pallet rack beside the workbench.}{\includegraphics[height=\taskImageHeight,width=\linewidth,keepaspectratio]{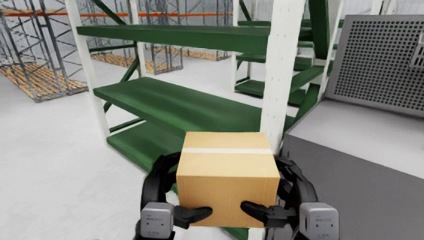}}
\taskRow{3}{Put the \texttt{\{box\}} on the second shelf from the bottom of the pallet rack.}{\includegraphics[height=\taskImageHeight,width=\linewidth,keepaspectratio]{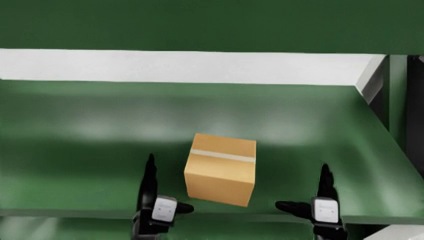}}
\end{taskSteps}
\taskGap
\begin{taskHeader}
\hypertarget{item-46}{}\taskStart{46.}{\appTaskName{pick_up_tool_from_table_to_box}}{Warehouse\quad\hyperref[lst:pick_up_tool_from_table_to_box]{Listing~\ref*{lst:pick_up_tool_from_table_to_box}}}
\taskInstruction{Pick up the \texttt{\{tool\}} from the steel work table and put the \texttt{\{tool\}} in the toolbox on the workbench.}
\taskNames{Problem 0\enspace \texttt{\{tool\}}}{angle grinder, green drill, yellow drill, flashlight, hammer, pipe wrench, oil can, tape gun}
\taskNames{Problem 1\enspace \texttt{\{tool\}}}{axe, pliers, tape measure, saw, shovel}
\taskDetails{4}{27.4}{\ding{51} & \ding{55} & \ding{51} & \ding{51} & \ding{51} & \ding{55}}{\ding{51} & \ding{55} & \ding{51} & \ding{51} & \ding{51} & \ding{51}}
\end{taskHeader}
\begin{taskSteps}{46.}{\appTaskName{pick_up_tool_from_table_to_box}}{Warehouse}
\taskRow{1}{Approach the \texttt{\{tool\}} on the steel work table.}{\includegraphics[height=\taskImageHeight,width=\linewidth,keepaspectratio]{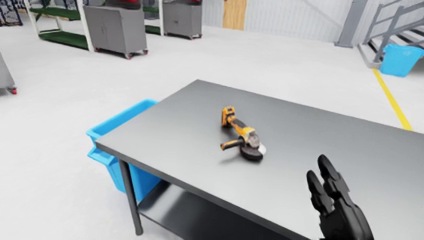}}
\taskRow{2}{Pick up the \texttt{\{tool\}} from the steel work table.}{\includegraphics[height=\taskImageHeight,width=\linewidth,keepaspectratio]{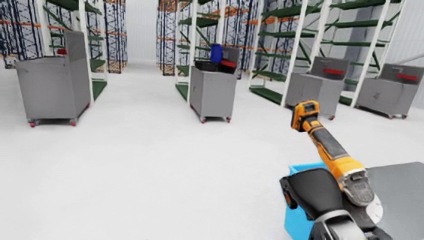}}
\taskRow{3}{Carry the \texttt{\{tool\}} to the toolbox on the workbench.}{\includegraphics[height=\taskImageHeight,width=\linewidth,keepaspectratio]{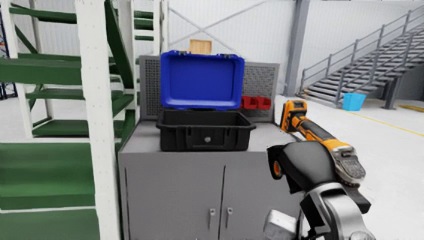}}
\taskRow{4}{Put the \texttt{\{tool\}} in the toolbox.}{\includegraphics[height=\taskImageHeight,width=\linewidth,keepaspectratio]{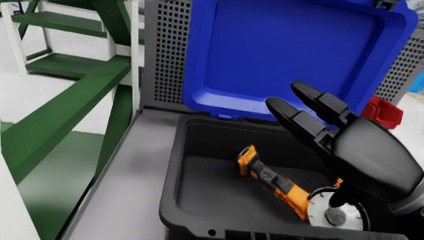}}
\end{taskSteps}
\taskGap
\begin{taskHeader}
\hypertarget{item-47}{}\taskStart{47.}{\appTaskName{put_box_to_lower_level}}{Warehouse}
\taskInstruction{Move the \texttt{\{box\}} from the second shelf of the pallet rack to the bottom shelf.}
\taskNames{\texttt{\{box\}}}{cube cardboard box, small cardboard box, small cube cardboard box}
\taskDetails{2}{19.9}{\ding{51} & \ding{55} & \ding{51} & \ding{51} & \ding{51} & \ding{55}}{\ding{51} & \ding{55} & \ding{51} & \ding{51} & \ding{51} & \ding{51}}
\end{taskHeader}
\begin{taskSteps}{47.}{\appTaskName{put_box_to_lower_level}}{Warehouse}
\taskRow{1}{Pick up the \texttt{\{box\}} from the second shelf of the pallet rack.}{\includegraphics[height=\taskImageHeight,width=\linewidth,keepaspectratio]{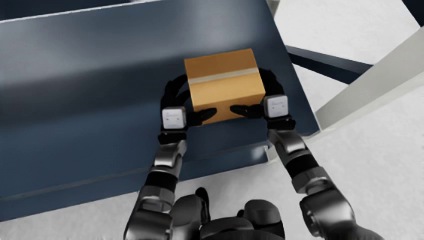}}
\taskRow{2}{Place the \texttt{\{box\}} on the bottom shelf of the pallet rack.}{\includegraphics[height=\taskImageHeight,width=\linewidth,keepaspectratio]{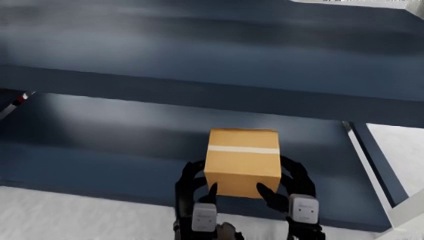}}
\end{taskSteps}
\taskGap
\begin{taskHeader}
\hypertarget{item-48}{}\taskStart{48.}{\appTaskName{tape_up_box}}{Warehouse}
\taskInstruction{Close the \texttt{\{box\}} on the steel work table and seal the box with the tape gun.}
\taskNames{\texttt{\{box\}}}{cube cardboard box, small cardboard box, large cardboard box}
\taskDetails{3}{89.8}{\ding{51} & \ding{55} & \ding{51} & \ding{51} & \ding{51} & \ding{55}}{\ding{51} & \ding{55} & \ding{51} & \ding{51} & \ding{51} & \ding{51}}
\end{taskHeader}
\begin{taskSteps}{48.}{\appTaskName{tape_up_box}}{Warehouse}
\taskRow{1}{Close the \texttt{\{box\}}.}{\includegraphics[height=\taskImageHeight,width=\linewidth,keepaspectratio]{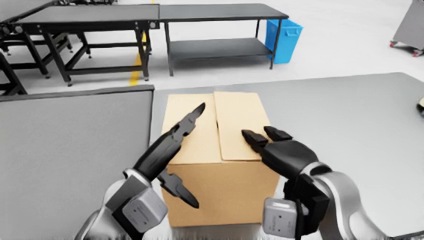}}
\taskRow{2}{Pick up the tape gun.}{\includegraphics[height=\taskImageHeight,width=\linewidth,keepaspectratio]{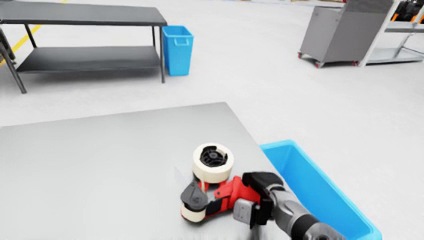}}
\taskRow{3}{Seal the \texttt{\{box\}} with the tape gun.}{\includegraphics[height=\taskImageHeight,width=\linewidth,keepaspectratio]{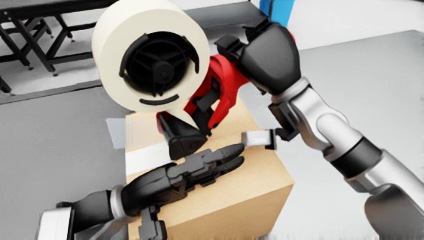}}
\end{taskSteps}
\taskGap
\begin{taskHeader}
\hypertarget{item-49}{}\taskStart{49.}{\appTaskName{unload_cargo_from_truck}}{Warehouse}
\taskInstruction{Use the hand truck to move the stack of three cardboard boxes from the truck to the conveyor belt, then unload the boxes one at a time.}
\taskDetails{10}{106.9}{\ding{55} & \ding{55} & \ding{51} & \ding{51} & \ding{51} & \ding{55}}{\ding{55} & \ding{55} & \ding{51} & \ding{51} & \ding{51} & \ding{51}}
\end{taskHeader}
\begin{taskSteps}{49.}{\appTaskName{unload_cargo_from_truck}}{Warehouse}
\taskRow{1}{Grab the hand truck.}{\includegraphics[height=\taskImageHeight,width=\linewidth,keepaspectratio]{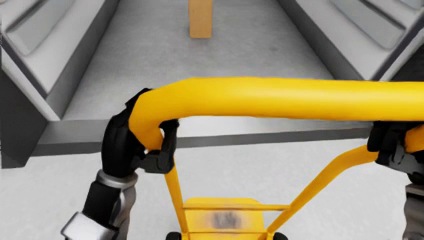}}
\taskRow{2}{Push the hand truck toward the stack of boxes in the truck.}{\includegraphics[height=\taskImageHeight,width=\linewidth,keepaspectratio]{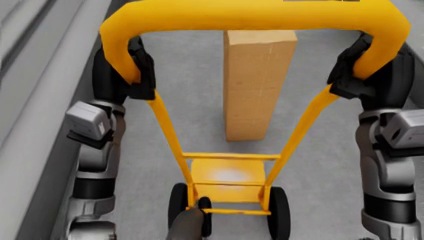}}
\taskRow{3}{Load the stack of three boxes onto the hand truck.}{\includegraphics[height=\taskImageHeight,width=\linewidth,keepaspectratio]{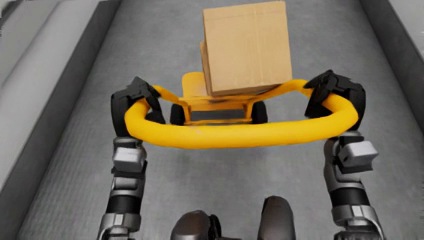}}
\taskRow{4}{Move the loaded hand truck to the conveyor belt.}{\includegraphics[height=\taskImageHeight,width=\linewidth,keepaspectratio]{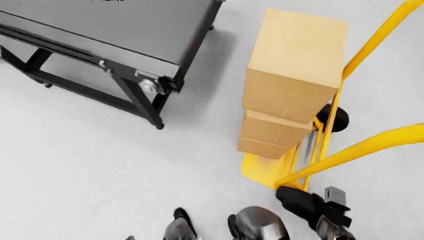}}
\taskRow{5}{Pick up the top box from the stack.}{\includegraphics[height=\taskImageHeight,width=\linewidth,keepaspectratio]{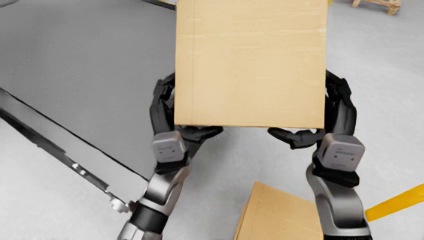}}
\taskRow{6}{Place the first box on the conveyor belt.}{\includegraphics[height=\taskImageHeight,width=\linewidth,keepaspectratio]{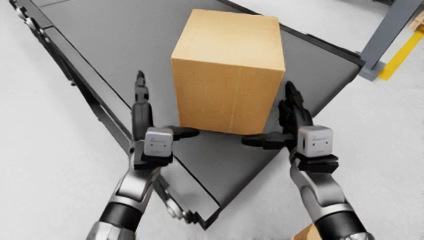}}
\taskRow{7}{Pick up the next box from the stack.}{\includegraphics[height=\taskImageHeight,width=\linewidth,keepaspectratio]{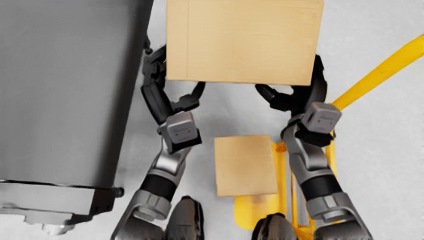}}
\taskRow{8}{Place the second box on the conveyor belt.}{\includegraphics[height=\taskImageHeight,width=\linewidth,keepaspectratio]{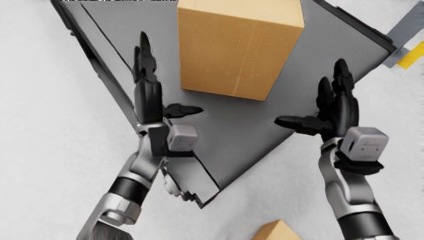}}
\taskRow{9}{Pick up the last box from the hand truck.}{\includegraphics[height=\taskImageHeight,width=\linewidth,keepaspectratio]{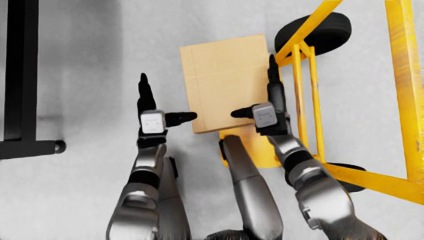}}
\taskRow{10}{Place the last box on the conveyor belt.}{\includegraphics[height=\taskImageHeight,width=\linewidth,keepaspectratio]{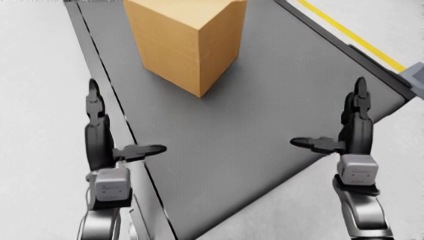}}
\end{taskSteps}
\taskGap
\begin{taskHeader}
\hypertarget{item-50}{}\taskStart{50.}{\appTaskName{weigh_parcel_and_put_onto_cart}}{Warehouse}
\taskInstruction{Weigh \texttt{\{parcel\#*\}} on the platform scale before loading the handcart.}
\taskNames{\texttt{\{parcel\#k\}}}{courier bag, small cardboard box, cube cardboard box}
\taskNote{Repeat steps 1--4 for each additional parcel, using \texttt{\{parcel\#2\}} for the second and \texttt{\{parcel\#3\}} for the third.}
\taskDetails{4}{50.2}{\ding{51} & \ding{51} & \ding{51} & \ding{51} & \ding{51} & \ding{55}}{\ding{51} & \ding{51} & \ding{51} & \ding{51} & \ding{51} & \ding{51}}
\end{taskHeader}
\begin{taskSteps}{50.}{\appTaskName{weigh_parcel_and_put_onto_cart}}{Warehouse}
\taskRow{1}{Pick up the \texttt{\{parcel\#1\}} from the steel work table.}{\includegraphics[height=\taskImageHeight,width=\linewidth,keepaspectratio]{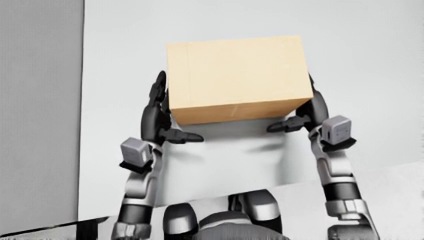}}
\taskRow{2}{Place the \texttt{\{parcel\#1\}} on the platform scale.}{\includegraphics[height=\taskImageHeight,width=\linewidth,keepaspectratio]{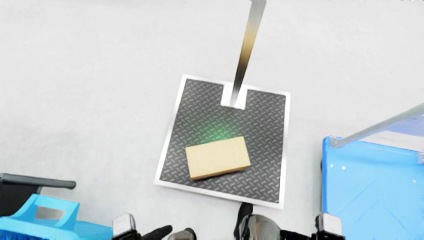}}
\taskRow{3}{Pick up the \texttt{\{parcel\#1\}} from the platform scale.}{\includegraphics[height=\taskImageHeight,width=\linewidth,keepaspectratio]{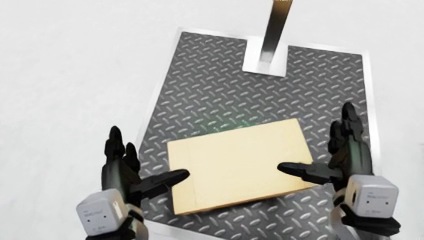}}
\taskRow{4}{Place the \texttt{\{parcel\#1\}} on the handcart.}{\includegraphics[height=\taskImageHeight,width=\linewidth,keepaspectratio]{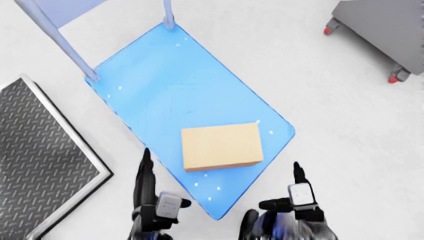}}
\end{taskSteps}

\clearpage
\endgroup

\appSubsection{BHDDL vocabulary}\label{app:bhddl_vocabulary}
\begingroup
\rmfamily\fontsize{9}{10}\selectfont
\renewcommand{\arraystretch}{.98}
\newcommand{\predRow}[4]{#1 & #2 & #3 & #4\\}
\let\subPredRow\predRow
\newcolumntype{U}[1]{>{\fontsize{8}{9}\selectfont\raggedright\arraybackslash}p{#1\linewidth}}
\newcolumntype{D}[1]{>{\raggedright\arraybackslash}p{#1\linewidth}}
\newenvironment{predTable}{\captionof{table}{BHDDL predicates and their argument counts. Object names are abbreviated.}\label{tab:bhddl_predicates}
\smallskip
\begin{tabular}{@{}p{.115\linewidth}>{\centering\arraybackslash}p{.075\linewidth}U{.265}D{.545}@{}}
\toprule
\textbf{Predicate} & \textbf{Args.} & \appLabel{Usage} & \textbf{Description}\\
\midrule}
{\bottomrule\end{tabular}\par}
\newenvironment{subPredTable}{\smallskip
\captionof{table}{Sub-predicates precede both arguments. Directions are relative to the second object.}\label{tab:bhddl_subpredicates}
\smallskip
\begin{tabular}{@{}p{.155\linewidth}U{.215}U{.356}D{.274}@{}}
\toprule
\textbf{Sub-predicate} & \appLabel{Used with} & \appLabel{Usage} & \textbf{Description}\\
\midrule}
{\bottomrule\end{tabular}\par}
\newcommand{\logicRow}[3]{#1 & #2 & #3\\}
\newenvironment{logicTable}{\par\smallskip
\begin{minipage}{\linewidth}
\captionof{table}{Logical and temporal operators in BHDDL goals.}\label{tab:bhddl_operators}
\smallskip
\begin{tabular}{@{}p{.13\linewidth}U{.39}D{.48}@{}}
\toprule
\textbf{Operator} & \appLabel{Usage} & \textbf{Description}\\
\midrule}
{\bottomrule\end{tabular}\end{minipage}\par}
\begin{predTable}
\predRow{\texttt{ontop}}{2}{\texttt{(ontop plate tray)}}{One object rests on top of another.}
\predRow{\texttt{inside}}{2}{\texttt{(inside paper printer)}}{The object is inside the specified container.}
\predRow{\texttt{onfloor}}{2}{\texttt{(onfloor mop floor)}}{The object or robot is on the specified floor.}
\predRow{\texttt{under}}{2}{\texttt{(under cup portafilter)}}{The first object is beneath the second.}
\predRow{\texttt{nextto}}{2}{\texttt{(nextto agent paper)}}{The object or robot is next to the reference object.}
\predRow{\texttt{infront}}{2}{\texttt{(infront item cart)}}{The first object is in front of the second.}
\predRow{\texttt{behind}}{2}{\texttt{(behind glass lid)}}{The first object is behind the second.}
\predRow{\texttt{onleft}}{2}{\texttt{(onleft plate toaster)}}{The first object is on the second object's left.}
\predRow{\texttt{onright}}{2}{\texttt{(onright syrup toaster)}}{The first object is on the second object's right.}
\predRow{\texttt{toward}}{2}{\texttt{(toward agent east)}}{The object or robot faces a target object, a cardinal direction (\texttt{east}, \texttt{west}, \texttt{north}, or \texttt{south}), or \texttt{random}, which accepts any heading.}
\predRow{\texttt{upright}}{1}{\texttt{(upright vase)}}{The object stands upright.}
\predRow{\texttt{attached}}{2}{\texttt{(attached jug dispenser)}}{The part is secured to its mount.}
\addlinespace[3pt]
\predRow{\texttt{grasped}}{1}{\texttt{(grasped mop)}}{The robot's hand reaches a grasp point on the object.}
\predRow{\texttt{pickupfrom}}{2}{\texttt{(pickupfrom stapler floor)}}{The robot picks up the object from its support.}
\predRow{\texttt{release}}{2}{\texttt{(release agent plate)}}{The robot has let go of the object.}
\addlinespace[3pt]
\predRow{\texttt{open}}{1}{\texttt{(open dishwasher)}}{A door, lid, or other movable part of the object is open.}
\predRow{\texttt{closed}}{1}{\texttt{(closed dishwasher)}}{The object's doors, lids, or other movable parts are closed.}
\predRow{\texttt{toggled\_on}}{1}{\texttt{(toggled\_on vacuum)}}{The appliance is switched on.}
\predRow{\texttt{dusty}}{1}{\texttt{(dusty dust)}}{Dust remains on the surface being cleaned.}
\predRow{\texttt{vacuumed}}{2}{\texttt{(vacuumed cheese vacuum)}}{The specified vacuum has picked up the object.}
\predRow{\texttt{cooked}}{1}{\texttt{(cooked meal\_box)}}{The food has been cooked.}
\predRow{\texttt{sliced}}{1}{\texttt{(sliced onion)}}{The food has been cut into pieces.}
\predRow{\texttt{squeezed}}{1}{\texttt{(squeezed toast)}}{Syrup has been squeezed onto the food.}
\predRow{\texttt{shaken}}{1}{\texttt{(shaken shaker)}}{The container has been shaken to mix its contents.}
\predRow{\texttt{flipped}}{1}{\texttt{(flipped patty)}}{The object has been turned over.}
\predRow{\texttt{filled}}{2}{\texttt{(filled pot broth)}}{The container has been filled from the specified source.}
\predRow{\texttt{taped}}{1}{\texttt{(taped carton)}}{Tape seals the seam of the carton.}
\predRow{\texttt{scanned}}{2}{\texttt{(scanned grocery counter)}}{The checkout counter has scanned the item's barcode.}
\addlinespace[3pt]
\predRow{\texttt{absent}}{1}{\texttt{(absent trash)}}{The object is absent from the scene for this episode.}
\predRow{\texttt{sampled}}{1}{\texttt{(sampled table\_3)}}{The selected initial conditions name this instance. The goal can use it to determine the required destination.}
\predRow{\texttt{alike}}{2}{\texttt{(alike toy\_1 toy\_2)}}{The two objects are instances of the same model.}
\predRow{\texttt{lighting}}{1}{\texttt{(lighting fix)}}{Declared once in \texttt{:init}. \texttt{fix} keeps the authored lighting and \texttt{random} redraws it at every reset. Problem 0 files use \texttt{fix} and Problem 1 files use \texttt{random}.}
\predRow{\texttt{textures}}{1}{\texttt{(textures holdout)}}{Declared once in \texttt{:init} by Problem 1 files. \texttt{holdout} draws held-out textures for the object classes that have them. The default \texttt{original} uses the vendor textures.}
\end{predTable}
\begin{subPredTable}
\subPredRow{\texttt{level}}{\texttt{ontop}, \texttt{inside}, \texttt{onfloor}}{\texttt{(ontop (level\_2) tray cart)}}{Selects a shelf or floor by counting up from the bottom.}
\subPredRow{\texttt{top}}{\texttt{ontop}}{\texttt{(ontop (top) pot stove)}}{Selects the highest surface.}
\subPredRow{\texttt{bottom}}{\texttt{ontop}}{\texttt{(ontop (bottom right) tamper machine)}}{Selects the lowest surface.}
\addlinespace[3pt]
\subPredRow{\texttt{front}}{\texttt{ontop}, \texttt{inside}, \texttt{nextto}}{\texttt{(nextto (front) agent mop)}}{Selects the front side.}
\subPredRow{\texttt{rear}}{\texttt{ontop}, \texttt{inside}, \texttt{nextto}}{\texttt{(nextto (rear) agent cart)}}{Selects the rear side.}
\subPredRow{\texttt{left}}{\texttt{ontop}, \texttt{inside}, \texttt{nextto}}{\texttt{(inside (left) grocery bucket)}}{Selects the left side.}
\subPredRow{\texttt{right}}{\texttt{ontop}, \texttt{inside}, \texttt{nextto}}{\texttt{(inside (right) plate sink)}}{Selects the right side.}
\addlinespace[3pt]
\subPredRow{\texttt{arm}}{\texttt{pickupfrom}}{\texttt{(pickupfrom (arm) box rack)}}{Allows the robot to catch or hold the object with any part of its body.}
\end{subPredTable}
\begin{logicTable}
\logicRow{\texttt{and}}{\texttt{(and (cooked toast\_1) (cooked toast\_2))}}{All conditions must hold at the same time.}
\logicRow{\texttt{or}}{\texttt{(or (absent onion) (sliced onion))}}{At least one condition must hold.}
\logicRow{\texttt{not}}{\texttt{(not (dusty dust))}}{The enclosed condition must be false.}
\logicRow{\texttt{seq}}{\texttt{(seq (grasped mop) (not (dusty dust)))}}{The robot must complete the stages in order.}
\end{logicTable}

\endgroup
\clearpage

\appSubsection{BHDDL interaction mechanisms}\label{app:bhddl_mechanisms}
\begingroup
\appBody
The simulator tracks object states and events for the twelve interactions below. Three other mechanisms drive the moving objects in Figure~\ref{fig:object_assets}. A belt carries a parcel, a push tips a carton off a shelf, and a robot vacuum drives toward debris.\par
\newcommand{\interaction}[5]{\begin{minipage}[t]{.321\linewidth}
    \appSmall\raggedright
    \textbf{#2}\hfill\hyperlink{item-#1}{Task~#1}\par
    \vskip 3pt
    #5\par
    \vskip 2pt
    {\fontsize{8}{10}\selectfont\texttt{#3}\par}\vskip 1.5pt
    #4\par
  \end{minipage}}
\vfill
\interaction{17}{Attachment}{(attached jug dispenser)}{The jug locks into place when its neck seats in the dispenser.}{\includegraphics[width=\linewidth]{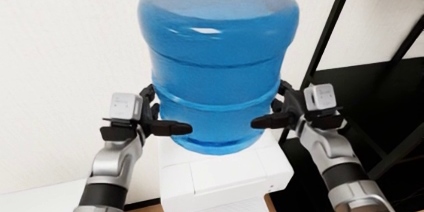}}\hfill
\interaction{21}{Slicing}{(sliced onion)}{The knife separates the onion into pieces that move independently.}{\includegraphics[width=\linewidth]{figures/object_assets/task21.jpg}}\hfill
\interaction{48}{Sealing}{(taped carton)}{The tape gun lays a strip along the seam of the closed carton.}{\includegraphics[width=\linewidth]{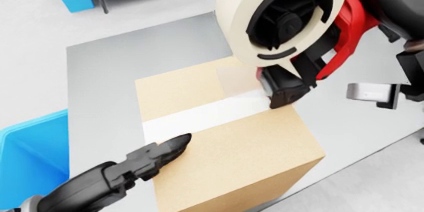}}\par
\vfill
\interaction{24}{Pouring}{(filled glass wine)}{Tilting the bottle directs a stream of wine into the glass.}{\includegraphics[width=\linewidth]{figures/object_assets/task24.jpg}}\hfill
\interaction{35}{Squeezing}{(squeezed toast)}{Pressure on the bottle dispenses syrup onto the toast.}{\includegraphics[width=\linewidth]{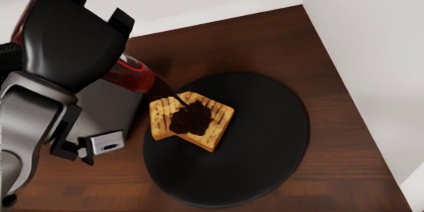}}\hfill
\interaction{27}{Shaking}{(shaken shaker)}{The simulator counts back-and-forth strokes of the sealed shaker.}{\includegraphics[width=\linewidth]{figures/object_assets/task27.jpg}}\par
\vfill
\interaction{23}{Heating}{(cooked vegetable)}{The simulator tracks peak food temperature to determine doneness.}{\includegraphics[width=\linewidth]{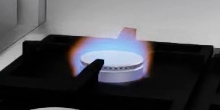}}\hfill
\interaction{22}{Flipping}{(flipped patty)}{The spatula turns the patty over so its upper face points down.}{\includegraphics[width=\linewidth]{figures/object_assets/task22.jpg}}\hfill
\interaction{50}{Weighing}{(ontop parcel scale)}{The scale lights up green when the parcel rests on its platform.}{\includegraphics[width=\linewidth]{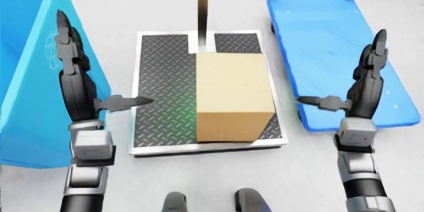}}\par
\vfill
\interaction{30}{Wiping}{(not (dusty spots))}{Contact with the towel removes spots along its path.}{\includegraphics[width=\linewidth]{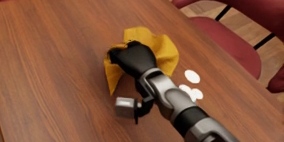}}\hfill
\interaction{31}{Vacuuming}{(vacuumed cheese vacuum)}{The nozzle picks up the cheese while the robot holds the trigger.}{\includegraphics[width=\linewidth]{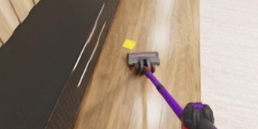}}\hfill
\interaction{04}{Scanning}{(scanned grocery counter)}{The scanner briefly turns green when it registers the item.}{\includegraphics[width=\linewidth]{figures/object_assets/task04.jpg}}\par
\vfill
\captionof{figure}{Heating shows a close-up of the burner flame in Isaac Sim. The other eleven views come from the robot's left ego camera. Goal conditions use abbreviated object names.}\label{fig:bhddl_mechanisms}
\clearpage
\endgroup

\appSubsection{BHDDL problem examples}\label{app:bhddl_examples}
{\appBody The two listings in this section reproduce complete Problem 0 files with whitespace adjusted for print.\par}
\smallskip

\lstset{language=bhddl,keywordstyle=\bfseries,
  morekeywords={:objects,:init,:goal,:domain,inside,ontop,nextto,onfloor,toward,pickupfrom,lighting,open,closed,cooked},
  numbers=left,numberstyle=\rmfamily\tiny,numbersep=8pt,xleftmargin=23pt,
  frame=leftline,rulecolor=\color{black},framesep=4pt,breaklines=false,captionpos=t,
  aboveskip=5pt,belowskip=0pt}
\appTitle{\hyperlink{item-18}{Task 18. \appTaskName{heat_meal_box} (Office)}}
{\appBody Three fixtures define the route from the refrigerator to the microwave and finally to the kitchen island. The meal box is the only movable item.\par}
\vfill
\begin{lstlisting}[basicstyle=\ttfamily\fontsize{9.5}{11.5}\selectfont,caption={Office task with a single initial layout and twelve ordered subgoals.},label=lst:heat_meal_box]
(define
  (problem heat_meal_box_0)
  (:domain mujoco)

  (:objects
    french_door_refrigerator.n.01_1 - french_door_refrigerator.n.01
    microwave.n.01_1 - microwave.n.01
    kitchen_island.n.01_1 - kitchen_island.n.01
    meal_box.n.01_1 - meal_box.n.01
    agent.n.01_1 - agent.n.01
    floor.n.01_1 - floor.n.01)

  (:init
    (inside (level_3 front) meal_box.n.01_1 french_door_refrigerator.n.01_1)
    (toward meal_box.n.01_1 random)
    (closed french_door_refrigerator.n.01_1)
    (closed microwave.n.01_1)
    (nextto (front) agent.n.01_1 french_door_refrigerator.n.01_1)
    (toward agent.n.01_1 french_door_refrigerator.n.01_1)
    (onfloor agent.n.01_1 floor.n.01_1)
    (lighting fix))

  (:goal (seq
      (open french_door_refrigerator.n.01_1)
      (pickupfrom meal_box.n.01_1 french_door_refrigerator.n.01_1)
      (closed french_door_refrigerator.n.01_1)
      (nextto agent.n.01_1 microwave.n.01_1)
      (open microwave.n.01_1)
      (inside meal_box.n.01_1 microwave.n.01_1)
      (closed microwave.n.01_1)
      (cooked meal_box.n.01_1)
      (open microwave.n.01_1)
      (pickupfrom meal_box.n.01_1 microwave.n.01_1)
      (closed microwave.n.01_1)
      (ontop meal_box.n.01_1 kitchen_island.n.01_1))))
\end{lstlisting}
\vfill\appLine\smallskip
{\appBody\appLabel{Initialization}\enspace The modifier \texttt{(level\_3 front)} places the box at the front of the third refrigerator level. Its yaw varies. The robot starts in front of the closed refrigerator, facing it.\par\smallskip
\appLabel{Goal}\enspace The initial \texttt{inside} relation names the refrigerator. The sixth stage uses the same predicate with the microwave. Stage eight requires the meal to reach its cooking temperature before retrieval.\par\smallskip
\appLabel{Problem 1}\enspace The category \texttt{clip\_lid\_meal\_box} replaces \texttt{meal\_box}. The layout and goal order stay fixed while lighting and the texture pool change.\par}
\clearpage

\appTitle{\hyperlink{item-46}{Task 46. \appTaskName{pick_up_tool_from_table_to_box} (Warehouse)}}
{\appBody The initial \texttt{or} pairs table $i$ with workbench $6-i$ and places the robot at that table. In the goal, \texttt{or} accepts a pickup from any table. The tool must end up inside the box.\par}
\vfill
\begin{lstlisting}[basicstyle=\ttfamily\fontsize{7.5}{7.6}\selectfont,caption={Warehouse task with five paired starting configurations and four ordered subgoals.},label=lst:pick_up_tool_from_table_to_box]
(define
  (problem pick_up_tool_from_table_to_box_0)
  (:domain mujoco)

  (:objects
    steel_table.n.01_1 steel_table.n.01_2 steel_table.n.01_3 steel_table.n.01_4
      steel_table.n.01_5 - steel_table.n.01
    workbench.n.01_5 workbench.n.01_4 workbench.n.01_3 workbench.n.01_2 workbench.n.01_1 -
      workbench.n.01
    tool_box.n.01_1 - tool_box.n.01
    workshop_tool.n.01_1 - workshop_tool.n.01
    agent.n.01_1 - agent.n.01
    floor.n.01_1 - floor.n.01)

  (:init
    (onfloor agent.n.01_1 floor.n.01_1)
    (or
      (and
        (ontop (level_2 front) workshop_tool.n.01_1 steel_table.n.01_1)
        (toward workshop_tool.n.01_1 random)
        (ontop (front) tool_box.n.01_1 workbench.n.01_5)
        (toward tool_box.n.01_1 east)
        (open tool_box.n.01_1)
        (nextto (front) agent.n.01_1 steel_table.n.01_1)
        (toward agent.n.01_1 steel_table.n.01_1))
      (and
        (ontop (level_2 front) workshop_tool.n.01_1 steel_table.n.01_2)
        (toward workshop_tool.n.01_1 random)
        (ontop (front) tool_box.n.01_1 workbench.n.01_4)
        (toward tool_box.n.01_1 east)
        (open tool_box.n.01_1)
        (nextto (front) agent.n.01_1 steel_table.n.01_2)
        (toward agent.n.01_1 steel_table.n.01_2))
      (and
        (ontop (level_2 front) workshop_tool.n.01_1 steel_table.n.01_3)
        (toward workshop_tool.n.01_1 random)
        (ontop (front) tool_box.n.01_1 workbench.n.01_3)
        (toward tool_box.n.01_1 east)
        (open tool_box.n.01_1)
        (nextto (front) agent.n.01_1 steel_table.n.01_3)
        (toward agent.n.01_1 steel_table.n.01_3))
      (and
        (ontop (level_2 front) workshop_tool.n.01_1 steel_table.n.01_4)
        (toward workshop_tool.n.01_1 random)
        (ontop (front) tool_box.n.01_1 workbench.n.01_2)
        (toward tool_box.n.01_1 east)
        (open tool_box.n.01_1)
        (nextto (front) agent.n.01_1 steel_table.n.01_4)
        (toward agent.n.01_1 steel_table.n.01_4))
      (and
        (ontop (level_2 front) workshop_tool.n.01_1 steel_table.n.01_5)
        (toward workshop_tool.n.01_1 random)
        (ontop (front) tool_box.n.01_1 workbench.n.01_1)
        (toward tool_box.n.01_1 east)
        (open tool_box.n.01_1)
        (nextto (front) agent.n.01_1 steel_table.n.01_5)
        (toward agent.n.01_1 steel_table.n.01_5)))
    (lighting fix))

  (:goal (seq
      (nextto agent.n.01_1 workshop_tool.n.01_1)
      (or
        (pickupfrom workshop_tool.n.01_1 steel_table.n.01_1)
        (pickupfrom workshop_tool.n.01_1 steel_table.n.01_2)
        (pickupfrom workshop_tool.n.01_1 steel_table.n.01_3)
        (pickupfrom workshop_tool.n.01_1 steel_table.n.01_4)
        (pickupfrom workshop_tool.n.01_1 steel_table.n.01_5))
      (nextto agent.n.01_1 tool_box.n.01_1)
      (inside workshop_tool.n.01_1 tool_box.n.01_1))))
\end{lstlisting}

\par\medskip\appLine\smallskip
{\appBody\appLabel{\hyperlink{item-42}{Task 42. \appTaskName{flatten_carton_into_bin}} (abbreviated goal condition)}\par
\texttt{(and (sampled table\_3) (inside carton bin\_8))}\par
The first predicate checks that the carton started on table~3. The second checks that it is now in bin~8.
Each of the five tables has its own bin, so a carton from table~3 earns no credit for placement in any other bin.\par}

\clearpage
\appSubsection{Policy training configurations}\label{app:policy_training}
\begingroup
\appBody
\setlength{\parskip}{0pt}
\setlength{\tabcolsep}{0pt}
\renewcommand{\arraystretch}{0.89}
\setlength{\aboverulesep}{1.25pt}
\setlength{\belowrulesep}{1.25pt}
\setlength{\abovecaptionskip}{2pt}
\setlength{\topsep}{0pt}
\setlength{\partopsep}{0pt}
\captionsetup{position=top,skip=2pt}
For each policy, we train 15 single-task models and three multi-task models, one per scene.
Each scene contains ten tasks. All models use active ego and wrist images and a 48-D proprioceptive
state. Xiaomi-Robotics-1, $\pi_{0.5}$, and GR00T also receive the full-task instruction.
\par\smallskip
We choose batch sizes based on GPU memory limits and set the peak learning rate using the
square-root scaling rule $\eta=\eta_0\sqrt{B/B_0}$, where $B$ is the global batch size.
The reference pairs $(B_0,\eta_0)$ are $(128,2\times10^{-5})$ for Xiaomi-Robotics-1,
$(512,3.5\times10^{-5})$ for $\pi_{0.5}$, $(1024,10^{-4})$ for GR00T, and $(1024,10^{-5})$ for ACT.
\par\smallskip
Epoch counts give the planned training duration, and the evaluated checkpoint may come from an earlier epoch. Global batch size is written as GPU count times batch size per GPU. The prediction horizon is the number of 80-D actions at 50\,Hz.
\par\smallskip
\begin{minipage}{\linewidth}\centering
\captionof{table}{Training configuration for Xiaomi-Robotics-1.}\label{tab:training_xr1}
\appSmall
\begin{tabular}{@{}p{.32\linewidth}*{4}{>{\centering\arraybackslash}p{.17\linewidth}}@{}}
\toprule
\textbf{Training budget} & \textbf{Single-task} & \multicolumn{3}{c@{}}{\textbf{Multi-task}} \\
\cmidrule(lr){2-2}\cmidrule(lr){3-5}
\textbf{} & \textbf{15 runs} & \textbf{Restaurant} & \textbf{Office} & \textbf{Supermarket} \\
Training epochs & 15 & 6 & 6 & 6 \\
\midrule
\multicolumn{5}{@{}l@{}}{\textbf{Common settings}} \\
Initialization & \multicolumn{4}{@{}l@{}}{Xiaomi-Robotics-1-5B} \\
Trainable parameters & \multicolumn{4}{@{}l@{}}{Vision, language and action modules except token embeddings} \\
Optimizer $(\beta_1,\beta_2)$ & \multicolumn{4}{@{}l@{}}{AdamW (0.9, 0.95)} \\
Peak learning rate & \multicolumn{4}{@{}l@{}}{$2.8 \times 10^{-5}$} \\
Schedule and warmup & \multicolumn{4}{@{}l@{}}{Cosine decay to $7 \times 10^{-6}$ after 500 warmup updates} \\
Weight decay & \multicolumn{4}{@{}l@{}}{0.1} \\
Gradient norm limit & \multicolumn{4}{@{}l@{}}{1} \\
Global batch size & \multicolumn{4}{@{}l@{}}{$4 \times 64 = 256$} \\
Precision & \multicolumn{4}{@{}l@{}}{BF16 mixed precision} \\
Prediction horizon & \multicolumn{4}{@{}l@{}}{30 steps (0.6 s)} \\
\midrule
\multicolumn{5}{@{}l@{}}{\textbf{Policy-specific settings}} \\
Reinitialized projections & \multicolumn{4}{@{}l@{}}{Two state inputs, two action inputs and one action output} \\
Action prefix & \multicolumn{4}{@{}l@{}}{With probability 0.5, sample a prefix length uniformly from 1 to 6} \\
Packed sequence length & \multicolumn{4}{@{}l@{}}{Up to 20,000 tokens} \\
\bottomrule
\end{tabular}
\end{minipage}\par
\vspace{5pt}
\begin{minipage}{\linewidth}\centering
\captionof{table}{Training configuration for $\pi_{0.5}$.}\label{tab:training_pi05}
\appSmall
\begin{tabular}{@{}p{.32\linewidth}*{4}{>{\centering\arraybackslash}p{.17\linewidth}}@{}}
\toprule
\textbf{Training budget} & \textbf{Single-task} & \multicolumn{3}{c@{}}{\textbf{Multi-task}} \\
\cmidrule(lr){2-2}\cmidrule(lr){3-5}
\textbf{} & \textbf{15 runs} & \textbf{Restaurant} & \textbf{Office} & \textbf{Supermarket} \\
Training epochs & 20 & 6 & 6 & 6 \\
\midrule
\multicolumn{5}{@{}l@{}}{\textbf{Common settings}} \\
Initialization & \multicolumn{4}{@{}l@{}}{lerobot/pi05\_base} \\
Trainable parameters & \multicolumn{4}{@{}l@{}}{Full model} \\
Optimizer $(\beta_1,\beta_2)$ & \multicolumn{4}{@{}l@{}}{AdamW (0.9, 0.95)} \\
Peak learning rate & \multicolumn{4}{@{}l@{}}{$3.91 \times 10^{-5}$} \\
Schedule and warmup & \multicolumn{4}{@{}l@{}}{Cosine decay to $3.91 \times 10^{-6}$ after 1,000 warmup updates} \\
Weight decay & \multicolumn{4}{@{}l@{}}{0.01} \\
Gradient norm limit & \multicolumn{4}{@{}l@{}}{1} \\
Global batch size & \multicolumn{4}{@{}l@{}}{$8 \times 80 = 640$} \\
Precision & \multicolumn{4}{@{}l@{}}{BF16 mixed precision with FP32 parameters} \\
Prediction horizon & \multicolumn{4}{@{}l@{}}{50 steps (1.0 s)} \\
\midrule
\multicolumn{5}{@{}l@{}}{\textbf{Policy-specific settings}} \\
Reinitialized projections & \multicolumn{4}{@{}l@{}}{Action input and output} \\
State and action scaling & \multicolumn{4}{@{}l@{}}{1st and 99th percentiles mapped to $-1$ and $+1$} \\
Input sequence length & \multicolumn{4}{@{}l@{}}{Up to 300 tokens} \\
\bottomrule
\end{tabular}
\end{minipage}\par
\clearpage
\begin{minipage}{\linewidth}\centering
\captionof{table}{Training configuration for GR00T N1.7.}\label{tab:training_gr00t}
\appSmall
\begin{tabular}{@{}p{.32\linewidth}*{4}{>{\centering\arraybackslash}p{.17\linewidth}}@{}}
\toprule
\textbf{Training budget} & \textbf{Single-task} & \multicolumn{3}{c@{}}{\textbf{Multi-task}} \\
\cmidrule(lr){2-2}\cmidrule(lr){3-5}
\textbf{} & \textbf{15 runs} & \textbf{Restaurant} & \textbf{Office} & \textbf{Supermarket} \\
Training epochs & 15 & 15 & 15 & 15 \\
\midrule
\multicolumn{5}{@{}l@{}}{\textbf{Common settings}} \\
Initialization & \multicolumn{4}{@{}l@{}}{nvidia/GR00T-N1.7-3B} \\
Trainable parameters & \multicolumn{4}{@{}l@{}}{Multimodal projector and action head} \\
Optimizer $(\beta_1,\beta_2)$ & \multicolumn{4}{@{}l@{}}{AdamW (0.9, 0.999)} \\
Peak learning rate & \multicolumn{4}{@{}l@{}}{$1.22 \times 10^{-4}$} \\
Schedule and warmup & \multicolumn{4}{@{}l@{}}{Cosine decay after warmup over the first 5\% of updates} \\
Weight decay & \multicolumn{4}{@{}l@{}}{$10^{-5}$} \\
Gradient norm limit & \multicolumn{4}{@{}l@{}}{1} \\
Global batch size & \multicolumn{4}{@{}l@{}}{$4 \times 384 = 1{,}536$} \\
Precision & \multicolumn{4}{@{}l@{}}{BF16 mixed precision} \\
Prediction horizon & \multicolumn{4}{@{}l@{}}{40 steps (0.8 s)} \\
\midrule
\multicolumn{5}{@{}l@{}}{\textbf{Policy-specific settings}} \\
State dropout & \multicolumn{4}{@{}l@{}}{0.2} \\
Random crop scale & \multicolumn{4}{@{}l@{}}{0.95} \\
Color jitter & \multicolumn{4}{@{}l@{}}{Brightness 0.3, contrast 0.4, saturation 0.5, hue 0.08} \\
\bottomrule
\end{tabular}
\end{minipage}\par
\vspace{5pt}
\begin{minipage}{\linewidth}\centering
\captionof{table}{Training configuration for ACT.}\label{tab:training_act}
\appSmall
\begin{tabular}{@{}p{.32\linewidth}*{4}{>{\centering\arraybackslash}p{.17\linewidth}}@{}}
\toprule
\textbf{Training budget} & \textbf{Single-task} & \multicolumn{3}{c@{}}{\textbf{Multi-task}} \\
\cmidrule(lr){2-2}\cmidrule(lr){3-5}
\textbf{} & \textbf{15 runs} & \textbf{Restaurant} & \textbf{Office} & \textbf{Supermarket} \\
Training epochs & 70 & 70 & 70 & 70 \\
\midrule
\multicolumn{5}{@{}l@{}}{\textbf{Common settings}} \\
Initialization & \multicolumn{4}{@{}l@{}}{ImageNet-1K ResNet-18, remaining weights initialized randomly} \\
Trainable parameters & \multicolumn{4}{@{}l@{}}{Full model} \\
Optimizer $(\beta_1,\beta_2)$ & \multicolumn{4}{@{}l@{}}{AdamW (0.9, 0.999)} \\
Peak learning rate & \multicolumn{4}{@{}l@{}}{$1.97 \times 10^{-5}$ for backbone and policy head} \\
Schedule and warmup & \multicolumn{4}{@{}l@{}}{Constant, no warmup} \\
Weight decay & \multicolumn{4}{@{}l@{}}{$10^{-4}$} \\
Gradient norm limit & \multicolumn{4}{@{}l@{}}{10} \\
Global batch size & \multicolumn{4}{@{}l@{}}{$4 \times 992 = 3{,}968$} \\
Precision & \multicolumn{4}{@{}l@{}}{FP32} \\
Prediction horizon & \multicolumn{4}{@{}l@{}}{60 steps (1.2 s)} \\
\midrule
\multicolumn{5}{@{}l@{}}{\textbf{Policy-specific settings}} \\
Transformer & \multicolumn{4}{@{}l@{}}{4 encoder and 7 decoder layers, 8 heads, hidden size 512} \\
Feed-forward network & \multicolumn{4}{@{}l@{}}{Width 3,200, dropout 0.1} \\
Conditional VAE & \multicolumn{4}{@{}l@{}}{4 encoder layers, latent dimension 32, KL weight 10} \\
\bottomrule
\end{tabular}
\end{minipage}\par
\endgroup

\clearpage
\appSubsection{Multi-task results per task}\label{app:multitask_per_task}
\begingroup
\appBody
\par\smallskip
\begin{minipage}{\linewidth}\centering
\captionof{table}{Multi-task success rate / mean progress (\%) per task over 20 trials per policy per task, giving the per-task results behind Table~\ref{tab:multitask}. Bold marks the highest success rate in each row, with ties broken by mean progress.}
\label{tab:multitask_per_task}
{\footnotesize
\setlength{\tabcolsep}{4pt}
\begin{tabular}{@{}lcccc@{}}
    \toprule
    Task & ACT~\cite{zhao2023act} & GR00T~N1.7~\cite{nvidia2026gr00tn17} & $\pi_{0.5}$~\cite{black2025pi05} & Xiaomi-Robotics-1~\cite{xiaomi2026xr1} \\
    \midrule
    \multicolumn{5}{l}{\textbf{Restaurant}} \\
    \hyperlink{item-21}{cut\_vegetables} & 0.0 / 10.6 & 0.0 / 14.4 & \best{0.0 / 17.5} & 0.0 / 16.3 \\
    \hyperlink{item-22}{flip\_patty} & 45.0 / 71.3 & 30.0 / 55.0 & \best{65.0 / 82.5} & 60.0 / 78.8 \\
    \hyperlink{item-23}{make\_soup} & 10.0 / 44.2 & 10.0 / 37.5 & \best{55.0 / 75.8} & 45.0 / 61.7 \\
    \hyperlink{item-24}{pour\_wine\_into\_glass} & 15.0 / 46.4 & 10.0 / 46.4 & \best{20.0 / 48.6} & 15.0 / 40.7 \\
    \hyperlink{item-25}{scoop\_ice\_into\_shaker} & 35.0 / 56.7 & 0.0 / 53.3 & \best{50.0 / 73.3} & 35.0 / 66.7 \\
    \hyperlink{item-26}{serve\_dish} & 0.0 / 2.5 & 0.0 / 5.0 & \best{15.0 / 25.0} & 10.0 / 17.5 \\
    \hyperlink{item-27}{shake\_cocktail} & 0.0 / 26.8 & 0.0 / 18.2 & 5.0 / 39.5 & \best{15.0 / 48.2} \\
    \hyperlink{item-28}{tap\_beer} & 50.0 / 62.5 & 20.0 / 32.5 & 55.0 / 70.0 & \best{55.0 / 76.3} \\
    \hyperlink{item-29}{wash\_plate} & 50.0 / 70.0 & 35.0 / 57.5 & 65.0 / 77.5 & \best{95.0 / 95.0} \\
    \hyperlink{item-30}{wipe\_table} & 5.0 / 52.5 & \best{50.0 / 72.5} & 15.0 / 57.5 & 25.0 / 62.5 \\
    \cmidrule(lr){1-5}
    Restaurant average & 21.0 / 44.3 & 15.5 / 39.2 & 34.5 / 56.7 & \best{35.5 / 56.3} \\
    \midrule
    \multicolumn{5}{l}{\textbf{Office}} \\
    \hyperlink{item-11}{pour\_trash\_from\_trash\_bin\_into\_trash\_cart} & 15.0 / 55.0 & 0.0 / 47.0 & \best{35.0 / 64.0} & 25.0 / 57.0 \\
    \hyperlink{item-12}{step\_on\_trash\_bin\_and\_throw\_trash} & 0.0 / 23.6 & 5.0 / 31.4 & 25.0 / 52.1 & \best{45.0 / 61.4} \\
    \hyperlink{item-13}{open\_door\_and\_put\_folder\_on\_the\_desk} & 0.0 / 17.5 & 0.0 / 35.0 & 30.0 / 58.3 & \best{45.0 / 64.2} \\
    \hyperlink{item-14}{load\_paper\_to\_printer} & 0.0 / 19.2 & 5.0 / 31.7 & \best{30.0 / 46.7} & 10.0 / 49.2 \\
    \hyperlink{item-15}{collect\_folders\_into\_box} & 0.0 / 11.3 & 0.0 / 22.5 & 10.0 / 24.6 & \best{20.0 / 45.8} \\
    \hyperlink{item-16}{clean\_up\_desktop} & 0.0 / 27.5 & 0.0 / 23.3 & 5.0 / 31.3 & \best{5.0 / 46.9} \\
    \hyperlink{item-17}{load\_water\_bottle\_onto\_dispenser} & 15.0 / 57.5 & 20.0 / 60.0 & 25.0 / 52.5 & \best{25.0 / 62.5} \\
    \hyperlink{item-18}{heat\_meal\_box} & 15.0 / 30.4 & 30.0 / 47.9 & 50.0 / 62.9 & \best{50.0 / 65.4} \\
    \hyperlink{item-19}{make\_coffee} & 0.0 / 6.8 & 0.0 / 6.4 & 0.0 / 13.2 & \best{5.0 / 15.0} \\
    \hyperlink{item-20}{pick\_up\_stapler\_from\_ground\_and\_put\_on\_desk} & 0.0 / 30.0 & 30.0 / 45.0 & 10.0 / 41.7 & \best{35.0 / 61.7} \\
    \cmidrule(lr){1-5}
    Office average & 4.5 / 27.9 & 9.0 / 35.0 & 22.0 / 44.7 & \best{26.5 / 52.9} \\
    \midrule
    \multicolumn{5}{l}{\textbf{Supermarket}} \\
    \hyperlink{item-01}{pick\_grocery\_from\_refrigerator\_low\_level\_to\_cart} & 20.0 / 53.0 & 0.0 / 28.0 & 25.0 / 50.0 & \best{25.0 / 55.0} \\
    \hyperlink{item-02}{pick\_grocery\_from\_refrigerator\_high\_level\_to\_cart} & 10.0 / 45.0 & 10.0 / 36.0 & 20.0 / 47.0 & \best{40.0 / 59.0} \\
    \hyperlink{item-03}{pick\_grocery\_from\_right\_shelf\_to\_cart} & 30.0 / 55.0 & 20.0 / 53.8 & 45.0 / 65.0 & \best{60.0 / 77.5} \\
    \hyperlink{item-04}{checkout\_grocery\_at\_self\_checkout\_counter} & 10.0 / 23.8 & 10.0 / 12.5 & 40.0 / 41.3 & \best{50.0 / 51.3} \\
    \hyperlink{item-05}{mop\_supermarket\_floor} & 5.0 / 50.0 & 15.0 / 57.5 & 10.0 / 55.0 & \best{45.0 / 72.5} \\
    \hyperlink{item-06}{checkout\_grocery\_at\_checkout\_counter} & 30.0 / 51.4 & 20.0 / 46.4 & \best{35.0 / 58.1} & 25.0 / 59.4 \\
    \hyperlink{item-07}{load\_grocery\_from\_storage\_to\_freezer\_shelf} & 0.0 / 12.1 & 0.0 / 16.5 & \best{5.0 / 23.3} & 0.0 / 22.5 \\
    \hyperlink{item-08}{load\_produce\_from\_cold\_storage\_to\_shelf} & 0.0 / 31.3 & 0.0 / 39.4 & 5.0 / 50.6 & \best{5.0 / 53.1} \\
    \hyperlink{item-09}{pick\_grocery\_from\_left\_shelf\_to\_cart} & 5.0 / 51.3 & 10.0 / 52.5 & 35.0 / 61.3 & \best{60.0 / 81.3} \\
    \hyperlink{item-10}{pick\_produce\_from\_shelf\_to\_bucket} & 20.0 / 35.0 & 25.0 / 55.0 & 15.0 / 43.3 & \best{35.0 / 63.3} \\
    \cmidrule(lr){1-5}
    Supermarket average & 13.0 / 40.8 & 11.0 / 39.7 & 23.5 / 49.5 & \best{34.5 / 59.5} \\
    \midrule
    Overall average & 12.8 / 37.7 & 11.8 / 38.0 & 26.7 / 50.3 & \best{32.2 / 56.2} \\
    \bottomrule
\end{tabular}}
\end{minipage}\par
\endgroup

\endgroup

\end{document}